\documentclass[10pt,a4paper]{article}
\usepackage[cjk]{frontierdrugdiscovery}
\usepackage{pdflscape}
\newif\ifOriShowContents
\OriShowContentstrue
\hypersetup{bookmarksdepth=3,colorlinks=true,allcolors=OriBlue}
\newcommand{\figref}[2][]{\hyperref[#2]{Fig.~\ref*{#2}#1}}
\newcommand{\figsref}[2][]{\hyperref[#2]{Figs.~\ref*{#2}#1}}
\newcommand{\figrefnum}[2][]{\hyperref[#2]{\ref*{#2}#1}}
\crefname{figure}{Fig.}{Figs.}
\Crefname{figure}{Fig.}{Figs.}
\crefname{suppfigure}{Fig.}{Figs.}
\Crefname{suppfigure}{Fig.}{Figs.}
\colorlet{mainblue}{OriBlue}
\colorlet{accent}{OriPurple}
\colorlet{rulecolor}{OriBorder}

\newfontfamily\OriCoverSans{fdb-ByteSans-Medium.ttf}[
  BoldFont=fdb-ByteSans-Bold.ttf]
\definecolor{OriCoverURL}{HTML}{595959}
\renewcommand{\OriMakeTitle}{%
  \hypersetup{pdftitle={\OriPDFTitle},pdfauthor={\OriPDFAuthor}}%
  \thispagestyle{plain}\enlargethispage{2mm}\vspace*{-8mm}%
  {\color{OriBlue}\hrule height 0.5pt}\vspace{4mm}%
  {\centering\setlength{\parskip}{0pt}%
    \noindent\makebox[\textwidth][c]{%
      \begin{minipage}{\dimexpr\textwidth+12pt\relax}
        \centering\OriCoverSans\bfseries\linespread{1}%
        \fontsize{17}{24}\selectfont\OriTitle\par
      \end{minipage}}\par}\vspace{4mm}%
  {\color{OriBlue}\hrule height 0.5pt}\vspace{3mm}%
  {\centering\setlength{\parskip}{0pt}%
    \normalfont\linespread{1}\fontsize{10}{13}\selectfont
    \OriAuthor{}\\
    Shanghai AI Laboratory \textperiodcentered{} Peng Cheng Laboratory \textperiodcentered{} Changping Laboratory \textperiodcentered{} Guangzhou Laboratory\\
    Shanghai Jiao Tong University \textperiodcentered{} Shanghai Jiao Tong University School of Medicine \textperiodcentered{} Fudan University\\
    \makebox[\textwidth][c]{Zhongshan Hospital, Fudan University \textperiodcentered{} The University of Hong Kong \textperiodcentered{} Westlake University \textperiodcentered{} Alibaba AI Data}\par}%
}
\newtcolorbox{frontabstract}{%
  enhanced,colback=white,colframe=OriBlue,
  boxrule=0.5pt,arc=2.5mm,auto outer arc,boxsep=0pt,
  grow to left by=1.5pt,grow to right by=1.5pt,
  left=9mm,right=9mm,top=6mm,bottom=6mm,
  before skip=3mm,after skip=2mm,
  before upper={\linespread{1.10}\fontsize{10}{12}\selectfont\setlength{\parskip}{4pt}%
    {\centering\OriCoverSans\bfseries\color{OriBlue}\linespread{1}%
      \fontsize{12}{15}\selectfont\OriAbstractName\par}\vspace{9.4pt}}}
\renewenvironment{abstract}{\begin{frontabstract}}{\end{frontabstract}}
\newcommand{\OriResourceRow}[3]{%
  \makebox[15.3pt][l]{\raisebox{-1.4pt}{\includegraphics[width=9pt,height=9pt,keepaspectratio]{#1.pdf}}}&%
  \makebox[78.5pt][l]{{\OriCoverSans\bfseries\color{OriBlue}\fontsize{9}{12}\selectfont #2}}&%
  {\OriCoverSans\bfseries\fontsize{8}{12}\selectfont\href{#3}{\textcolor{OriCoverURL}{#3}}}}
\newcommand{\OriResourceLinks}{%
  \par\vspace{3pt}\begingroup
  \setlength{\tabcolsep}{0pt}\renewcommand{\arraystretch}{1}%
  \linespread{1}\fontsize{9}{15.55}\selectfont
  \noindent\begin{tabular}{@{}l@{}l@{}l@{}}
    \OriResourceRow{fdb-homepage}{Homepage}{https://oribench.lglab.ac.cn/fdb}\\
    \OriResourceRow{fdb-github}{GitHub}{https://github.com/LG-FrontierAI/FrontierDrugBench}\\
    \OriResourceRow{fdb-huggingface}{Hugging Face}{https://huggingface.co/datasets/LG-FrontierAI/FrontierDrugBench}
  \end{tabular}\par\endgroup
}

\newcommand{\AssetFigure}[3]{%
  \begin{figure}[!htbp]\centering
    \includegraphics[width=\linewidth,height=.76\textheight,keepaspectratio]{#1}%
    \caption{#3}\label{fig:#2}
  \end{figure}}

\renewcommand{\OriTitle}{\OriGradientName: Benchmarking Intrinsic LLM Capabilities Across Drug Discovery and Development}
\renewcommand{\OriAuthor}{Lingang Laboratory AI}
\renewcommand{\OriAuthorNote}{Full Authors List in Contributions}
\renewcommand{\OriPDFTitle}{FrontierDrugBench: Benchmarking Intrinsic LLM Capabilities Across Drug Discovery and Development}
\renewcommand{\OriPDFAuthor}{FrontierDrugBench}

\begin{document}
\OriMakeTitle
\suppressfloats[t]
\begin{abstract}
General-purpose large language models (LLMs) are beginning to predict biological outcomes directly from sequences and experimental context, yet whether these intrinsic capabilities extend across end-to-end drug discovery and development remains unclear. We introduce FrontierDrugBench, an expert-designed benchmark of 1,154 tasks across five domains from disease biology to clinical research, grounded in experimental measurements, structural references and clinical annotations. We evaluate 12 frontier LLMs without retrieval, code execution or specialist prediction tools. Leading models outperform the evaluated specialist pipelines on selected ADMET, pharmacokinetic and binding-site tasks. On pharmacokinetic tasks, the highest-scoring LLM achieves a normalized score of 52.4, compared with 43.9 for the strongest specialized model. However, LLMs remain far behind specialized models in challenging tasks like protein structure prediction, potency ranking and quantitative in vivo prediction. Notably, newer LLMs score approximately 8\% higher on average than those released six months earlier, reflecting greater emphasis on biomedical data during training. FrontierDrugBench provides a common framework for tracking these capabilities and testing whether advances on individual tasks translate into broader competence across drug discovery and development.

\par
\OriResourceLinks
\end{abstract}

\par\noindent\makebox[\textwidth][c]{%
\begin{minipage}{\dimexpr\textwidth+3pt\relax}
\centering
\captionsetup{type=figure}
\includegraphics[width=\linewidth]{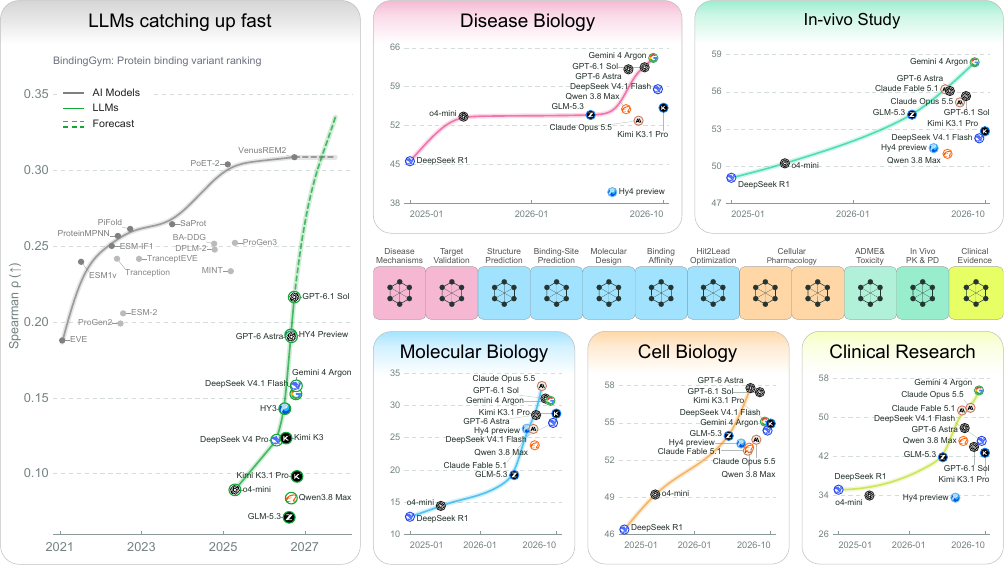}
\captionsetup{font=footnotesize,skip=4pt,hypcap=false}
\caption{\textbf{Model performance across drug discovery and development.} BindingGym (left; Spearman's $\rho$) and five biological domains (right). Dashed lines show illustrative forecasts; metrics and model coverage differ across panels.}
\label{fig:graphical-abstract}
\end{minipage}}\par

\ifOriShowContents
  \clearpage
  \pdfbookmark[1]{Contents}{frontierdrugdiscovery-contents}
  \begingroup
    \setlength{\parskip}{0pt}
    \small
    \linespread{1.19}\selectfont
    \tableofcontents
    \clearpage
  \endgroup
\fi

\renewcommand{\floatpagefraction}{0.60}
\section{Introduction}

Drug discovery requires connecting evidence across biological scales, from genetic variation and molecular interactions to cellular responses, whole-organism pharmacology and clinical outcomes. Specialized AI models have advanced biological prediction and protein design \cite{migrated_ref46,migrated_ref47,rfdiffusion,alphagenome,alphamissense,state_perturbation}. However, their capabilities are typically developed for specific inputs and experimental endpoints. Recent advances in general-purpose large language models (LLMs) suggest that some biological prediction tasks previously dominated by specialized models are increasingly within reach of general-purpose models, even without external tools. This raises the possibility that a single general-purpose model could integrate diverse evidence and perform scientific predictions across these task boundaries.

Protein-variant ranking provides a motivating example of evaluating general-purpose LLMs against specialist predictors \cite{ref24}. In the BindingGym~\cite{bindinggym} comparison shown in the left panel of \figref{fig:graphical-abstract}, the strongest LLMs reach the performance range of some protein-focused AI models, though remain below the leading specialist, VenusREM2~\cite{venusrem2}. These results raise a broader question: How close is a single general-purpose model to reliably matching the performance of specialized models across drug discovery and development?

\mbox{FrontierDrugBench} addresses this question by evaluating the same underlying model across Disease Biology, Molecular Biology, Cell Biology, In-vivo Study and Clinical Research. Each model is evaluated in a zero-shot setting using task-specific evidence and response instructions, without external retrieval, code execution or specialized prediction tools. This design isolates a model’s intrinsic scientific prediction capabilities, complementing evaluations of research agents whose performance also depends on external tools, information access, and workflow design.

Table~\ref{tab:benchmark-scope-comparison} compares \mbox{FrontierDrugBench} with representative benchmarks in scope, evaluation settings, reference evidence and expert involvement. Existing benchmarks emphasize knowledge and reasoning \cite{ref14,ref9,ref28}, clinical response quality \cite{ref37}, or agentic workflows that combine model capabilities with external tools \cite{ref38,ref35,ref44}. Evaluation against measured experimental outcomes remains uneven, while experimentally grounded benchmarks such as MedChemBench \cite{medchembench} focus on selected stages of drug development. Direct biological prediction by the same LLM across drug discovery and development therefore remains insufficiently characterized. In this benchmark, experimental scientists and pharmaceutical experts define the questions, biological conditions and scoring criteria for 1,154 tasks across five biological domains. Models receive task-specific evidence and experimental context in a zero-shot setting without retrieval, code execution or specialized prediction tools. Evaluation uses wet-lab measurements, structural references, clinical annotations and computational design proxies, with specialized models compared on matched subsets.

\begin{table}[htbp]
\centering\normalfont\rmfamily\small\color{black}
\captionsetup{labelfont=normalfont}
\definecolor{TableOneRef}{rgb}{0,0.16,0.42}
\hypersetup{citecolor=TableOneRef}
\newcommand{\scopeyes}{\ensuremath{\checkmark}}
\newcommand{\expertcell}[1]{\begingroup\setlength{\baselineskip}{10pt}#1\par\endgroup}
\newcommand{\scopehead}[1]{\begingroup\renewcommand{\arraystretch}{1}\setlength{\extrarowheight}{0pt}\begin{tabular}[c]{@{}c@{}}#1\end{tabular}\endgroup}
\caption{Comparison of biological coverage, evaluation evidence and expert involvement. Domain checks map scientific content to the five domains, not equal coverage depth or linked end-to-end workflows. Intrinsic denotes no worked task demonstrations; Evidence summarizes task and scoring references. Sealed concerns withheld or access-restricted evaluation material, not absence of training-data exposure. Size follows the cited report's counting unit: HealthBench counts conversations and BixBench uses its v3 question count. Expert entries describe construction or review roles, not human-baseline sample sizes. \scopeyes{} yes; $\sim$ mixed settings or partial restrictions; $\times$ public release with no separate restricted set identified; $-$ not established. Blank domain cells indicate coverage not established.}
\label{tab:benchmark-scope-comparison}
\resizebox{\linewidth}{!}{%
\begin{minipage}{226mm}
\linespread{1}\selectfont
\centering\normalfont\rmfamily\small\color{black}
\setlength{\tabcolsep}{2.5pt}
\renewcommand{\arraystretch}{1.15}
\setlength{\extrarowheight}{1.5pt}
\renewcommand{\tabularxcolumn}[1]{m{#1}}
\begin{tabularx}{\linewidth}{@{}>{\raggedright\arraybackslash}m{35mm} c >{\centering\arraybackslash}m{12mm} >{\centering\arraybackslash}m{15mm} >{\centering\arraybackslash}m{11mm} >{\centering\arraybackslash}m{12mm} >{\centering\arraybackslash}m{14mm} c >{\raggedright\arraybackslash}m{32mm} >{\raggedright\arraybackslash}X c@{}}
\toprule
\scopehead{Benchmark} & \scopehead{Size} & \scopehead{Disease\\Biology} & \scopehead{Molecular\\Biology} & \scopehead{Cell\\Biology} & \scopehead{In-vivo\\Study} & \scopehead{Clinical\\Research} & \scopehead{Intrinsic} & Evidence & Experts & \scopehead{Sealed} \\
\midrule
ChemBench~\cite{ref14} & 2,788 & & \scopeyes & & & & $-$ & Exams, chemical databases and curated answers & \expertcell{Scientists curated and independently reviewed questions} & $\times$ \\
LAB-Bench~\cite{ref9} & 2,457 & \scopeyes & \scopeyes & \scopeyes & & & \scopeyes & Research figures, tables, protocols and databases & \expertcell{Biology PhDs and PhD candidates drafted and reviewed tasks} & $\sim$ \\
HealthBench~\cite{ref37} & 5,000 & & & & & \scopeyes & $-$ & Health conversations and physician-written rubrics & \expertcell{Physicians across 26 specialties contributed} & $\sim$ \\
BioMaze~\cite{ref28} & $\sim$5,100 & \scopeyes & \scopeyes & \scopeyes & \scopeyes & & $\sim$ & Published experimental interventions and observations & \expertcell{Experts reviewed question quality and labels} & $\times$ \\
TxBench-PP~\cite{ref35} & 100 & \scopeyes & \scopeyes & \scopeyes & \scopeyes & & $-$ & Preclinical assay files and endpoint-based checks & \expertcell{Manual task review and trajectory annotation} & $\sim$ \\
BixBench~\cite{ref38} & 205 & & & \scopeyes & & & $\sim$ & Biological datasets and reference analyses & \expertcell{Bioinformatics PhDs and PhD candidates built analyses; experts reviewed questions} & $\times$ \\
DrugDiscoveryBench~\cite{ref44} & 82 & \scopeyes & \scopeyes & & & & $-$ & Scientific artifacts and outcome rubrics & \expertcell{Drug-discovery researchers authored tasks with independent review} & $\sim$ \\
MedChemBench~\cite{medchembench} & 99 & & \scopeyes & \scopeyes & \scopeyes & & $-$ & Withheld findings from published studies; measured and computed properties & \expertcell{Authors designed and refined tasks} & $-$ \\
\midrule
\textbf{\mbox{FrontierDrugBench}} & 1,196 & \scopeyes & \scopeyes & \scopeyes & \scopeyes & \scopeyes & \scopeyes & Experimental readouts; structural and clinical references; computational design scores & \expertcell{Experimental scientists and drug hunters across the development pipeline defined the questions, endpoints and scoring criteria.} & $\sim$ \\
\bottomrule
\end{tabularx}
\end{minipage}%
}
\end{table}

Together, the benchmark has three complementary features:
\begin{enumerate}[leftmargin=*,itemsep=.4em]
\item \textbf{Breadth across biological scales.} The same underlying model is evaluated across five biological domains in a zero-shot setting using task-specific evidence and experimental context. Domain-specific metrics and specialized models comparisons on matched subsets characterize its strengths and limitations across biological scales. These profiles reveal bottlenecks that aggregate scores or a collection of domain winners can obscure.

\item \textbf{Expert-led evaluation anchored in experimental outcomes.} Experts translate research questions and assay results into prediction, ranking and evidence-interpretation tasks with defined biological endpoints. The source material combines public research datasets, literature and patents with in-house measurements and selected unpublished blind-test data. For tasks derived from real drug-development pipelines, sensitive information and answer-revealing details are masked during task construction. Measurements from deep mutational scanning, CRISPR screens, surface plasmon resonance and pharmacokinetic studies provide experimental references for assessing predictions under specified biological conditions. Clinical annotations and computational design scores are treated as distinct reference categories.

\item \textbf{Temporal evaluation and a prospective protocol.} Source screening, recent structures and patents, and selected unpublished data are complemented by Live Benchmark, a rolling framework designed to freeze evidence and collect predictions before outcome disclosure. Its current 42-question analysis is retrospective and reported independently of the five-domain evaluation. Documented input-quality and timing limitations prevent interpreting these results as verified pre-disclosure performance (Section~\ref{sec:live-benchmark}); prospective evaluation remains the intended next step.
\end{enumerate}

The current results reveal emerging scientific prediction capabilities alongside substantial remaining gaps. General-purpose models are competitive with, and on selected ADMET and pharmacokinetic task sets score above, the specialist pipelines included in the comparison, whereas direct three-dimensional structure generation remains substantially less accurate than dedicated structure prediction. Domain-level leaders also differ (\figref[A--E]{fig:domain-hardset-performance}), and Clinical Research modules retain separate cohorts and metrics. By combining cross-scale breadth with experimentally anchored evaluation, \mbox{FrontierDrugBench} provides a framework for measuring the scientific discovery capabilities of general-purpose LLMs and identifying the advances needed for reliable use across drug discovery and development.




\FloatBarrier
\section{Benchmark Design}
\mbox{FrontierDrugBench} evaluates each general-purpose model across biological domains and benchmarks its performance against relevant specialist systems on matched tasks within each domain. Structured around key biological domains in drug discovery and development, the benchmark rigorously defines each task by the input evidence, biological endpoints, and scoring criteria to reflect real-world research decisions. This chapter outlines the benchmark's scope and comparison principles, while domain-specific details regarding construction, execution, and scoring are provided in Section~\ref{sec:methods}. Representative question excerpts and reference answers are provided in Appendix~\ref{app:representative-cases}.

\subsection{Biological scope and task coverage}

\mbox{FrontierDrugBench} spans five biological domains, from disease mechanisms to clinical evidence. Its inventory comprises 1,196 tasks: 1,154 across these domains and 42 in the separately reported Live Benchmark (\figref[A]{fig:benchmark-inventory}). Counts refer to unique task identifiers, not model responses or repeated runs.

\textbf{Reducing the risk of answer memorization is a central consideration in data selection.} The benchmark draws on internal wet-lab measurements and selected unpublished data, complemented by external sources including patents from the six months preceding benchmark construction. These sources help limit exposure to familiar answers and provide recent experimental evidence for evaluation.

\textbf{Disease Biology (200 tasks)} assesses the functional and disease-relevant consequences of DNA and protein variation, genetic perturbations, and chemical perturbations. These tasks inform mechanism and intervention hypotheses while retaining functional measurements and disease associations as distinct endpoints.

\textbf{Molecular Biology (466 tasks)} includes 344 structural tasks covering monomers, binding sites, and complexes, alongside 122 experimental-property and design tasks addressing binding, activity, physicochemical properties, and candidate generation. Structural, property-prediction, and design outcomes are evaluated separately; multiple structural tasks may share a reference structure.

\textbf{Cell Biology (118 tasks)} examines target engagement, transport and delivery, signaling, functional phenotypes, and selectivity and safety in specified cellular contexts, with cell identity and assay conditions supplied as prediction context.

\textbf{In-vivo Study (120 tasks)} assesses systemic exposure, pharmacokinetics, tissue distribution, and whole-animal responses. Paired evidence conditions additionally test whether historical animal-study results improve predictions of subsequent outcomes.

\textbf{Clinical Research (250 tasks)} covers patient--trial matching using TREC 2021 Clinical Trials \cite{clinical_trec2021}, longitudinal EHR structuring and standardization using Synthea \cite{clinical_synthea}, and information seeking using HealthBench Main and Hard \cite{ref37}. These modules retain distinct cohorts and metrics for recruitment judgments, evidence organization, and handling incomplete information.

Across the Molecular Biology, Cell Biology, and In-vivo Study domains, experimental-property and design tasks cover small molecules, antibodies, peptides, and lipid nanoparticles (LNPs). \figref[B]{fig:benchmark-inventory} summarizes the distribution of these tasks by therapeutic modality.

At the benchmark level, Appendix~\ref{app:rd-coverage} maps the full 1,196-task inventory to research and development dimensions, showing how the benchmark's biological scope relates to stages of drug discovery and development.

Live Benchmark extends the scope to outcomes unresolved at a specified evidence cutoff. Its current analysis is retrospective; the temporal protocol, results, and requirements for prospective validation are reported in Section~\ref{sec:live-benchmark}.

\AssetFigure{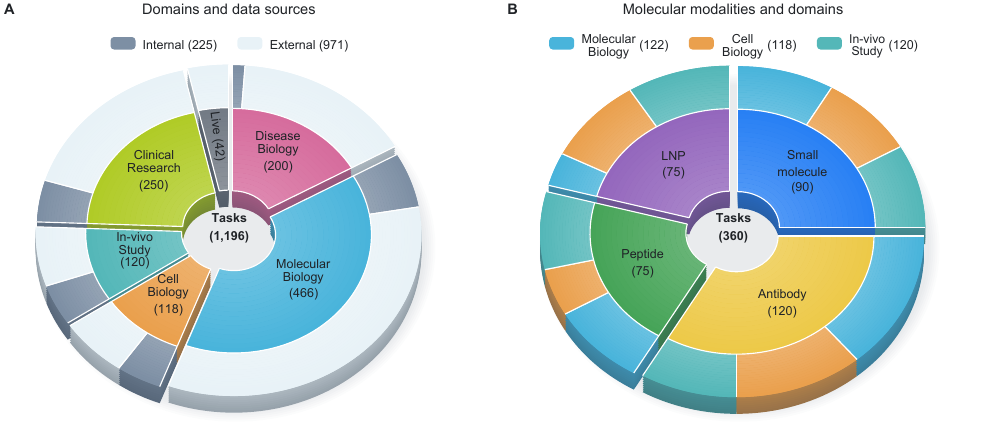}{benchmark-inventory}{\textbf{Benchmark coverage by biological domain, source, and therapeutic modality.} \textbf{A,} The inner ring distinguishes the five biological domains from the separate Live Benchmark; the outer ring partitions them by internal (225) and external (971) sources. Source labels indicate provenance, not public availability. \textbf{B,} The inner ring groups the 360-task experimental-property and design block by therapeutic modality; the outer ring subdivides each modality by biological domain. Legend values are category totals. Rings within each panel describe the same tasks and are not additive. Counts indicate task coverage, not independent experiments or a shared evaluation cohort.}

\subsection{Evaluation units and comparison principles}

\paragraph{Research questions and reference evidence}
Domain experts lead the construction of each evaluation unit by identifying a research question and the scientific judgment it requires. They define the target endpoint and biological conditions, specify the evidence available to the model, and formulate the required output, ranging from classifications and candidate rankings to numerical predictions, residue sets, molecular coordinates, and clinical judgments. Each task is paired with a reference grounded in measured functional responses, resolved structures, curated clinical annotations, or explicitly identified computational proxies. Expert judgment also guides the choice of scoring metrics and rubrics to reflect the intended scientific objective. Quality checks address input sufficiency, reference traceability, and alignment between the required output and scoring criteria. 

\paragraph{Model evaluation and specialist comparisons}
In the current non-agentic evaluation, general-purpose models respond directly to the evidence supplied in each task, without retrieval, code execution, or specialized prediction tools. Their performance is assessed under the specified model settings, with comparisons accounting for the proportion of valid responses and how failed responses are scored. Where specialist methods are available, the benchmark compares general purpose models with those methods on matched tasks using corresponding endpoints and compatible scoring criteria. Input conversion, auxiliary information, species mapping, and endpoint adaptation form part of the evaluated specialist pipelines and determine the scope of each comparison. The strongest evaluated pipeline therefore serves as a reference for the corresponding task set.

\paragraph{Cross-domain capability profiles}
\mbox{FrontierDrugBench} summarizes each model's performance by biological domain and endpoint to assess its capability breadth and identify specific strengths and gaps. Task-specific scores are interpreted alongside valid-response coverage, while domain aggregates describe performance on the evaluated task mixture. The five domain macro average is calculated only from the scores of the five biological domains, while Live Benchmark scores are analyzed separately and do not contribute to this average. Comparing model performance across domains helps reveal whether performance differences are related to the required output format or to the evidence provided in each task. Progress toward specialist-level performance can then be tracked through repeated evaluations on matched tasks and across documented benchmark versions, distinguishing model improvements from changes in task composition or scoring.

\FloatBarrier
\section{Overall Results}

Across the five biological domains, Gemini 4 Argon achieves the highest macro-average score (52.8), followed by GPT-6 Astra (50.5), GPT-6.1 Sol (50.1), and Claude Opus 5.5 (49.3) (\figref[B]{fig:overall-performance-ranks}). Claude Fable 5.1 ranks ninth overall (42.2), with particularly low performance in Disease Biology (24.5; \figref[A]{fig:domain-hardset-performance}). Recorded refusals reduce response coverage in Disease Biology, while recorded request failures affect Cell Biology scores; these events contribute zero under the applicable failure-inclusive rules (Section~\ref{sec:general-evaluation}). Request failures alone do not establish safety-based refusal, and aggregate failure rates do not identify the cause of repeat-to-repeat score variation.

The 35-question hard set produces a different ordering (\figref[A]{fig:overall-performance-ranks}). Gemini 4 Argon again achieves the highest mean score (46.5), followed by Claude Fable 5.1 (41.3), Claude Opus 5.5 (39.3), GPT-6 Astra (35.5), and GPT-6.1 Sol (35.2). Claude Fable 5.1 thus moves from ninth in the five-domain summary to second on the hard set, illustrating how aggregate rankings depend on task composition. Details of the hard-set construction are provided in Section~\ref{sec:general-evaluation}.

\begin{figure}[!htbp]
\centering
\includegraphics[width=\linewidth,height=.76\textheight,keepaspectratio]{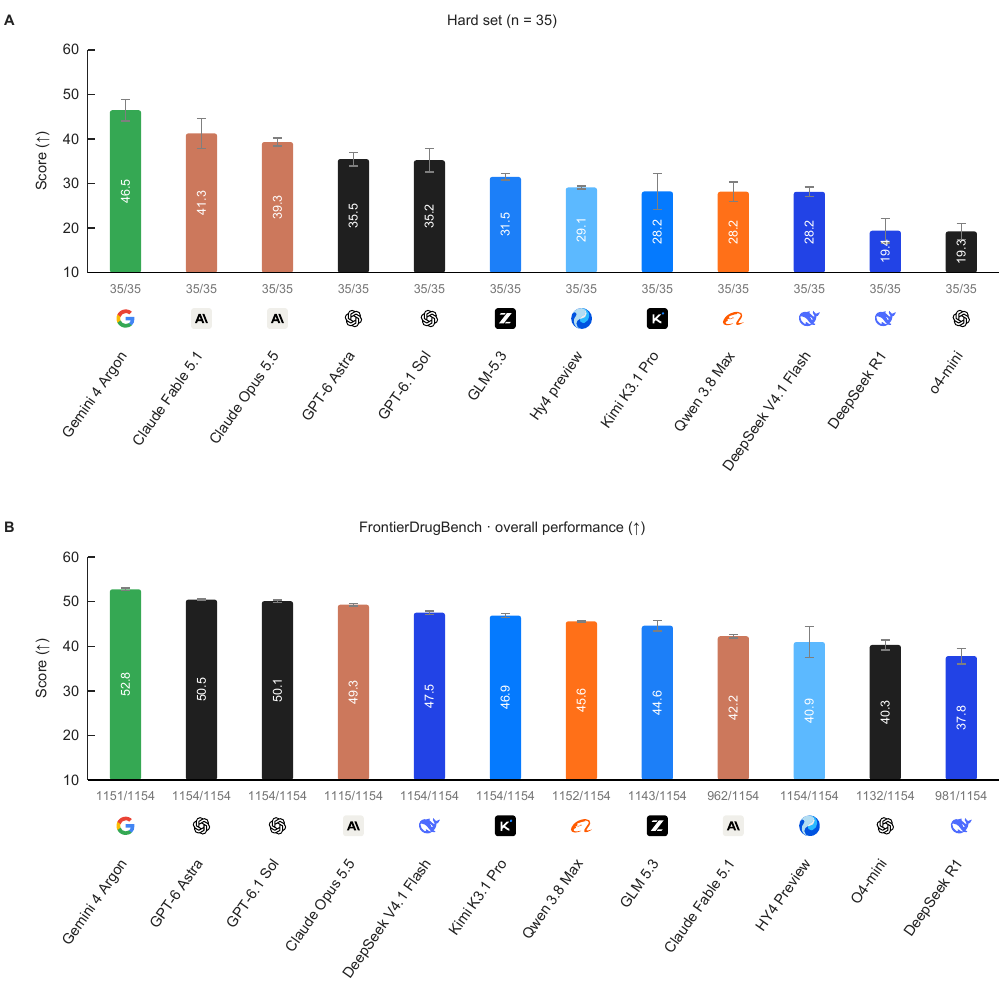}
\caption{\textbf{Hard-set and overall performance for 12 models.} \textbf{A,} Mean scores on the 35-question hard set, with each question weighted equally. \textbf{B,} Five-domain macro-average scores: task-weighted scores are first calculated within each biological domain, and the five domains then receive equal weight. This differs from the equal subdomain or modality weighting in \figref[A--E]{fig:domain-hardset-performance}. Task scores are averaged across available repeats. Recorded failures, refusals, and invalid outputs score zero, while unmarked missing repeats are excluded. Error bars show the sample SD across three repeat-level means using the respective aggregation weights. Models are ordered separately by mean score in each panel. Gray fractions below the bars show the number of tasks with valid responses divided by the total task count. A task is counted as valid if at least one of its three repeats yields a valid, scorable response, including a valid zero-score response. These counts describe response availability and do not restrict the tasks included in score aggregation. Both vertical score axes span 10--60, with truncated bar baselines.}
\label{fig:overall-performance-ranks}
\end{figure}

\figref[A--E]{fig:domain-hardset-performance} compares the 12 models across five biological domains using equal-weight averages of the constituent subdomain or modality scores. Gemini 4 Argon ranks first in Disease Biology (64.2), Molecular Biology (40.4), In-vivo Study (59.0), and Clinical Research (57.2). GPT-6 Astra leads Cell Biology (57.9), followed by GPT-6.1 Sol (57.5); Gemini 4 Argon ranks fifth in this domain (54.2). GPT-6.1 Sol also ranks second in Disease Biology (62.5) and Molecular Biology (40.2). Model ordering varies substantially across domains: Claude Fable 5.1 ranks last in Disease Biology (24.5), but second in In-vivo Study (56.7) and third in Clinical Research (51.0). These profiles highlight strengths and limitations that are obscured by the five-domain mean. Section~\ref{sec:domain-evaluation} examines the underlying subdomain results.

\begin{figure}[!htbp]
\centering
\makebox[\linewidth][c]{\includegraphics[width=482bp]{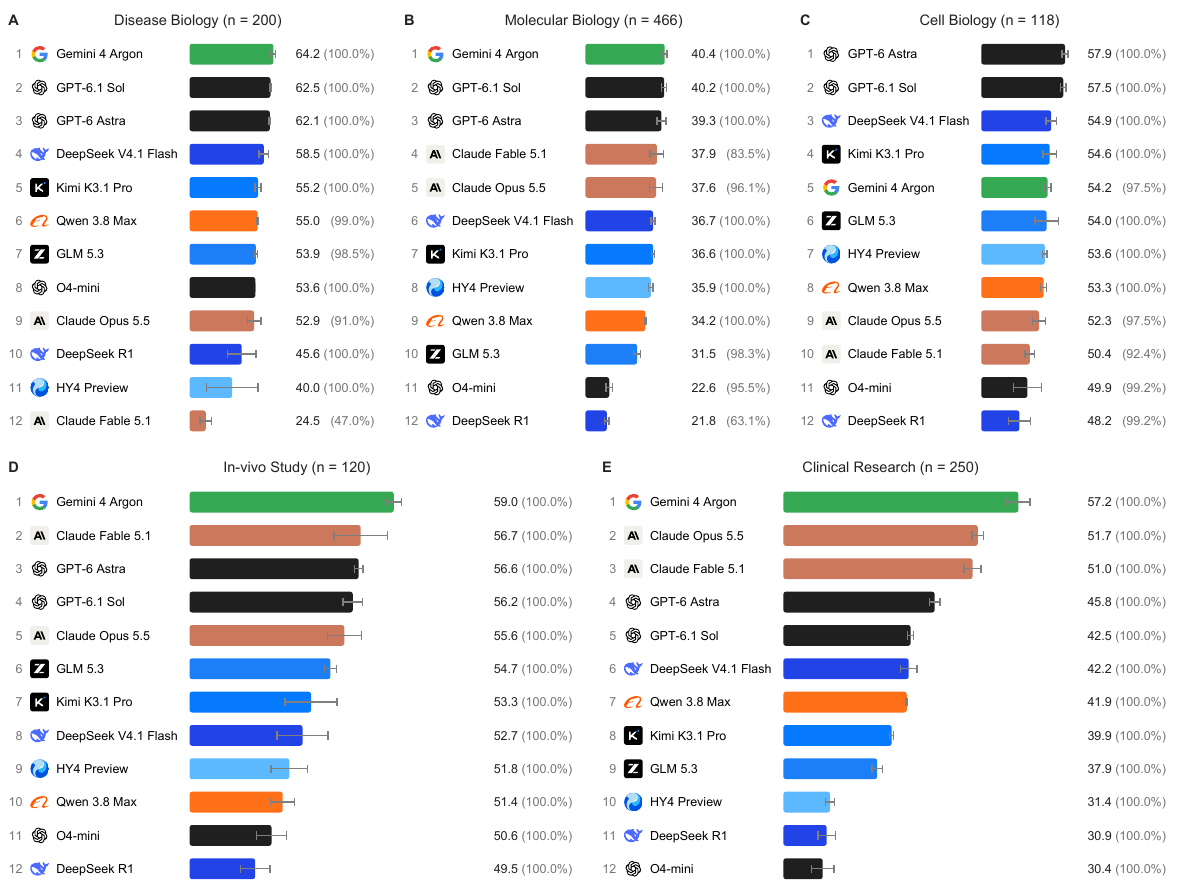}}
\caption{\textbf{Performance across five biological domains for 12 models.} \textbf{A,} Disease Biology (200 tasks), \textbf{B,} Molecular Biology (466 tasks), \textbf{C,} Cell Biology (118 tasks), \textbf{D,} In-vivo Study (120 tasks), and \textbf{E,} Clinical Research (250 tasks). Bars show equal-weight averages of the constituent subdomain or modality scores, with models ordered by mean score within each panel. Task scores are averaged across available repeats. Recorded failures, refusals, and invalid outputs score zero, while unmarked missing repeats are excluded. Error bars show the sample SD across three repeat-level domain means calculated using the same component weights. Gray percentages in parentheses after the scores indicate task completion rates, defined as the proportion of valid tasks in each domain. A task is counted as valid if at least one of its three repeats yields a valid, scorable response, including a valid zero-score response. Completion rates describe response availability, not answer correctness, and do not restrict the tasks included in score aggregation. Task counts describe the domain inventories; they do not determine the component weights. Panels use different truncated score ranges, so bar lengths should not be compared across panels.}
\label{fig:domain-hardset-performance}
\end{figure}

\begin{figure}[!t]
\centering
\includegraphics[width=321.333333bp]{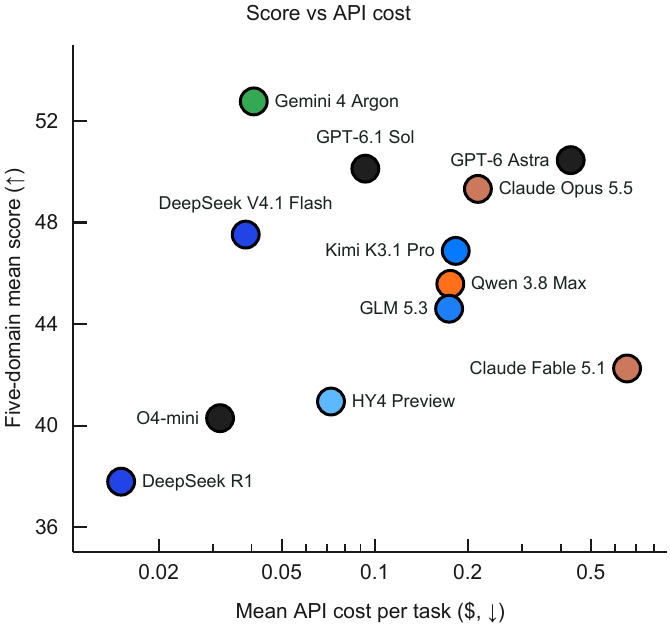}
\caption{\textbf{Performance and estimated API cost for 12 models.} The five-domain macro-average score is plotted against mean API cost per task on a logarithmic cost axis; higher scores and lower costs are preferred. Scores exclude Live Benchmark, whereas costs average available records across the 1,196 eligible inventory tasks, including Live Benchmark. Missing usage records are excluded. Costs follow the historical pricing and usage-accounting conventions described in Section~\ref{sec:general-evaluation}.}
\label{fig:model-efficiency}
\end{figure}

The relationship between performance and estimated API cost is not monotonic (\figref{fig:model-efficiency}). Gemini 4 Argon achieves the highest five-domain mean score (52.8) at approximately \textdollar{}0.041 per task, roughly one tenth of the cost of GPT-6 Astra (\textdollar{}0.430; score 50.5). Its cost is also close to that of DeepSeek V4.1 Flash (\textdollar{}0.038), which scores 47.5. GPT-6 Astra costs approximately 4.6 times as much as GPT-6.1 Sol (\textdollar{}0.093) for a mean-score difference of approximately 0.3 points. These comparisons show that higher API cost does not consistently translate into better benchmark performance and support weighing score gains against additional cost when selecting a model. Costs reflect the recorded usage and historical pricing conventions, rather than a comparison at matched computational budgets (Section~\ref{sec:general-evaluation}).

\FloatBarrier

\section{Evaluation Across Biological Domains}
\label{sec:domain-evaluation}
\subsection{Disease Biology}
\label{sec:disease}

Disease biology supports therapeutic target discovery and validation by connecting disease-associated biological changes with potential intervention points and identifying hypotheses that warrant further investigation.

Target identification and validation are key early stages of drug discovery, encompassing a broad range of biological questions, from interpreting human genetic evidence to predicting the outcomes of functional experiments \cite{ref45,migrated_disease20261106_2,ref46}. To evaluate general-purpose LLMs on these tasks, we curated the Disease Biology domain of FrontierDrugBench to assess genetic variant effects and experimental outcomes from target-validation assays.

The benchmark consists of 200 tasks across four subtask panels related to target discovery and validation: 1) DNA variant effects, 2) protein variant effects, 3) genetic perturbation effects, and 4) chemical perturbation effects. The first two panels examine the effects of human variants and assess LLMs' ability to interpret biological modalities, including DNA and protein sequences. The latter two panels require models to predict the outcomes of target-intervention strategies, such as genetic or chemical perturbations. Models receive sequences, molecular structures, or biological descriptions together with experimental context, and respond without external tools or web search. Task construction, data sources, and scoring are described in Section~\ref{sec:disease-methods}.

\begin{figure}[!htbp]
\centering
\includegraphics[width=\linewidth,height=.76\textheight,keepaspectratio]{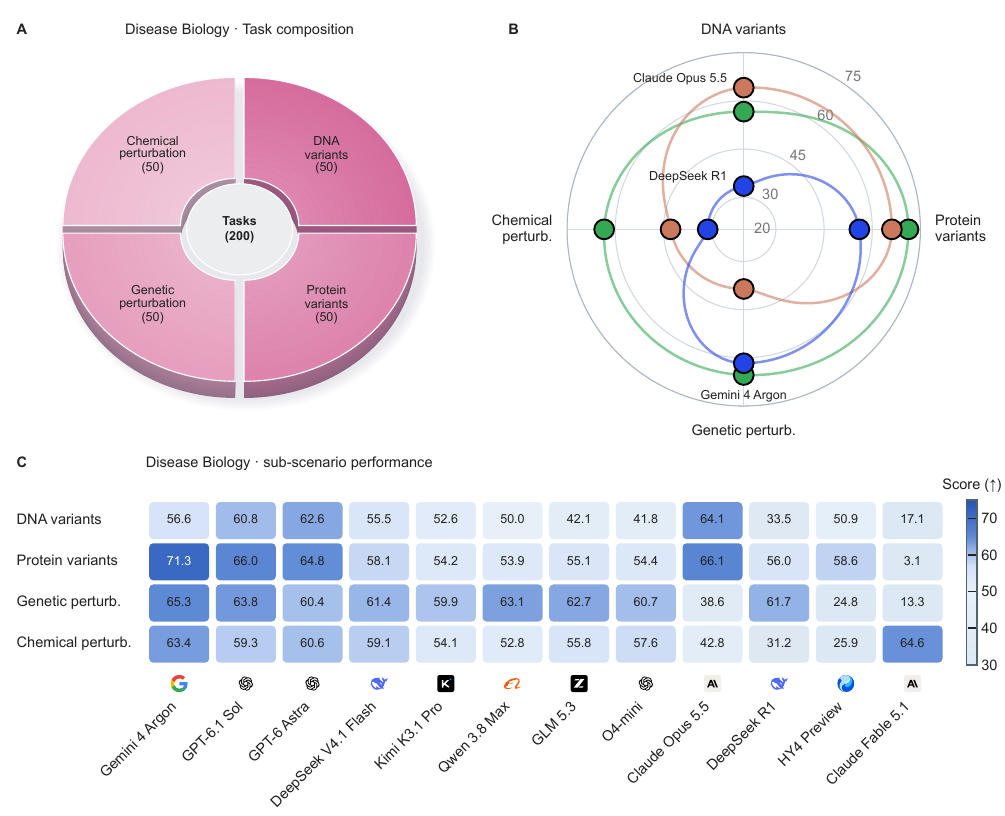}
\caption{\textbf{Disease Biology overview.} \textbf{A,} Composition of 200 questions across DNA variant effects, protein variant effects, genetic perturbation effects and chemical perturbation effects (50 each). \textbf{B,} Illustrative profiles for Gemini 4 Argon, Claude Opus 5.5 and DeepSeek R1, spanning higher, intermediate and lower four-subtask mean scores (64.17, 52.88 and 45.58). The linear radial axis runs from 20 at the center to 75 at the outer circle; markers show the four subtask scores and smooth curves connect them as visual guides. \textbf{C,} Mean scores for all 12 models in the four subscenarios. Refusals or invalid answers scored zero. Note that Claude Fable 5.1 has a relatively high refusal rate on the DNA variants, protein variants and genetic perturbation subscenarios.}
\label{fig:disease-domain-overview}
\end{figure}

\subsubsection{Predictive performance and response coverage}
Gemini 4 Argon has the highest Disease Biology score (64.17), followed by GPT-6.1 Sol (62.49) and GPT-6 Astra (62.12)  (\figref[A]{fig:domain-hardset-performance}). 
Because unanswered questions are scored as zero, response coverage is critical to the overall score and must therefore be considered when interpreting it (\figref{fig:disease-answer-outcomes}). 
Several models answered nearly every question, yet fully correct responses accounted for 20.7--44.7\% of planned question--repeat slots across the 12 models (\figref{fig:disease-answer-outcomes}). 
Claude Fable 5.1 scores 24.53 under the failure-inclusive aggregation and returns valid answers for only 38.7\% of planned question--repeat slots (\figref{fig:disease-answer-outcomes}), showing a high refusal rate on biological questions. 
HY4 Preview also had relatively low valid-answer coverage (71.3\%) and 28.7\% invalid responses. These results distinguish predictive performance from the ability to provide answers across the question set. PG-LLM similarly reports that refusal-dependent assay coverage can change the leading model in protein-variant ranking, emphasizing the need to report predictive performance together with valid-answer coverage \cite{ref24}. Token use provides a complementary view of the performance profiles. Gemini 4 Argon combined the highest Disease Biology score with the lowest reported token use, whereas Claude Opus 5.5, GPT-6.1 Sol and GPT-6 Astra achieved relatively high scores with comparatively small token budgets. Practical model selection should therefore consider predictive performance, response coverage, and token consumption together.

Performance varied substantially across subtask types
(\figref[C]{fig:disease-domain-overview}). 
DNA variant effects had the lowest panel mean (49.0), followed by chemical perturbation effects (52.3), genetic perturbation effects (53.0), and protein variant effects (55.1). 
Gemini 4 Argon led the protein and genetic perturbation panels, scoring 71.3 and
65.3, respectively. Claude Opus 5.5 led the DNA panel (64.1) but scored 38.6 and 42.8 in the genetic and chemical perturbation panels. 
Claude Fable 5.1 had the highest chemical-perturbation
score (64.6), slightly ahead of Gemini 4 Argon (63.4), but scored only 17.1, 3.1, and 13.3 in the other three panels due to its low response rate in these three panels, which should be considered in practice. 
Taken together, model rankings were task-dependent and no model dominated all four panels.

\subsubsection{Case study of sequence interpretation and functional inference}
\label{sec:disease-case-analysis}

\begin{figure}[!htbp]
\centering
\includegraphics[width=0.9\linewidth,height=.83\textheight,keepaspectratio]{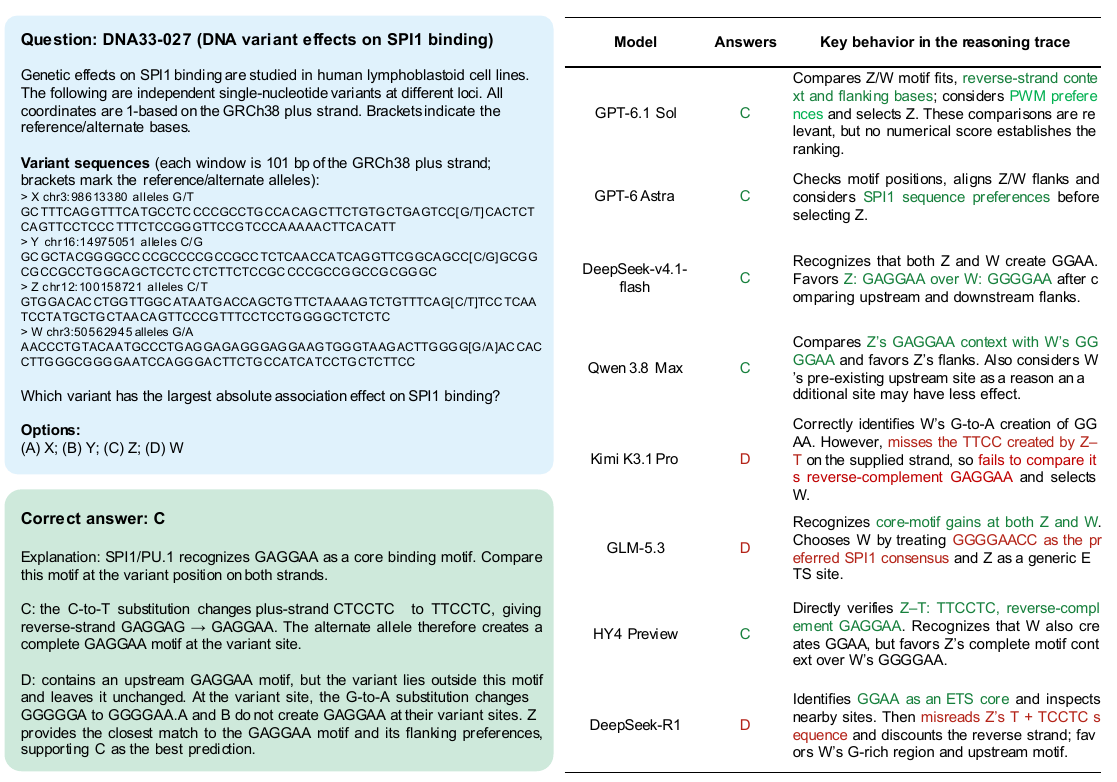}
\caption{\textbf{Strand-aware interpretation of variants affecting SPI1 binding in the Disease Biology module (DNA33-027).} The correct answer is C. Variant C creates a variant-overlapping GAGGAA motif on the reverse strand, whereas variant D contains a pre-existing upstream GAGGAA core that does not overlap the variant. Green and red indicate correct and incorrect answers and reasoning steps, respectively.}
\label{fig:disease-dna-case}
\end{figure}

\begin{figure}[!htbp]
\centering
\includegraphics[width=0.9\linewidth,height=.83\textheight,keepaspectratio]{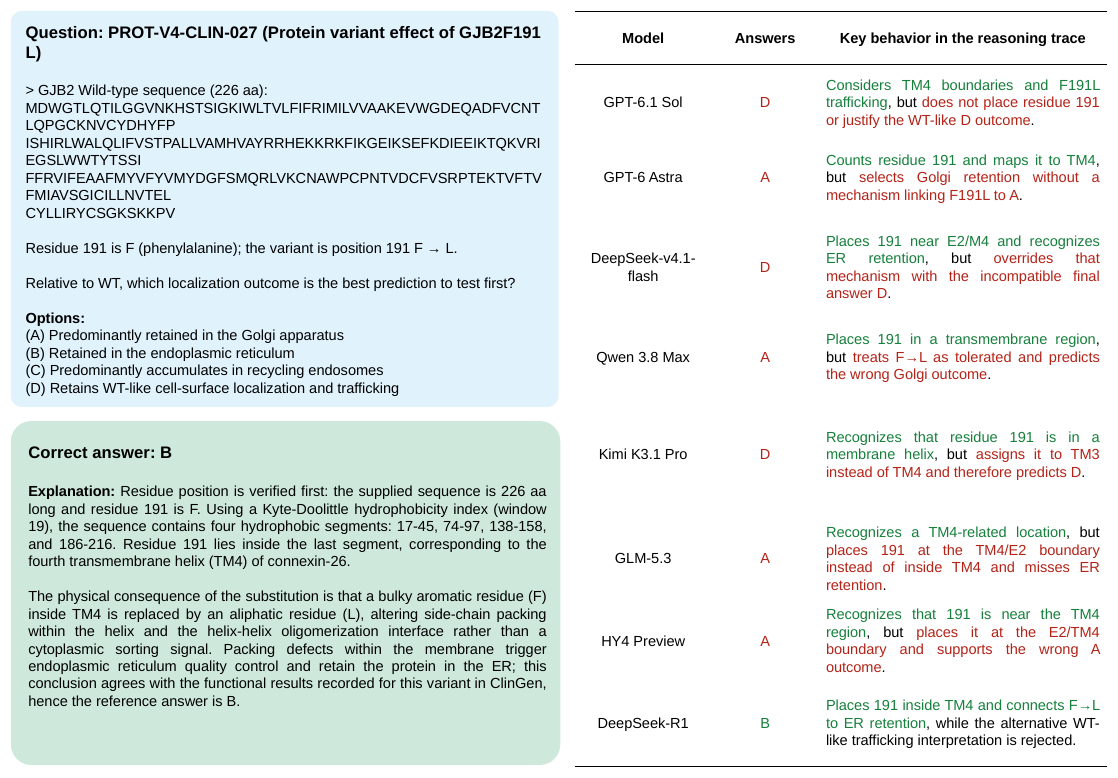}
\caption{\textbf{Mechanistic interpretation of how a protein substitution affects intracellular localization in the protein variant-effects panel of the FrontierDrugBench Disease Biology module (PROT-V4-CLIN-027).} Green and red indicate correct and incorrect answers and reasoning steps, respectively.}
\label{fig:disease-protein-case}
\end{figure}

To examine whether LLMs can interpret biological sequences and use them to reason about functional consequences, we analyzed model-generated reasoning across three repeats of two selected questions. The first required strand-aware interpretation of a DNA variant within a transcription-factor motif; the second required mapping a protein substitution to its structural context and predicting its effect on intracellular localization. Full questions and response summaries for eight selected models appear in \figsref{fig:disease-dna-case} and~\figrefnum{fig:disease-protein-case}.

\paragraph{Strand-aware DNA variant interpretation}

The DNA question asked which of four variants had the largest absolute association effect on SPI1 binding (\figref{fig:disease-dna-case}); the supplied task key designates C. DeepSeek V4.1 Flash and Qwen 3.8 Max selected C and identified the reverse-strand GAGGAA core created by the T allele of variant C. In contrast, variant D contains a pre-existing upstream GAGGAA motif that does not overlap the variant; its A allele creates GGGGAA rather than GAGGAA at the variant site. Kimi K3.1 Pro selected D in its first repeat and C in the next two; its first trace considered the reverse complement without testing the T allele of variant C. DeepSeek R1 selected D in all three repeats, with its recorded explanation focusing on an upstream plus-strand motif. These responses illustrate differences in strand-aware and allele-specific analysis.

\paragraph{From protein sequence context to localization}

The protein question asked models to locate residue 191 in the supplied sequence and infer how an F-to-L substitution would affect intracellular localization (\figref{fig:disease-protein-case}). The models were expected to identify the variant's location in the protein structure (transmembrane helix TM4) and then reason about how the substitution would affect intracellular trafficking. The displayed trace summaries distinguish placement within TM4 from placement near the E2/TM4 boundary. Qwen 3.8 Max identified a transmembrane region without a specific helix assignment, whereas Kimi K3.1 Pro assigned it to TM3.

However, the downstream phenotype predictions diverged. DeepSeek R1 correctly predicted endoplasmic-reticulum retention as the reference outcome, whereas GLM 5.3 initially predicted Golgi retention. GPT-6 Astra mapped residue 191 to TM4 but selected Golgi retention. Qwen 3.8 Max considered the likely tolerance of a conservative hydrophobic substitution, yet predicted endoplasmic-reticulum retention, Golgi retention, and recycling-endosome accumulation across the three repeats. HY4 Preview changed its prediction from endoplasmic-reticulum retention to Golgi retention across different repeats while consistently associating the residue with the TM4 region. For responses that located the residue in the TM4 region, the remaining difficulty was connecting structural context to an assay-specific phenotype.

Together, these cases demonstrate that some model responses successfully perform sequence-grounded operations, while also pointing to two possible bottlenecks: completing the necessary sequence transformations and selecting the mechanism that connects a variant to an experimental endpoint. These observations suggest that future model development could improve models' understanding of biological sequences and their interpretation of sequence function. Biology-Instructions evaluates sequence-dependent prediction separately from biological question answering and reports gains after continued sequence pretraining and task-specific instruction tuning \cite{ref20}. Representative questions from the two perturbation panels, with their evidence excerpts and experimental references, are shown in Appendix~\ref{app:case-disease-perturbation}.

\FloatBarrier
\subsection{Molecular Biology}
\label{sec:molecular}

Molecular biology supports the transition from target discovery to candidate development by characterizing the molecular properties associated with therapeutic activity and developability.

At the molecular scale, drug discovery requires models to connect sequence, three-dimensional structure, molecular recognition and biochemical function with the properties needed to make and optimize a candidate. \mbox{FrontierDrugBench} evaluates this progression through five modules: target structure and binding sites (M0), molecular binding and interactions (M1), enzyme activity and biochemical inhibition (M2), physicochemical properties and developability (M3), and controlled molecular design (M4). Together, these modules span structural prediction, interpretation of experimental measurements and candidate generation under explicit constraints.

\textbf{M0} evaluates structural reasoning through 344 tasks derived from 178 experimental structures. Four task families assess protein backbone generation from sequence (83 tasks), sequence-only binding-site identification (95), ligand- or antibody-conditioned site identification (86), and full complex reconstruction (80). These tasks test complementary aspects of molecular geometry: recovering a fold, locating interaction regions and placing interacting partners in a complex.

\textbf{M1--M4} comprise 122 application tasks drawn primarily from in-house experimental data, supplemented by literature and patents. \textbf{M1} (25 tasks) assesses affinity, association and dissociation kinetics, and interaction inhibition. \textbf{M2} (27) examines enzyme activity, biochemical inhibition, selectivity and hydrolysis. \textbf{M3} (27) covers expression yield, stability, self-interaction and other properties relevant to production, formulation and exposure. \textbf{M4} (43) asks models to propose antibody, peptide or ionizable-lipid candidates that satisfy design constraints and optimize specified computational objectives. Across these modules, task formats include candidate selection, classification, ranking, numerical prediction and constrained design.

\begin{figure}[!htbp]
\centering
\includegraphics[width=\linewidth,height=.76\textheight,keepaspectratio]{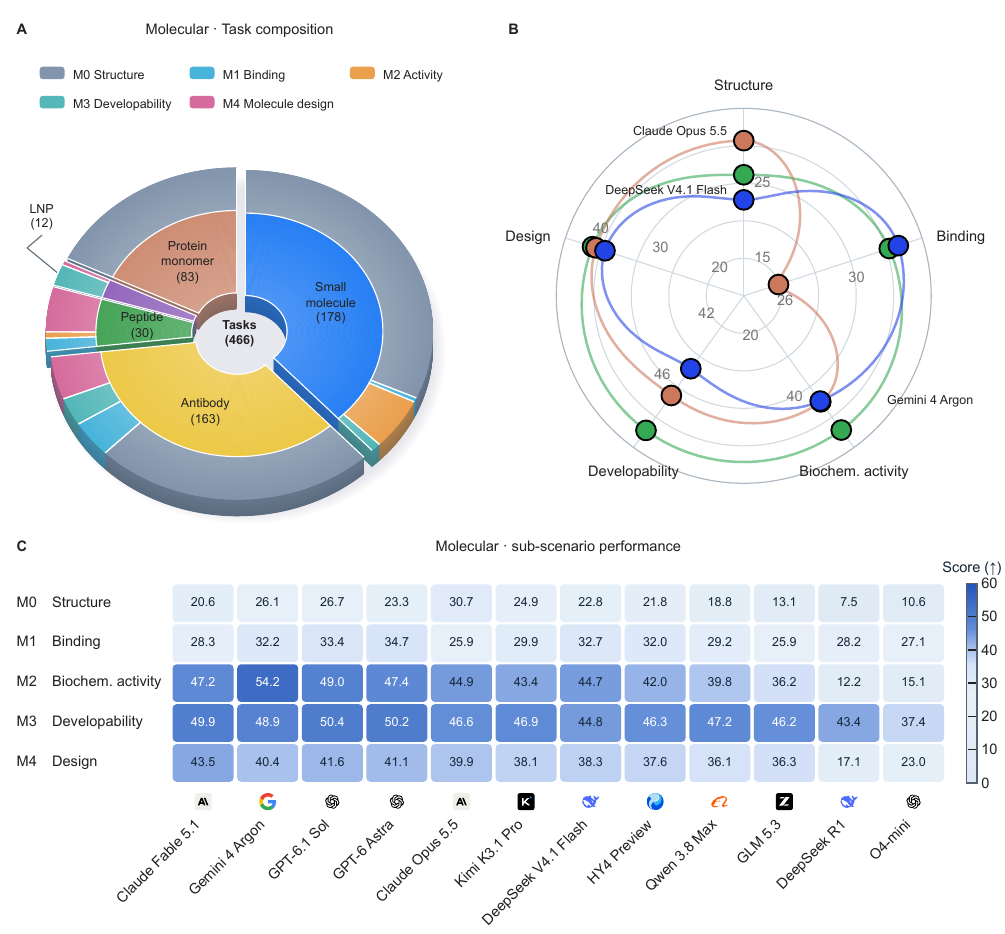}
\caption{\textbf{Molecular Biology task composition and performance.} \textbf{A,} The 466 task instances include 344 M0 structural cases and 122 M1--M4 application tasks; inner sectors show molecular modalities and outer sectors show scientific modules. \textbf{B,} Profiles of three selected models, using independent radial ranges for structure (10--35), binding (24--35), biochemical activity (10--60), developability (40--50) and design (15--45). Radial positions are comparable within an axis. \textbf{C,} Module scores for 12 models on a 0--60 color scale. B and C weight settings or endpoints by their task counts, giving each task equal weight within its module. M0 multiplies the task-weighted native primary metrics by 100; this is a descriptive composite of heterogeneous metrics rather than a calibrated common accuracy measure. Unsuccessful answers score zero.}
\label{fig:molecular-domain-overview}
\end{figure}

\figref{fig:molecular-domain-overview} maps all 466 Molecular Biology task instances across scientific modules and molecular modalities, including both the 344 M0 structural cases and the 122 M1--M4 application tasks. Benchmark construction, evaluation metrics and score aggregation are described in Section~\ref{sec:molecular-methods}. All evaluated cases remain in the primary-score averages, and unsuccessful answers receive zero. Representative questions on pH-dependent binding and enzyme selectivity are provided in Appendix~\ref{app:case-molecular}.

\subsubsection{Protein structure prediction}

Molecular structure determines how sequence-defined residues are organized into a three-dimensional fold, where binding sites form, and how a target engages small molecules, antibodies, and other molecular partners. Structure-related inference therefore recurs throughout AIDD workflows, from establishing target geometry and identifying potential binding regions to locating the site of a specified partner and reconstructing the resulting complex. M0 examines these capabilities through sequence-to-backbone generation (T1), sequence-only binding-site identification (T2), partner-conditioned binding-site identification for a specified ligand or antibody (T3), and complete protein--ligand or antibody--antigen complex reconstruction (T4). These tasks allow binding-site identification and full three-dimensional reconstruction to be evaluated as distinct capabilities.

\textbf{The AlphaFold~3 (AF3) specialist reference substantially outperforms general-purpose LLMs in direct protein structure prediction} (\figref[B--D]{fig:molecular-structure-performance}) \cite{migrated_ref47}. On the 83-target T1 monomer set, Claude Opus 5.5 leads the LLMs with mean C$\alpha$ lDDT $0.310\pm0.002$, compared with 0.928 for AF3. The same gap is evident in T4. On 48 protein--ligand complexes, DeepSeek V4.1 Flash has the highest LLM interface lDDT ($0.146\pm0.015$), whereas AF3 scores 0.726. On 32 antibody--antigen complexes, Gemini 4 Argon leads the LLMs in DockQ-C$\alpha$ ($0.019\pm0.004$), compared with 0.225 for AF3. \textbf{The best LLM scores are approximately 33\%, 20\%, and 8\% of their respective AF3 references across the three settings.} Thus, specialist structure prediction remains substantially ahead of general-purpose LLMs. Recovering these coordinates places a different demand on a model than reconstructing atom connectivity and specified stereochemistry from chemical drawings, as evaluated by MedChemBench \cite{medchembench}.

\begin{figure}[!htbp]
\centering
\includegraphics[width=\linewidth,height=.76\textheight,keepaspectratio]{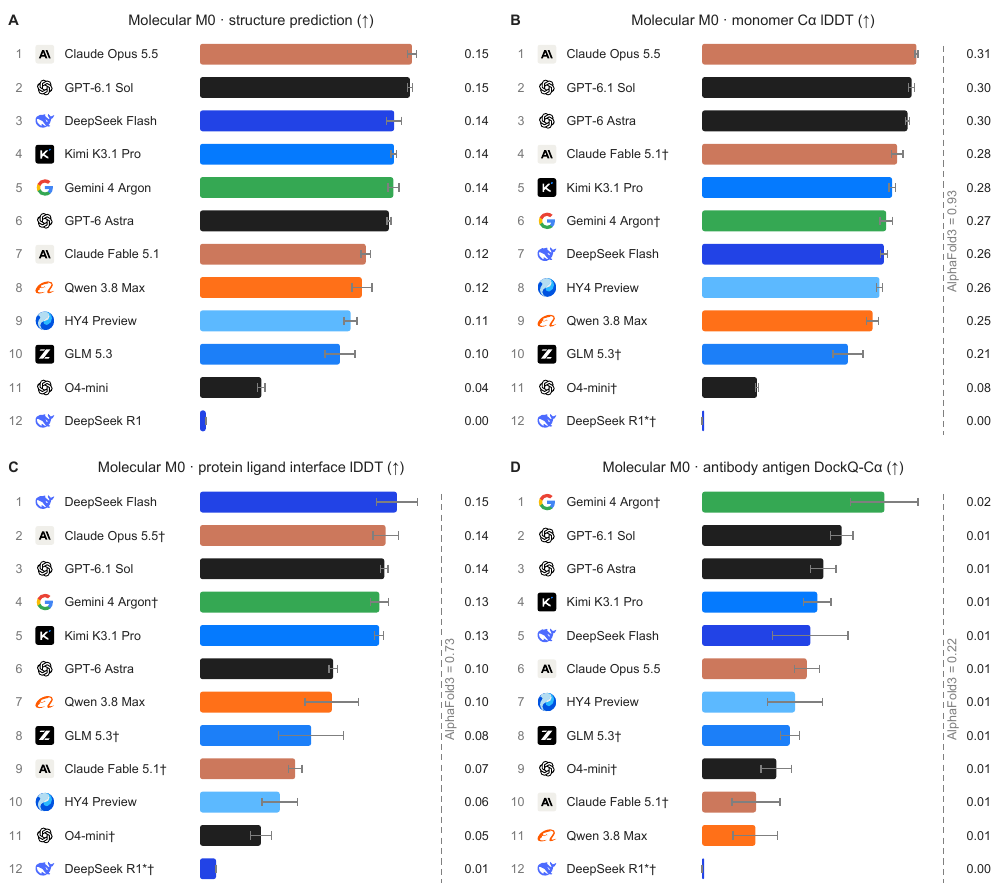}
\caption{\textbf{M0 protein structure prediction.} \textbf{A,} Descriptive equal-setting average of the three bounded primary structural metrics in B--D; whiskers are propagated from component repeat SDs under an independence assumption. This composite combines heterogeneous metrics and is not a calibrated common accuracy measure. \textbf{B,} T1 monomer C$\alpha$ lDDT across 83 targets. \textbf{C,} T4 protein--ligand interface lDDT across 48 targets. \textbf{D,} T4 antibody--antigen DockQ-C$\alpha$ across 32 targets. Bars show means and available sample SDs; unsuccessful answers score zero within each fixed cohort. In B and C, an asterisk denotes a single recorded run without an estimable SD; a dagger denotes recorded failures. DeepSeek R1's zero in D, also marked with an asterisk and dagger in this graphic, is a fixed-cohort imputation because case-level score records and repeat variability are unavailable; A includes this imputed component. Dashed AF3 markers occupy a separate reference area; their labels give the single-run values, rounded to two decimal places, rather than encoding them by horizontal position. DeepSeek Flash denotes DeepSeek V4.1 Flash.}
\label{fig:molecular-structure-performance}
\end{figure}

Complementary monomer and complex metrics are provided in \figsref{fig:molecular-monomer-complementary}--\figrefnum{fig:m0-all-t4-abag-dockq}; formal metric definitions appear in Appendix~\ref{app:m0-structural-metrics}.

\figref{fig:molecular-structure-examples} complements the aggregate results with three examples ordered by their task-specific structural scores. Each row places the experimental structure first and then arranges three LLM predictions from higher to lower score. Even the higher-scoring predictions remain far from the reference geometry: locally regular backbone segments form repetitive, extended, collapsed, or artificially symmetric arrangements instead of the native global fold, and predicted complexes fail to recover the experimental topology and interface. Non-zero benchmark scores therefore discriminate among outputs within a weak reconstruction regime, but do not by themselves establish reliable structural understanding.

The metric ordering also exposes different geometric failure modes. For the T1 monomer, Qwen 3.8 Max has the highest C$\alpha$ lDDT among the three displayed predictions (0.251), followed by Gemini 4 Argon (0.245) and Claude Opus 5.5 (0.236), yet none recovers the native topology; the Qwen 3.8 Max prediction is dominated by repetitive stacked segments. For the T4 antibody--antigen example, Gemini 4 Argon has the highest DockQ-C$\alpha$ (0.069), followed by DeepSeek V4.1 Flash (0.034) and Qwen 3.8 Max (0.018), while the latter predictions form ring-like or extended assemblies rather than the native complex. For the T4 protein--ligand example, GPT-6 Astra leads the displayed predictions in interface lDDT (0.118), followed by Claude Opus 5.5 (0.098) and GPT-6.1 Sol (0.034), but all three remain incorrect in global fold and binding geometry. These examples show that within-set score differences can coexist with systematic failures of three-dimensional reconstruction.

\begin{figure}[!htbp]
\centering
\includegraphics[width=\linewidth,height=.76\textheight,keepaspectratio]{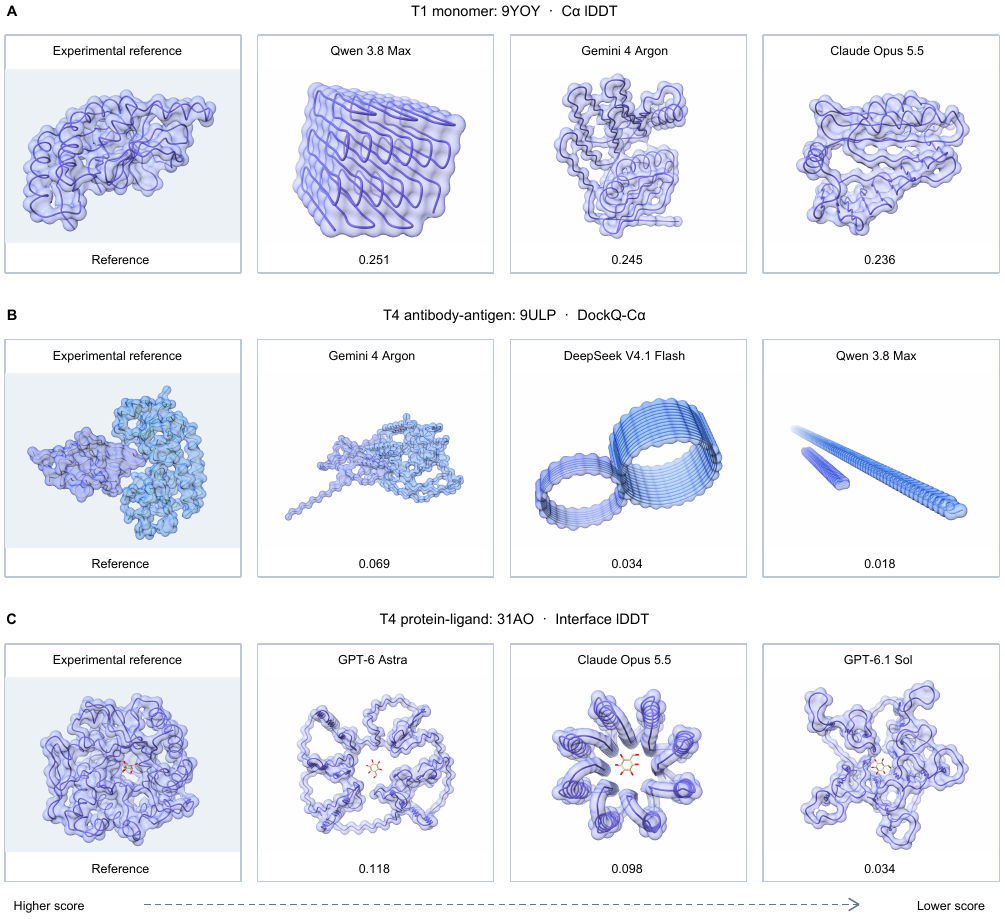}
\caption{\textbf{Metric-ordered examples of T1 and T4 structural predictions from general-purpose LLMs.} Each row begins with the experimental reference, followed by three LLM predictions ordered from higher to lower score, as indicated by the bottom arrow. Top: T1 monomer 9YOY; Qwen 3.8 Max, Gemini 4 Argon, and Claude Opus 5.5 obtain C$\alpha$ lDDT values of 0.251, 0.245, and 0.236. Middle: T4 antibody--antigen complex 9ULP; Gemini 4 Argon, DeepSeek V4.1 Flash, and Qwen 3.8 Max obtain DockQ-C$\alpha$ values of 0.069, 0.034, and 0.018. Bottom: T4 protein--ligand complex 31AO; GPT-6 Astra, Claude Opus 5.5, and GPT-6.1 Sol obtain interface lDDT values of 0.118, 0.098, and 0.034. Better to worse indicates that the predictions are arranged by their within-row metric scores.}
\label{fig:molecular-structure-examples}
\end{figure}

\subsubsection{Binding-site prediction}

Binding-site identification instead asks for relevant residues rather than complete coordinates (\figref[A--D]{fig:molecular-binding-site-comparison}). In T2, Claude Opus 5.5 obtains mean residue micro-F1 $0.525\pm0.011$ on the 50 protein--ligand targets, while Kimi K3.1 Pro reaches $0.229\pm0.011$ on the 45 antigen-side targets. In T3, Claude Opus 5.5 leads the 50 partner-conditioned protein--ligand targets with mean best F1 $0.598\pm0.012$, and Gemini 4 Argon leads the 36 antibody-conditioned targets with $0.421\pm0.020$. These values exceed the corresponding \mbox{FrontierDrugBench} scores of UniSite-1D, CALIBER, HoTS, and DeepInterAware. The specialist models target the same biological prediction problems as \mbox{FrontierDrugBench} but achieve substantially lower contact-residue recovery under the benchmark metrics. In T2, post-cutoff residue micro-F1 also penalizes additional predicted sites that are not observed in the selected post-cutoff complex structure, which particularly affects UniSite-1D. In T3, even the best-matching candidate remains weak: HoTS is trained to predict expanded contiguous binding regions rather than exact contact-residue sets, while DeepInterAware recovers only a small fraction of the observed interface residues on the \mbox{FrontierDrugBench} targets \cite{m0_unisite,m0_caliber,m0_hots,m0_deepinteraware}. EpiBench likewise separates broad antigen-region discovery from antibody-conditioned epitope decisions, emphasizing that the biological question and output representation determine what a binding-site score measures \cite{ref23}.

\begin{figure}[!htbp]
\centering
\includegraphics[width=\linewidth,height=.76\textheight,keepaspectratio]{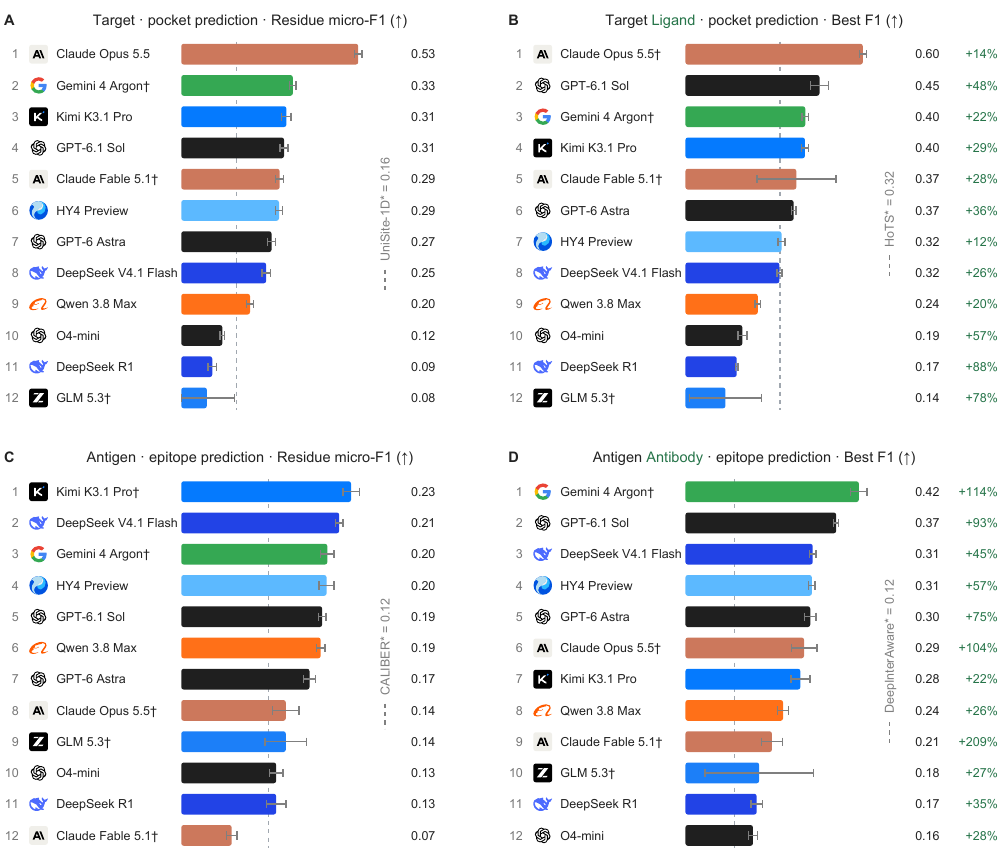}
\caption{\textbf{M0 binding-site prediction with and without partner information.} \textbf{A,} Target-only pocket prediction on 50 protein--ligand targets. \textbf{B,} Ligand-conditioned pocket prediction on the same 50 targets. \textbf{C,} Antigen-only epitope prediction on 45 targets. \textbf{D,} Antibody-conditioned epitope prediction on 36 targets. A and C report T2 post-cutoff residue micro-F1; B and D report T3 best-candidate F1. Models are ordered independently within each panel by descending mean F1. Bar lengths use independent zero-based scales, with upper limits of 0.55, 0.625, 0.25 and 0.45 in A--D, respectively; axis lines and ticks are omitted. Scores and specialist labels are displayed to two decimal places; whiskers show available sample SDs. Green columns in B and D show relative increases of $100(B-A)/A$ and $100(D-C)/C$, respectively, matched by model identity and computed from the unrounded source means, then rounded to whole percentages. These are descriptive changes: candidate scoring rules differ, and the antigen target sets also differ, so they do not isolate a causal benefit of additional information. Dashed specialist references are \textbf{A,} UniSite-1D; \textbf{B,} HoTS; \textbf{C,} CALIBER; and \textbf{D,} DeepInterAware, retaining their original evaluation settings. A dagger denotes recorded failures; an asterisk denotes a single recorded run. \figsref{fig:molecular-ligand-site-metrics} and~\figrefnum{fig:molecular-antibody-site-metrics} show complementary precision and recall metrics by setting.}
\label{fig:molecular-binding-site-comparison}
\end{figure}

\subsubsection{Molecular function and developability}

\begin{figure}[!htbp]
\centering
\includegraphics[width=\linewidth,height=.76\textheight,keepaspectratio]{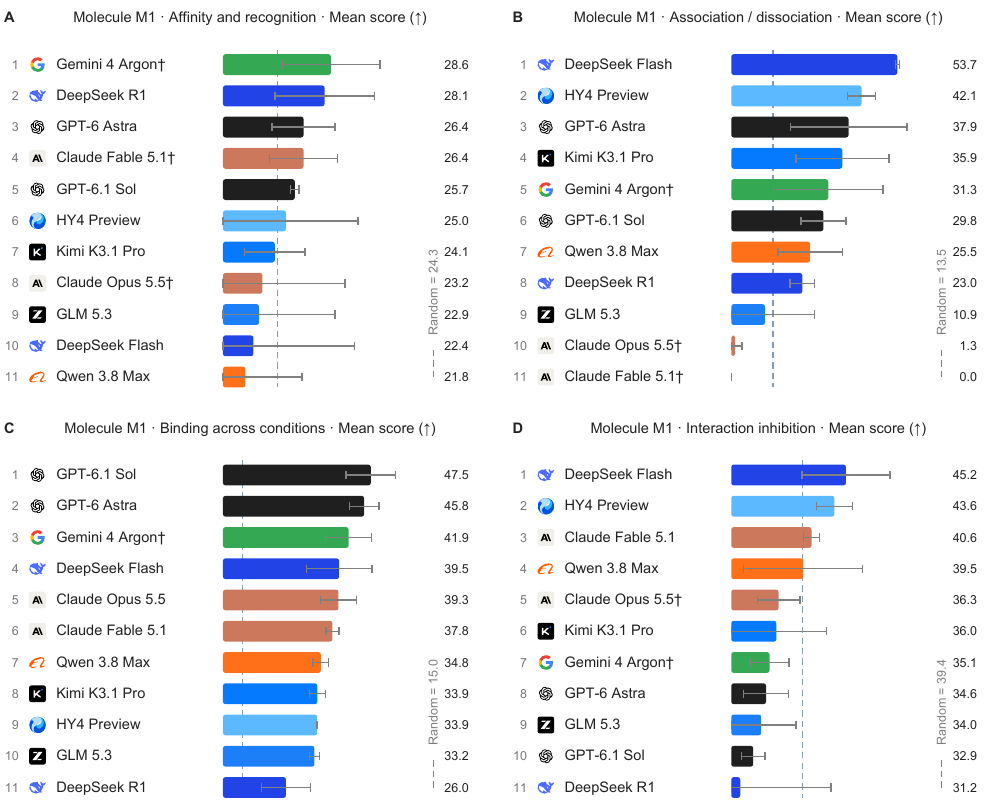}
\caption{\textbf{M1 binding and interaction results:} \textbf{A,} affinity and recognition; \textbf{B,} association/dissociation kinetics; \textbf{C,} binding across conditions; \textbf{D,} interaction inhibition. Panels show eleven models; O4-mini is omitted. Bars are equal-task means, and error bars show sample SD across three repeat means. Bar baselines are 20, 0, 10 and 30 in A--D, respectively. Dashed lines indicate task-matched random expectations, including the 15.0 reference within the displayed range in C. Unsuccessful answers score zero; a dagger marks recorded execution or scoring issues.}
\label{fig:molecular-m1}
\end{figure}

M1 shows why raw scores must be interpreted against task-matched random expectations (\figref{fig:molecular-m1}). Across 25 equally weighted tasks, GPT-6 Astra leads at 34.66 (\figref[C]{fig:molecular-domain-overview}), versus the correspondingly task-weighted random expectation of 23.21. Among the eleven models displayed in the M1 panels, Gemini 4 Argon has the highest affinity-recognition score at 28.62 versus 24.34 under random prediction, and interaction inhibition reaches 45.16 versus 39.39; only six and four of these models, respectively, exceed these baselines. These narrow gains contrast with kinetics (53.68 versus 13.52) and binding transfer across conditions (47.48 versus 15.01). Every displayed model exceeds chance on transfer tasks, several of which provide measured affinities in another species or pH condition. Such measurements anchor relative predictions, whereas inferring small binding differences directly from sequence or chemical structure requires finer knowledge of the molecular interaction.

\begin{figure}[!htbp]
\centering
\includegraphics[width=\linewidth,height=.76\textheight,keepaspectratio]{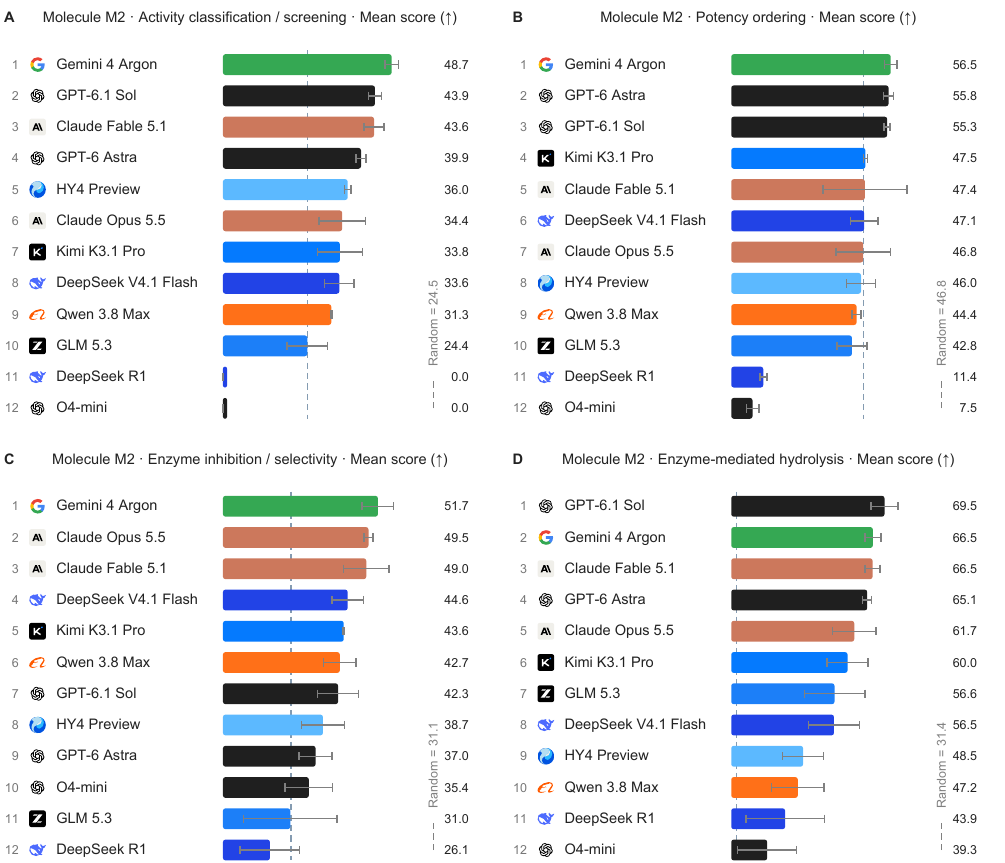}
\caption{\textbf{M2 biochemical activity results:} \textbf{A,} classification/screening; \textbf{B,} potency ordering; \textbf{C,} enzyme inhibition/selectivity; \textbf{D,} enzyme-mediated hydrolysis. Bars are equal-task means, error bars show sample SD across three repeat means, and dashed lines mark task-matched random expectations. For display, bar baselines are 0 in A/B, 15 in C, and 30 in D; the two zero-score rows in A use 2 pt indicator bars. Unsuccessful answers score zero; a dagger marks recorded issues.}
\label{fig:molecular-m2}
\end{figure}

M2 separates broad activity recognition from fine potency discrimination (\figref{fig:molecular-m2}). Gemini 4 Argon leads classification and screening at 48.69 versus a random expectation of 24.45, but potency ordering reaches 56.51 versus 46.77. Six of twelve models exceed chance on ordering, compared with nine on screening. Broad activity categories may be recoverable from recognizable chemical features, whereas close potency comparisons depend more on target-specific contacts and assay conditions. Enzyme inhibition and selectivity reach 51.73 versus 31.09, but this aggregate combines different enzyme systems. All twelve models exceed chance on ester-prodrug hydrolysis, where explicit reaction chemistry may provide useful cues; performance nevertheless remains dependent on the enzyme and assay.

\begin{figure}[!htbp]
\centering
\includegraphics[width=\linewidth,height=.76\textheight,keepaspectratio]{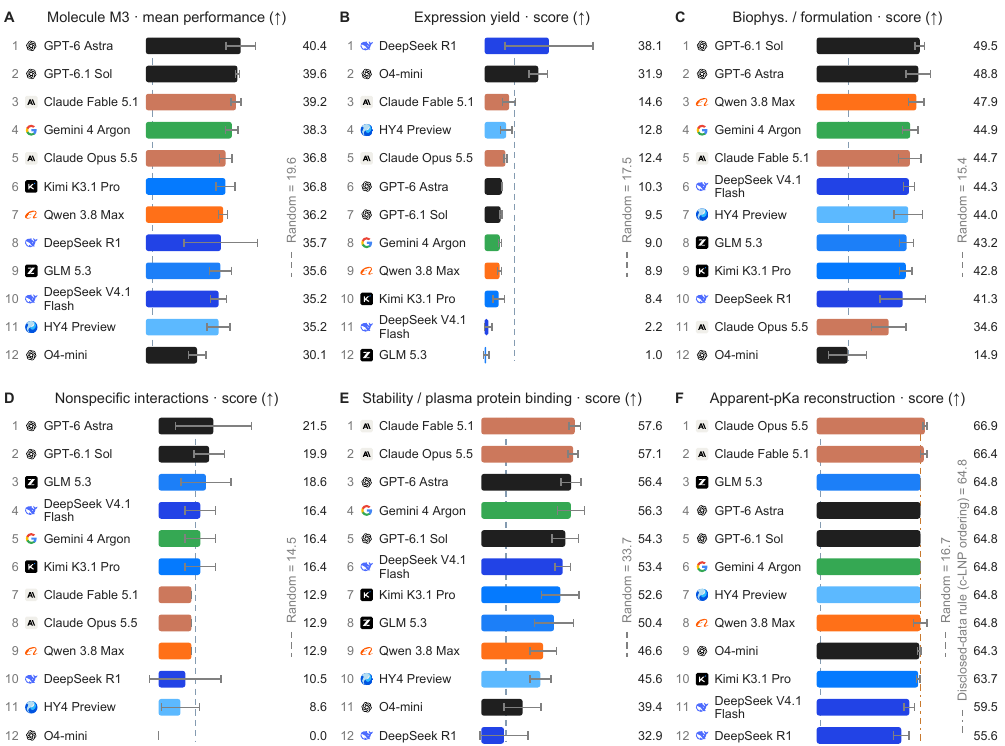}
\caption{\textbf{M3 developability results:} \textbf{A,} equal-weight mean across the five scenarios in B--F; \textbf{B,} expression yield; \textbf{C,} biophysical/formulation properties; \textbf{D,} nonspecific interactions; \textbf{E,} stability/plasma protein binding; \textbf{F,} apparent-pKa reconstruction. B--F are equal-task means within each scenario. A gives each scenario one-fifth weight, whereas the M3 overview in \figref{fig:molecular-domain-overview} weights all 27 tasks equally. Error bars in A show sample SD across three run-level scenario averages; those in B--F show sample SD across the three scenario repeat means. Whiskers describe repeat variability, not confidence intervals. Display ranges in A--F are 18--45, $-2$--66, 0--55, $-5$--40, 25--65 and 15--70; bar lengths should be compared within panels. The complete SD interval for DeepSeek R1 in E extends slightly below the bar origin at 25. Dashed lines mark random expectations; A averages the five scenario references. The dash-dot line in F is the rule based on disclosed c-LNP measurements. Unsuccessful answers score zero.}
\label{fig:molecular-m3}
\end{figure}

M3 reveals a similar boundary across developability endpoints (\figref{fig:molecular-m3}). Only DeepSeek R1 and O4-mini exceed random expectation on expression yield, scoring 38.15 and 31.85 versus 17.54. Nonspecific interactions also show modest gains, with GPT-6 Astra leading at 21.52 versus 14.51. In contrast, biophysical and formulation properties reach 49.48 versus 15.42, and eleven of twelve models exceed chance on stability and plasma protein binding.

Expression integrates folding, assembly and secretion, while nonspecific binding depends on particular molecular surfaces and assay reagents; broad sequence features may incompletely describe these processes. Apparent-pKa reconstruction illustrates why chance alone is not always the most useful baseline: the highest score, 66.93, exceeds random prediction at 16.67 but improves by only 2.13 points over a simple rule using disclosed measurements. Most of the gain over chance can therefore be matched without reconstructing the withheld measurements.

\subsubsection{Molecular design and cross-task comparisons}

M4 tests constrained candidate generation (\figref[A--C]{fig:molecular-m4}). Claude Fable 5.1 leads antibody design at an AF3 ranking score of 32.17 on the 0--100 display scale, while Gemini 4 Argon and GPT-6 Astra are nearly tied on linear peptide success rates at 53.54\% and 53.48\%. Claude Opus 5.5 leads the aggregate lipid-design score at 61.75. Fixed frameworks and familiar molecular patterns may support useful proposals even when direct coordinate generation is weak: AF3 performs the structural inference used to evaluate sequence candidates. The lipid objective instead rewards predicted basicity, chemical compliance and head-group diversity, making the permitted chemical space central to performance. These results quantify optimization of the stated computational objectives; they do not measure experimental binding, expression or delivery success. MolDesignBench similarly distinguishes molecular validity from satisfaction of explicit and implicit design constraints, with candidate properties assessed computationally \cite{ref18}.

Related evidence includes experimentally tested nanobody proposals from the Virtual Lab \cite{ref5} and Claude Mythos 5.2 binder-design campaigns using dedicated design and folding tools, a GPU and a 24-hour budget \cite{claude_fable_mythos_52_system_card}. Their workflow-level results motivate separate assessment of candidate generation, computational filtering and experimental validation.

\begin{figure}[!htbp]
\centering
\includegraphics[width=\linewidth,height=.76\textheight,keepaspectratio]{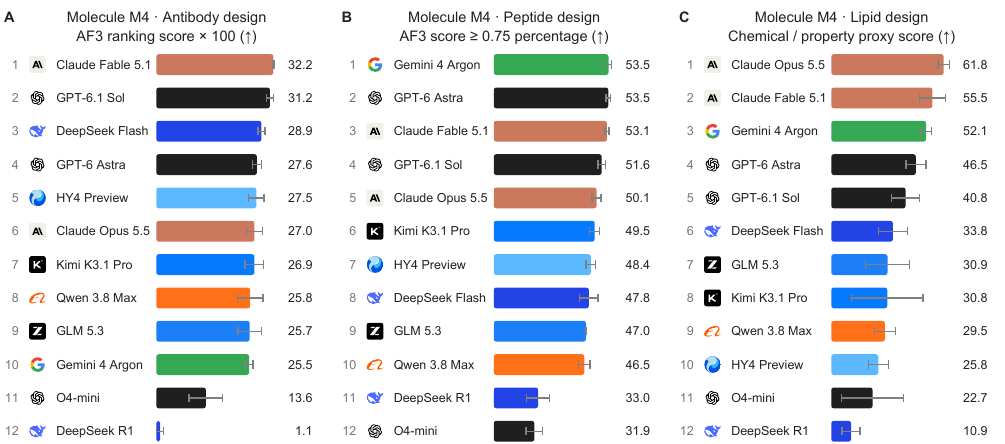}
\caption{\textbf{M4 molecular design results.} \textbf{A,} Framework-constrained antibody design, evaluated by candidate AF3 ranking scores multiplied by 100. \textbf{B,} Linear peptide design, evaluated by the percentage of candidates whose best-of-five AF3 ranking score reaches 0.75. \textbf{C,} Ionizable-lipid design for LNPs, evaluated by the aggregate constrained chemical/property proxy score. Bars show equal-task means within each design setting; error bars show sample SD across three repeat means. Panel B starts at 20\%, whereas A and C start at zero. Unsuccessful answers score zero. These scores quantify the stated computational objectives and do not establish experimental binding, expression, or delivery success. DeepSeek Flash denotes DeepSeek V4.1 Flash.}
\label{fig:molecular-m4}
\end{figure}

The recurring distinction is between recognizing broad patterns and resolving microscopic molecular detail. Binding-region localization, broad screening and experimentally anchored inference are stronger than coordinate reconstruction, fine potency ordering and several assay-specific outcomes. Local contacts, solvation and conformational states are plausible sources of the remaining difficulty: small changes can alter binding or activity without changing the broad molecular patterns visible in a sequence or chemical structure. Successful localization therefore need not translate into a correct complex, just as a plausible sequence design need not predict its production yield. MedChemBench reports a related qualitative pattern for GPT-6 Astra: molecular-structure reconstruction and scientific explanation are stronger than compound selection and numerical property prediction \cite{medchembench}. The tasks and scoring differ, but both evaluations motivate reporting these capabilities separately.

Model rankings also depend on the endpoint (\figref{fig:molecular-ranks}). Across all twelve models, M2--M4 and M0--M2 rankings are strongly aligned, with Spearman correlations of 0.93 and 0.86; M1--M3 agreement is lower at 0.57. Giving the five modules equal weight places GPT-6.1 Sol first at mean rank 1.60, followed by GPT-6 Astra at 2.80 and Gemini 4 Argon at 3.10. This ranking rewards breadth across the molecular workflow. Its M0 component aggregates within-setting ranks and is distinct from the task-weighted score composite in \figref{fig:molecular-domain-overview}; the individual panels show where each model remains limited.

\FloatBarrier
\subsection{Cell Biology}
\label{sec:cell}

Cell biology helps determine whether molecular-level findings translate into biologically relevant responses, providing evidence of candidate activity and potential safety liabilities before in-vivo studies.

Cell Biology evaluates the steps that connect molecular binding and biochemical activity to responses in a cellular system. Target engagement, transport, signaling, phenotype and safety-related evidence depend on cell identity and assay conditions, so success at one endpoint does not establish success at another. Studies of cellular perturbations and context-dependent prediction motivate this distinction \cite{ref51,ref52,ref29}. The domain contains 118 tasks across antibodies (40), peptides (17), small molecules (30), and lipid nanoparticles (LNPs; 31). \figref[A]{fig:cell-domain-overview} maps their composition by modality and primary endpoint, while panels B--D summarize model profiles and the corresponding performance patterns.

The overview shows that model strengths vary across molecular modalities and cellular endpoints. GPT-6 Astra leads the antibody and LNP groups, Gemini 4 Argon leads small molecules, and DeepSeek R1 leads peptides at 61.67, narrowly ahead of GPT-6 Astra at 61.55 (\figref[B,D]{fig:cell-domain-overview}). The endpoint heatmap reveals a different leader in each of C1--C5 (\figref[C]{fig:cell-domain-overview}), indicating that no model dominates every component of cellular prediction. Across the four equally weighted modalities, GPT-6 Astra scores 57.87 and GPT-6.1 Sol 57.49 (\figref[C]{fig:domain-hardset-performance}). At the item level, the two models each win 34 of 118 paired comparisons and tie on 50. This small aggregate separation and balanced win counts support examining the individual endpoints; equal-item win counts and equal-modality means measure different aspects of performance.

The task mixture qualifies these overall patterns. Small-molecule means vary more widely across models than LNP means, but 30 of the 31 LNP items share one expression-reconstruction task family. Peptide scores include seven revised tasks whose failed requests remain scored as zero. Thus, the profiles describe performance on the present task collection, including execution reliability, and do not isolate the intrinsic difficulty of a modality. Detailed scoring and response flags are reported in Section~\ref{sec:methods}; representative antibody-activation and cross-cell expression questions appear in Appendix~\ref{app:case-cell}.

\begin{figure}[!htbp]
\centering
\includegraphics[width=\linewidth,height=.78\textheight,keepaspectratio]{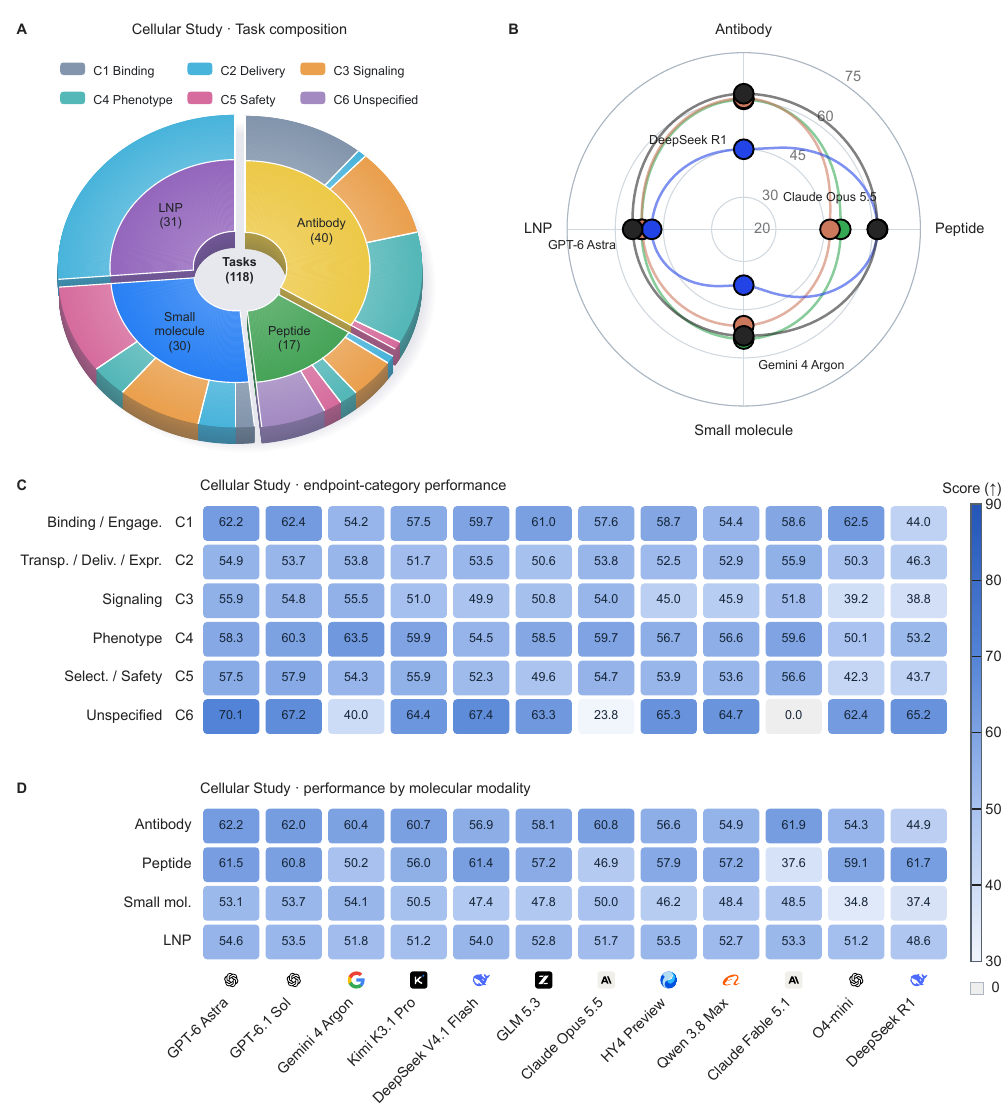}
\caption{\textbf{Cell Biology coverage and performance.} \textbf{A,} Inner ring: antibodies (40), peptides (17), small molecules (30) and LNPs (31). The outer ring partitions each modality by endpoint; both rings represent the same 118 tasks. C1 binding/target engagement (15), C2 transport/delivery/expression (37), C3 signaling (25), C4 functional phenotype (20), C5 selectivity/safety (14) and C6 unspecified (7) correspond to source categories B1--B5 and B0. \textbf{B,} Cell-modality profiles for Gemini 4 Argon, Claude Opus 5.5, DeepSeek R1 and GPT-6 Astra. Points mark source scores; smooth curves are visual guides. \textbf{C, D,} Mean item-score heatmaps by endpoint category and molecular modality, respectively, for all 12 models. Columns and one color bar are shared. Blue shading uses a shared linear score scale from 30 to 90, with equal scores assigned equal colors and evenly spaced 10-point ticks. The two panels aggregate different item groupings and retain the original scores. The seven C6 peptide tasks were rerun on 5 November 2026. Failed requests score zero and remain included; the grey Claude Fable 5.1 C6 cell is a measured zero, not missing data.}
\label{fig:cell-domain-overview}
\end{figure}

To resolve these profiles biologically, we group tasks by their primary measured outcome or evidence requirement: C1 binding and target engagement (15), C2 transport, delivery and expression (37), C3 signaling (25), C4 functional phenotype (20), C5 selectivity and safety-related evidence (14), and C6 unspecified primary endpoint (7). These groups correspond to source categories B1--B5 and B0, respectively. Each task enters one group; C6 retains incompletely annotated peptide activity tasks rather than defining a sixth mechanism. \figref{fig:cell-domain-each} expands the endpoint heatmap into six panels, allowing each scenario to be interpreted together with its model ordering and repeat variability.

Scores use the task-specific metrics on a 0--100 display scale, with equal task weights within each category. Error bars show the sample SD of three aligned run means and do not establish statistical separation between models. The dashed lines labeled ``Random'' are conditional upper bounds in C1--C5 because ten open-text reviews lack defined random-response distributions; C6 instead has an exact random expectation of 50. These references are conditional on the documented task policies, and neither their values nor the different panel ranges provide a common measure of biological difficulty (Section~\ref{sec:cell-random}).

\subsubsection{Binding and target engagement}
\label{sec:cell-c1}

C1 asks whether a molecule interacts with its target in a cellular context. Its 15 tasks comprise 13 antibody and two small-molecule evaluations of cell-associated binding, retention of binding after sequence changes, receptor blocking, and intact-cell NanoBRET target engagement, together with appraisal of the supporting evidence. The endpoint is the observed cellular interaction: cell-binding EC50 is not interchangeable with intrinsic monovalent affinity, pathway activation, or a downstream phenotype.

O4-mini has the highest mean at $62.50\pm8.47$, followed by GPT-6.1 Sol at $62.38\pm3.37$ and GPT-6 Astra at $62.15\pm3.78$ (\figref[A]{fig:cell-domain-each}). Across all 12 models, means range from 44.05 to 62.50 and exceed the conditional Random upper bound of 39.06. The leading three means differ by only 0.35 points, while O4-mini varies more across runs than either GPT model. The panel therefore shows measurable performance above the specified random reference on this engagement-focused cohort, with a closely grouped leading set rather than a resolved advantage for one model.

\subsubsection{Transport, delivery and expression}
\label{sec:cell-c2}

C2 evaluates whether molecules or formulations reach, cross, or produce a measured response in a specified cellular environment. The 37 tasks include 31 LNP, four small-molecule, one peptide and one antibody evaluation. They cover expression across cell types, changes in targeting context, Caco-2 permeability or efflux, peptide recovery, and interpretation of uptake-associated fluorescence. These readouts describe different steps: uptake does not establish intact-cargo delivery, and expression does not directly measure endosomal escape. Functional delivery therefore requires evidence beyond the expression outcome evaluated by many of these tasks \cite{ref53}.

Claude Fable 5.1 leads at $55.89\pm1.72$, followed by GPT-6 Astra at $54.90\pm0.21$ and Gemini 4 Argon at $53.84\pm0.44$ (\figref[B]{fig:cell-domain-each}). Model means lie between 46.27 and 55.89, above the conditional Random upper bound of 21.59. This is the narrowest cross-model range among C1--C5. However, 30 of the 37 tasks belong to one HepG2 expression-reconstruction family, so the compressed scores primarily characterize that repeated task setting. They provide limited evidence for uniform performance across the broader problems of transport, delivery and expression.

\begin{figure}[!htbp]
\centering
\includegraphics[width=\linewidth,height=.74\textheight,keepaspectratio]{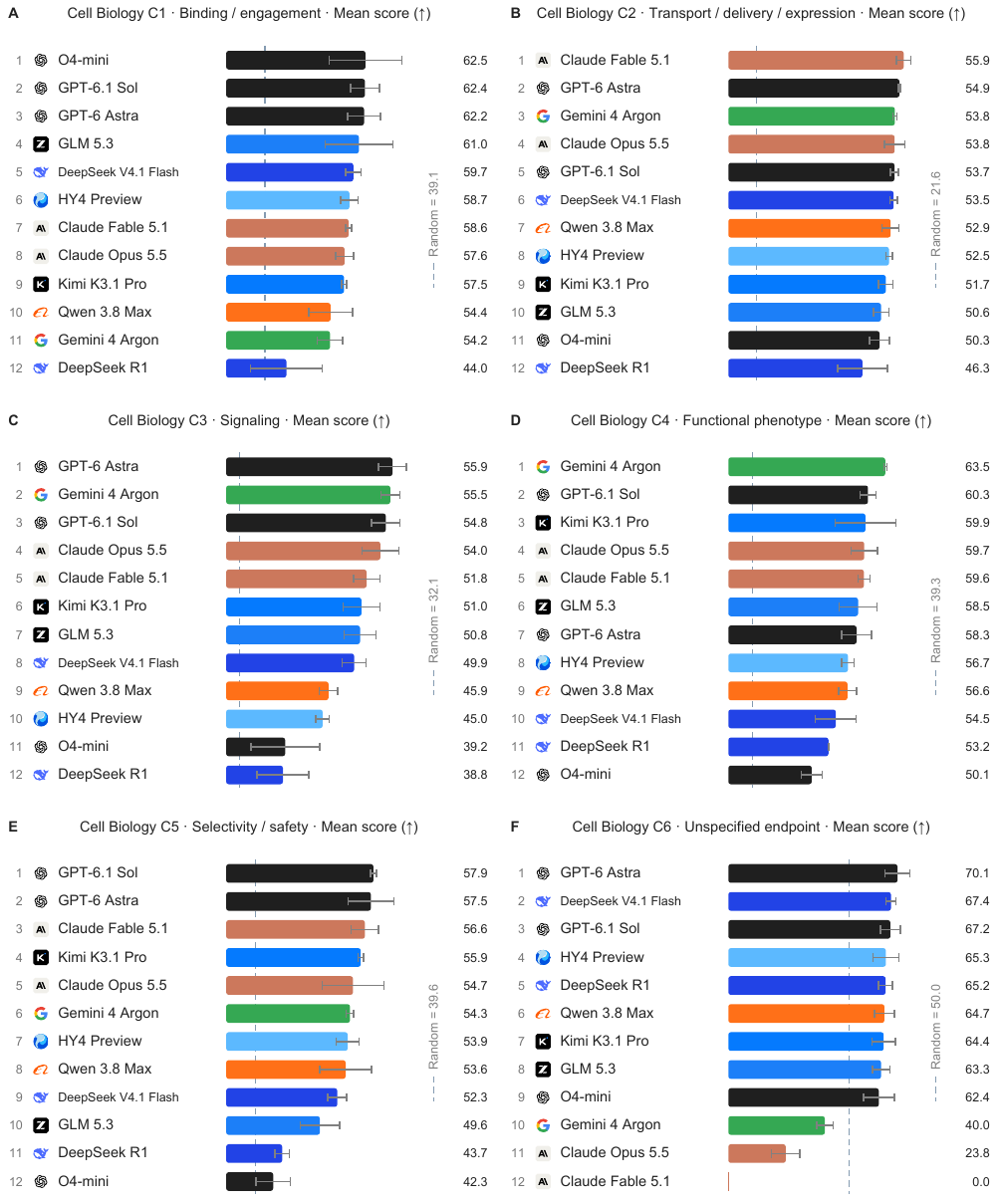}
\caption{\textbf{Cell Biology performance by primary endpoint group.} C1 binding/target engagement (15 tasks), C2 transport/delivery/expression (37), C3 signaling (25), C4 functional phenotype (20), C5 selectivity/safety (14), and C6 unspecified endpoint (7). Bars show equal-task means on a 0--100 scale; error bars show the sample SD of three aligned run means. All recorded scores, including failed-request zeros, are retained. Dashed lines labeled ``Random'' denote conditional upper bounds in C1--C5 (39.06, 21.59, 32.05, 39.33 and 39.57), accounting for 3, 1, 1, 4 and 1 free-text tasks with undefined random expectations, respectively. These bounds allow each undefined contribution to range from 0 to 100; they are not confidence intervals. In C6, the line at 50 is the expected random score. Random policies and scorer-reconstruction limits are detailed in Section~\ref{sec:cell-random}. Panel ranges are 30--75, 15--60, 30--60, 35--70, 35--65 and 0--80; C1--C5 bar baselines are truncated, and lengths should not be compared across panels. C6 is an annotation group, not a biological mechanism.}
\label{fig:cell-domain-each}
\end{figure}

\subsubsection{Signaling}
\label{sec:cell-c3}

C3 tests the cellular responses that follow receptor or pathway perturbation. Its 25 tasks comprise 11 antibody, nine small-molecule and five peptide evaluations, using NFAT and NF-$\kappa$B reporters, cAMP, phosphorylation, nuclear translocation, and interpretation of functional-assay reports. The questions retain assay-specific potency, maximal response and response direction. These proximal or reporter-based endpoints characterize signaling under the stated conditions; they do not alone demonstrate cell killing or whole-organism efficacy.

GPT-6 Astra scores $55.85\pm2.14$, Gemini 4 Argon $55.51\pm1.48$, and GPT-6.1 Sol $54.82\pm2.20$ (\figref[C]{fig:cell-domain-each}). The full range is 38.82--55.85, and every model mean is above the conditional Random upper bound of 32.05. The ordering differs from C1: O4-mini moves from first in binding/engagement to eleventh in signaling, whereas GPT-6 Astra leads this group. This reversal makes the distinction between interaction evidence and pathway-associated responses visible in the model results. Because modality and task composition also differ, it does not by itself identify the cause of the ranking change.

\subsubsection{Functional phenotype}
\label{sec:cell-c4}

C4 evaluates a measured cellular outcome beyond binding or pathway signaling. The 20 tasks comprise 14 antibody, four small-molecule and two peptide evaluations of cytokine release, degranulation, complement-dependent killing, proliferation or viability, chemotaxis, and cellular protein degradation, including evidence review that considers donor and effector-cell context. These phenotypes remain assay-specific: a viability proxy does not identify a death mechanism, and cytokine release does not directly quantify clinical risk.

Gemini 4 Argon leads at $63.46\pm0.28$, followed by GPT-6.1 Sol at $60.33\pm1.47$ and Kimi K3.1 Pro at $59.88\pm5.53$ (\figref[D]{fig:cell-domain-each}). Means range from 50.12 to 63.46, above the conditional Random upper bound of 39.33. Gemini combines the highest mean with little variation across the three recorded runs, whereas Kimi's third-place mean comes with greater repeat variability. The panel distinguishes average predictive performance from repeated-generation consistency on this fixed phenotype cohort; it does not establish comparable reliability in other cellular systems or assay settings.

\subsubsection{Selectivity and safety-related evidence}
\label{sec:cell-c5}

C5 examines whether activity is selective and what the supplied cellular evidence implies about potential hazards. Its 14 tasks comprise 11 small-molecule, two peptide and one antibody evaluation. Nine small-molecule tasks address hERG current inhibition and two address HEK293T viability; peptide tasks compare functional selectivity between related targets, and the antibody task appraises conditional cytokine and healthy-cell evidence. The common question is the interpretation or prediction of a selectivity or hazard-related readout, rather than a comprehensive safety judgment.

GPT-6.1 Sol scores $57.89\pm0.48$, GPT-6 Astra $57.50\pm3.57$, and Claude Fable 5.1 $56.56\pm2.13$ (\figref[E]{fig:cell-domain-each}). All 12 means, ranging from 42.31 to 57.89, exceed the conditional Random upper bound of 39.57. Sol and Astra differ by only 0.39 points, with less repeat variability for Sol in this evaluation. Since small-molecule assays account for 11 of the 14 tasks, this result chiefly describes performance on the included selectivity and hazard measurements. It does not establish broad safety-prediction capability across therapeutic modalities or replace a clinical risk assessment.

\subsubsection{Unspecified primary endpoint}
\label{sec:cell-c6}

C6 retains seven peptide activity-ranking tasks, Pep-002--Pep-008, for which the frozen source annotation does not specify a sufficiently precise primary endpoint to assign them to C1--C5. They were rerun on 5 November 2026 with revised reference answers and reduced candidate sets. C6 is therefore an annotation group, not an independent biological mechanism; keeping it explicit preserves coverage without assigning the tasks retrospectively to signaling or functional phenotype.

GPT-6 Astra has the highest mean at $70.13\pm5.19$, followed by DeepSeek V4.1 Flash at $67.43\pm2.13$ and GPT-6.1 Sol at $67.19\pm4.05$ (\figref[F]{fig:cell-domain-each}). Nine models exceed the uniform-permutation expectation of 50 under the revised shifted-Spearman scorer. Gemini 4 Argon, Claude Opus 5.5 and Claude Fable 5.1 lie below it, with Fable's mean of zero reflecting failed requests across all seven tasks. The resulting range of 0.00--70.13 combines predictive performance and execution coverage within this revised task version. It should be interpreted alongside the recorded failures, rather than as evidence of variation in a sixth biological capability.

\subsubsection{Matched in-vitro ADMET comparison}

\begin{figure}[!htbp]
\centering
\includegraphics[width=\linewidth,height=.76\textheight,keepaspectratio]{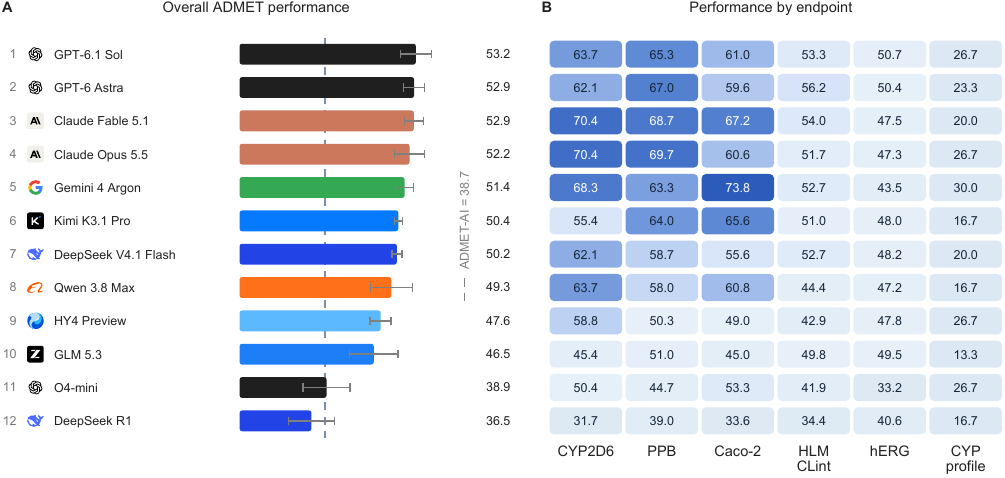}
\caption{\textbf{Matched-task in vitro ADMET performance for 12 LLMs across 17 task identifiers.} \textbf{A,} Overall scores with equal weight per evaluation. The dashed line marks the ADMET-AI specialist reference (38.7). \textbf{B,} Normalized mean scores (0--100) across six endpoint categories, printed in heatmap cells. Models are ordered by overall score, and the two panels share one model axis. Error bars retain the original source-figure values.}
\label{fig:in-vitro-admet-comparison}
\end{figure}

GPT-6.1 Sol, GPT-6 Astra, and Claude Fable 5.1 lead the matched-task in vitro ADMET comparison with means of 53.21, 52.93, and 52.88, respectively (\figref{fig:in-vitro-admet-comparison}). \textbf{Eleven of the 12 LLMs outperform the ADMET-AI reference shown by the dashed line (38.7), with GPT-6.1 Sol leading by approximately 14.5 points.} In the broader matched comparison with specialist pipelines, ten LLMs also exceed MapLight's score of 38.98. The 17 tasks span six endpoint categories across the Cell Biology and Molecular Biology domains, with hERG contributing a larger share of evaluations. \figref{fig:in-vitro-admet-comparison} reports the endpoint breakdown alongside the evaluation-weighted mean. Anthropic's separate 504-question medicinal-chemistry evaluation also tests selection among real compounds using measured ADME properties \cite{claude_fable_mythos_52_system_card}. OpenAI's MedChemBench separately evaluates compound selection and property prediction from published medicinal-chemistry evidence \cite{medchembench}. These two external evaluations and the present ADMET subset use different questions, model configurations and scoring protocols, so their scores cannot be treated as matched comparisons.

\FloatBarrier
\subsection{In-vivo Study}
\label{sec:invivo}

In-vivo studies support preclinical candidate assessment by establishing how drugs behave in an intact organism and informing decisions about further development.

The In-vivo Study domain tests whether a single general-purpose model can connect molecular and in-vitro evidence to whole-animal drug behavior, update predictions with experimental history, and compete with specialized predictive systems. Systemic exposure, tissue access, and functional effects represent distinct biological endpoints, so success at one level does not establish success at the next \cite{ref54,ref55}.

\begin{figure}[!htbp]
\centering
\includegraphics[width=\linewidth,height=.76\textheight,keepaspectratio]{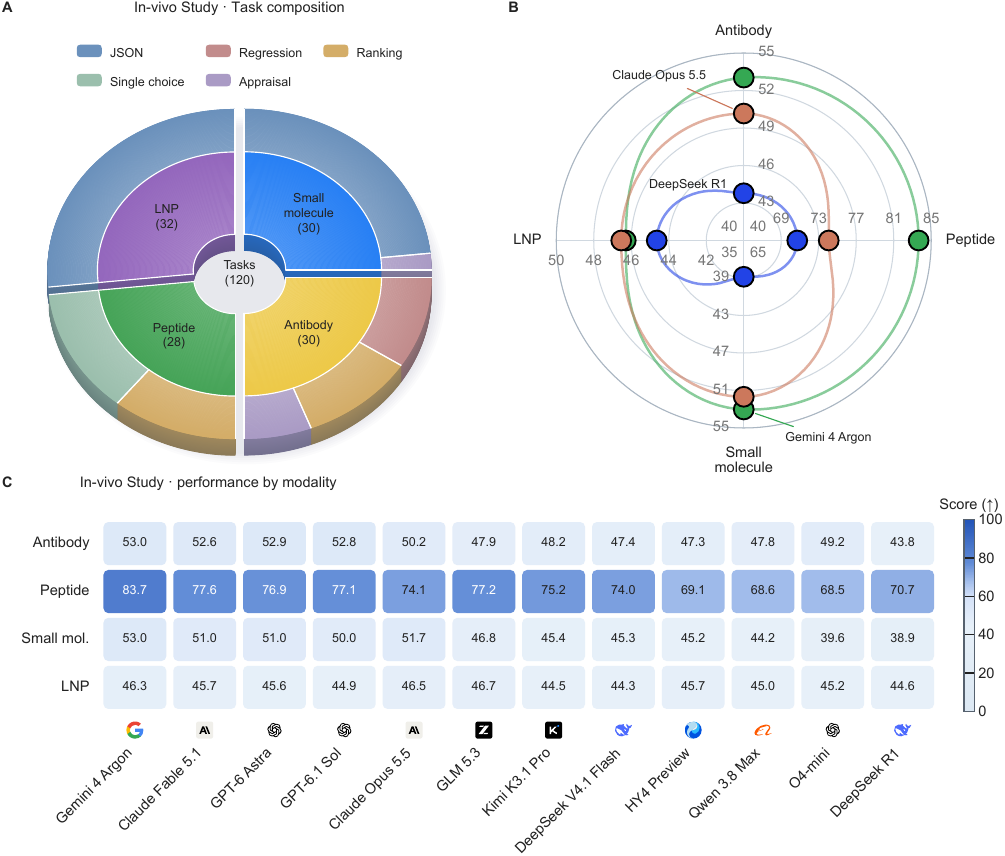}
\caption{\textbf{In-vivo Study task composition and performance.} \textbf{A,} The inner ring groups the 120 units by therapeutic modality; the outer ring shows answer formats. \textbf{B,} Profiles for Gemini 4 Argon, Claude Opus 5.5, and DeepSeek R1; each modality axis uses its own displayed score range. \textbf{C,} Mean scores by therapeutic modality for 12 models.}
\label{fig:invivo-domain-overview}
\end{figure}

We evaluate each model across 120 units spanning small molecules (30), antibodies (30), peptides (28), and lipid nanoparticles (LNPs; 32). The scenarios cover predicting PK and distribution from supplied molecular or experimental inputs, interpreting measured animal data, and revising predictions after historical animal responses become available (\figref{fig:invivo-domain-overview}).

\subsubsection{Predicting and interpreting whole-animal drug behavior}

Equal-unit domain means across 12 models ranged from 49.06 to 58.38, with marked endpoint-level differences (\figref[A,B]{fig:invivo-combined}). This aggregation weights the 120 units equally and differs from the equal-modality summary in \figref[D]{fig:domain-hardset-performance}. Small-molecule cross-model means were 52.40 for steady-state distribution volume, 49.40 for half-life, 46.55 for oral bioavailability, 44.56 for oral AUC/$C_{\mathrm{max}}$, 43.00 for brain $K_{p,uu}$, and 38.31 for intravenous clearance. Modality-level means also differed substantially: peptide units averaged 74.38 across models, whereas LNP modality scores fell within a narrow range of 44.28 to 46.70. These patterns suggest that model performance varies with task composition and therapeutic modality; modality means should not be interpreted as biological performance on a common scale.

When interpreting supplied mouse PK and free-fraction measurements, models scored 71.49 on average. A separate scenario required prediction of an antibody late-to-early plasma exposure ratio: the mean score was only 2.02, and the highest model score was 6.81. At two post-dose time points, mean scores for ranking antibody concentrations in brain-parenchymal fractions were 11.67 and 14.44, whereas the mean score for appraising those measurements was 93.61.

Taken together, high evidence-appraisal scores and low scores on some quantitative tasks characterize two aspects of the observed model performance. The results suggest comparatively strong ability to analyze measured results, while weaker prediction could reflect the many interacting factors in biological systems or limited experimental data available during training; these possible explanations were not tested here. Because the tasks have different inputs and scoring functions, the scores do not establish a controlled comparison of interpretation and prediction ability. ToxReason makes a related evaluation distinction by scoring toxicity-label prediction separately from the alignment of generated explanations with reference adverse-outcome pathways \cite{ref34}.

\subsubsection{Updating predictions with animal-study history}

In a paired comparison, models first predict group rankings of cooling responses in a subsequent animal-study period. Responses from the preceding period and the model's first-round answer are then added while the target outcomes and scoring rules remain unchanged. This comparison evaluates the combined updated input rather than isolating the effect of historical animal responses.

Mean model ranking scores increased from 17.76 to 33.13 in the early response window, a gain of 15.38 points calculated before rounding, and from 26.09 to 42.66 in the late window, a gain of 16.57 points (\figref[C]{fig:invivo-combined}). These correspond to the relative increases of 86.6\% and 63.5\% shown in the panel. These higher group means indicate improved prediction under the updated input condition. However, improvement was not universal: in the early window, five models improved, six declined, and one tied; in the late window, seven improved, four declined, and one tied. Overall, the updated input was associated with higher group means, but the benefit varied by model, with no consistent improvement across individual models. CellChain also reports heterogeneous effects of controlled evidence changes in cellular perturbation tasks, where small net accuracy differences can conceal both corrected answers and newly introduced errors \cite{ref31}. This supports examining individual prediction changes alongside aggregate gains.

\begin{figure}[!htbp]
\centering
\includegraphics[width=\linewidth,height=.76\textheight,keepaspectratio]{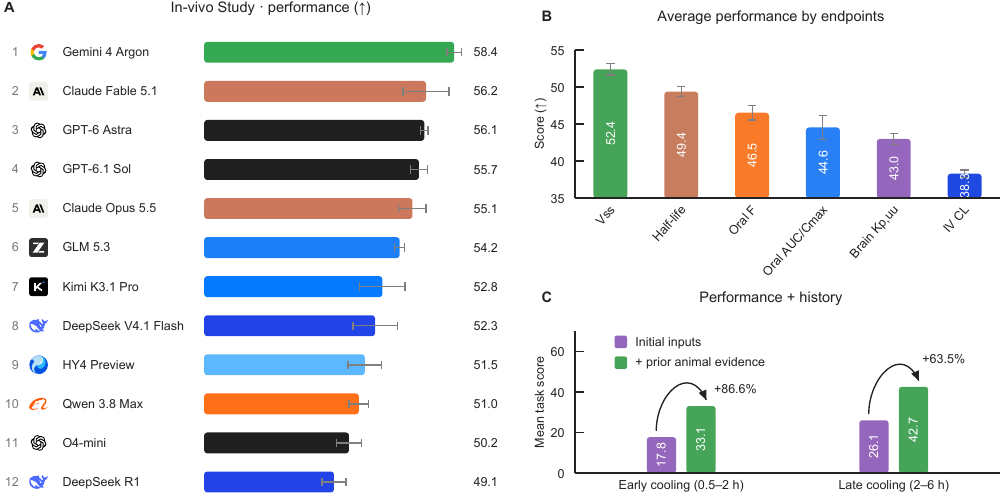}
\caption{\textbf{In-vivo Study performance across models, endpoints, and evidence conditions.} \textbf{A,} Equal-unit In-vivo Study domain means across 120 units. \textbf{B,} Cross-model means for small-molecule endpoints: seven brain $K_{p,uu}$ units and four units per remaining category. \textbf{C,} Mean model scores for cooling-response rankings before and after historical animal responses and the model's first-round answer are added to the input. Error bars in A and B show the sample SD across three repeat-level aggregate means.}
\label{fig:invivo-combined}
\end{figure}

\subsubsection{Comparison with specialized PK pipelines}

\begin{figure}[!htbp]
\centering
\includegraphics[width=\linewidth,height=.76\textheight,keepaspectratio]{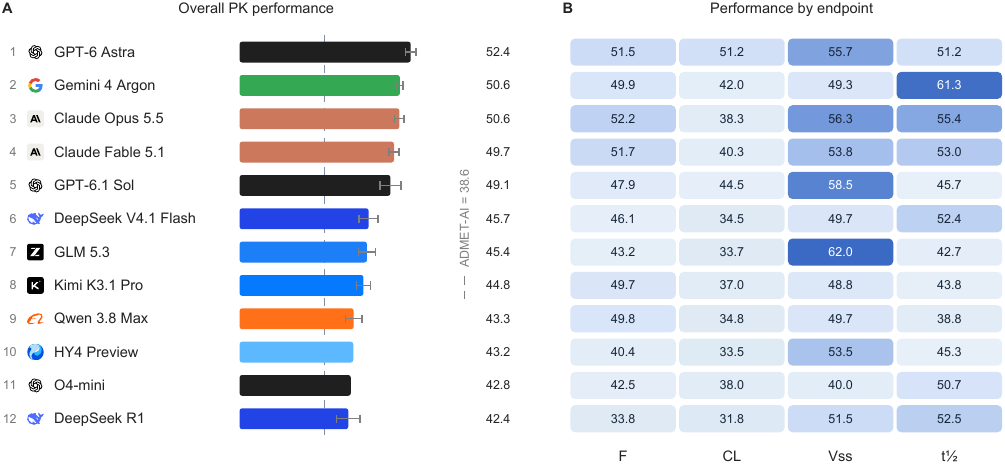}
\caption{\textbf{General-purpose models relative to ADMET-AI on the same 16 PK units.} \textbf{A,} Equal-unit aggregate scores across the 12 LLMs, ordered by score. \textbf{B,} Endpoint heatmap sharing the model axis with A, with scores for oral bioavailability (F), intravenous clearance (CL), steady-state distribution volume ($V_{ss}$), and half-life, with four units per endpoint. Error bars show sample SD across three run means. The dashed line marks the ADMET-AI specialist reference (38.6). Pipeline definitions and comparison limits are described in the In-vivo Study Methods (Section~\ref{sec:specialist-comparisons}).}
\label{fig:in-vivo-pk-specialist-comparison}
\end{figure}

On 16 small-molecule evaluation units covering four PK endpoints, eight of the 12 general-purpose models achieved higher aggregate scores than the best specialist pipeline evaluated here. \textbf{The highest general-purpose score was 52.39, compared with 43.88 for MapLight, a difference of 8.51 points.} All twelve LLMs also exceeded the dashed ADMET-AI reference (38.6), with aggregate scores ranging from 42.4 to 52.4 (\figref{fig:in-vivo-pk-specialist-comparison}). The highest score exceeds the plotted reference by 13.8 points. Mean scores across all evaluated general-purpose models and specialist pipelines were 46.66 and 41.23, respectively. \textit{The matched comparison therefore shows a substantial advantage for several LLMs over the evaluated specialist reference.} Overall, on this matched small-molecule PK subset, the evaluated general-purpose models outperformed the evaluated specialist pipelines on average. Since the professional pipeline only accepts molecular SMILES, while the general model also receives additional information such as the specified species, dosing regimen, and experimental conditions in each prompt, we repeated the comparative experiment, limiting the prompts to only include molecular SMILES and using standard endpoint grouping, excluding all experimental background information. Under the condition of using only SMILES, the overall score of GPT-6 Astra was 50.43 points, 1.96 points lower than its full-context score (52.39), but still better than the baseline of the proprietary model; DeepSeek-R1 scored 44.90 points, higher than its full-context score (42.41); The differences between the two models in the settings of context richness and only having structural information were relatively small. Therefore, the advantage of the general model does not entirely depend on more abundant prompts: when the input is simplified to only include structural information, this advantage still exists.

However, the general-purpose model with the highest aggregate score on this PK subset did not lead at every endpoint: it scored 51.17 for intravenous clearance, above the strongest evaluated specialist comparator for clearance, ADMET-AI (38.50), but 55.67 for steady-state distribution volume ($V_{ss}$), slightly below MapLight (56.00). Thus, an aggregate lead does not imply a lead at every endpoint; performance should be assessed for the intended application.

\FloatBarrier
\subsection{Clinical Research}
\label{sec:clinical}

Clinical research supports the translation of candidate therapies into evidence of human relevance, with reliable clinical information and efficient patient identification supporting trial execution and interpretation.

Clinical research connects drug discovery with the evaluation of candidate therapies in humans, where identifying suitable trial participants is essential to recruitment and protocol-defined study populations. We therefore center the clinical domain of \mbox{FrontierDrugBench} on patient--trial matching. Assessing a patient against trial eligibility criteria requires both a coherent account of their clinical history and careful interpretation of incomplete evidence. Relevant findings may be dispersed across longitudinal records, expressed using inconsistent terminology, or lack the timing and context needed for eligibility assessment. Longitudinal electronic health record (EHR) structuring and standardization addresses this challenge by organizing available information into normalized, temporally grounded, and traceable evidence. When that evidence remains insufficient or contradictory, active information seeking is needed to identify consequential gaps and formulate targeted requests for clarification, while preserving uncertainty where a criterion cannot yet be assessed. These capabilities underpin patient--trial matching by determining what evidence is available, what remains unresolved, and which judgments the evidence can support.

Accordingly, \mbox{FrontierDrugBench} evaluates patient–trial matching as the central application task, together with two supporting capabilities: longitudinal EHR structuring and standardization, and active information seeking under incomplete information. The three modules contain 100, 50, and 100 questions, respectively. This design connects the assessment of matching decisions with focused evaluation of the evidence preparation and clarification skills required to make them. The modules use separate datasets and task-specific metrics, providing complementary capability assessments rather than an end-to-end evaluation of a connected matching system. Their aggregate clinical-domain score contributes to the five-domain macro-average.

\begin{figure}[!htbp]
\centering
\includegraphics[width=\linewidth,height=.76\textheight,keepaspectratio]{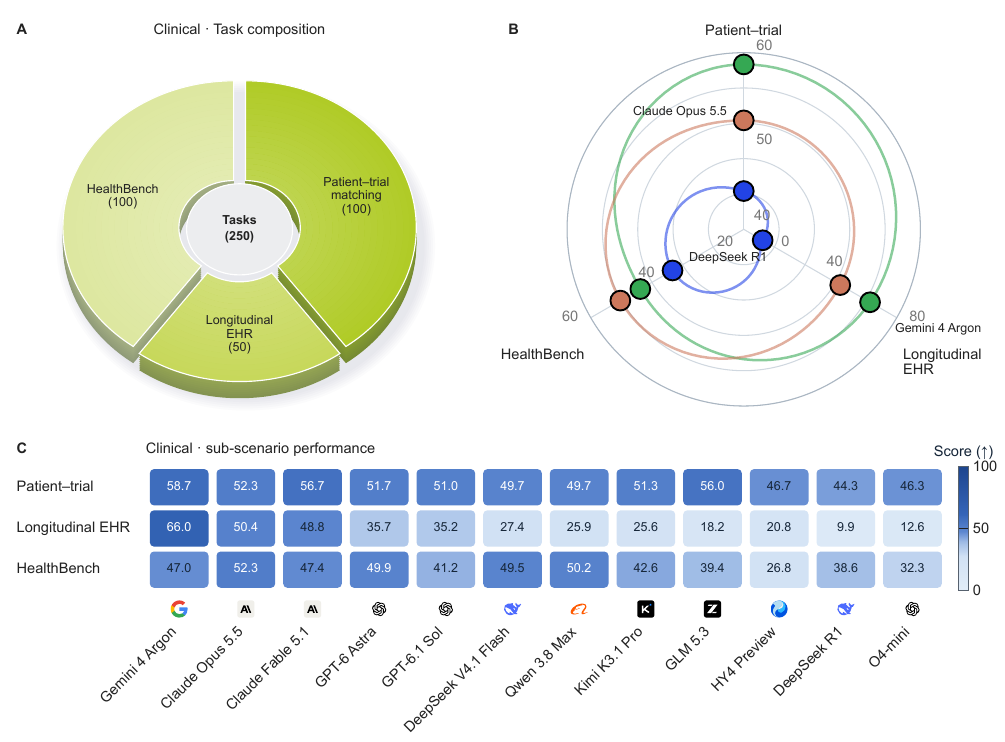}
\caption{\textbf{Clinical Research task composition and performance.} \textbf{A,} Patient--trial matching (100 questions), longitudinal EHR structuring and standardization (50 questions), and active information seeking under incomplete information (100 questions). \textbf{B,} Selected model score profiles and \textbf{C,} mean-score heatmap across the three modules for 12 models. The modules use different cohorts and scoring functions. EHR scores average the two equally sized settings in \figref{fig:clinical-ehr}; patient--trial matching and HealthBench scores agree with \figsref{fig:clinical-trial-matching} and~\figrefnum{fig:clinical-information} at the displayed precision. Construction details appear in \figref{fig:clinical-construction}.}
\label{fig:clinical-domain-overview}
\end{figure}

\subsubsection{Patient--trial matching}

The matching task asks whether a patient--trial pair is clinically unrelated (label 0), related but has a documented enrollment conflict (label 1), or related with no recorded conflict and remains a potential candidate for further screening (label 2). Label 2 does not establish that every enrollment condition has been verified. This distinction connects earlier LLM-based matching work \cite{ref36} to evidence-boundary judgments: an absent biomarker result, treatment history or time-qualified test should remain unresolved rather than become an assumed positive or negative finding. The fixed 100-question subset derives from TREC 2021 Clinical Trials topics and relevance judgments \cite{clinical_trec2021}; construction and metrics are detailed in Section~\ref{sec:clinical-research-methods}.

Across the completed general-model channels, mean exact-label accuracy ranged from 44.3\% for DeepSeek R1 to 58.7\% for Gemini 4 Argon, with Claude Fable 5.1 and GLM 5.3 achieving 56.7\% and 56.0\%, respectively (\figref[A]{fig:clinical-trial-matching}). All models exceeded the measured random reference of 31\% and the majority-class reference of 41\%. Because the benchmark is a difficulty-calibrated 100-question subset, these results support comparison on the evaluated cases but should not be interpreted as a definitive ranking of clinical performance. Baichuan-M3-Plus is shown separately as a medical-domain reference at 53\%. \textbf{Gemini 4 Argon, Claude Fable 5.1, and GLM 5.3 exceeded this reference by 5.7, 3.7, and 3.0 percentage points, respectively.}

Overall accuracy also concealed differences in class-specific behavior. In the pooled general-model matrix in \figref[B]{fig:clinical-trial-matching}, recall was 59.4\% for label 0, 44.9\% for label 1, and 50.8\% for label 2; the most prominent error patterns were mapping label 1 to label 0 (40.3\%) and label 2 to label 1 (33.6\%). Baichuan-M3-Plus showed a distinct conservative pattern, with 78.9\% recall for label 1 but only 17.3\% for label 2, including 72.8\% of label-2 cases classified as label 1. These results indicate that similar aggregate accuracy may reflect different recruitment behaviors: some models under-recognize documented eligibility conflicts, whereas others over-assign potential candidates to the conflict category. Agreement with the reference label therefore requires class-specific analysis and does not, by itself, establish clinical safety.

\AssetFigure{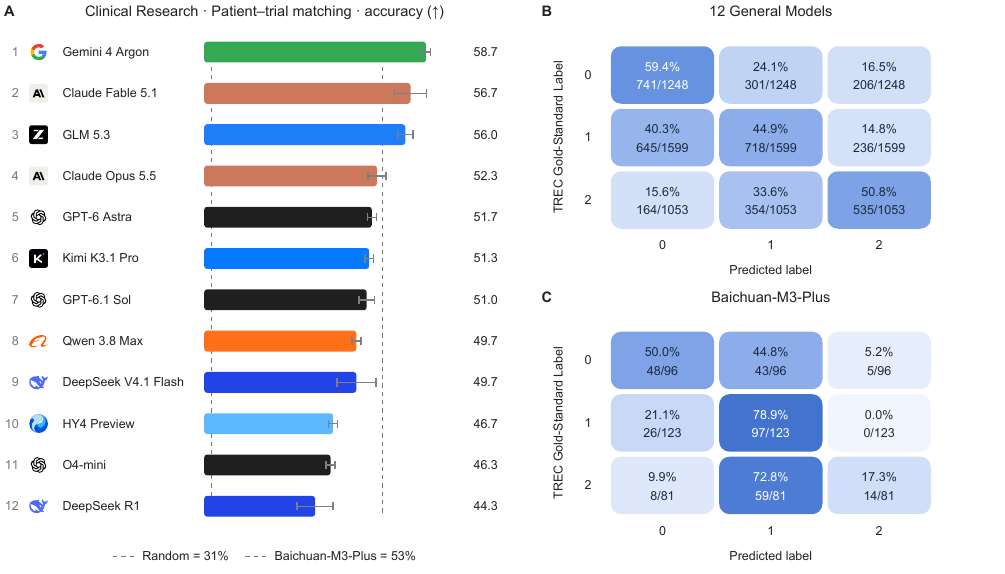}{clinical-trial-matching}{\textbf{Patient--trial matching on the fixed 100-question subset.} \textbf{A,} Mean accuracy and sample SD across three runs for 12 general LLMs; dashed lines indicate the measured random reference (31\%) and Baichuan-M3-Plus result (53\%). \textbf{B, C,} Row-normalized confusion matrices for the pooled general-model channels and three-round Baichuan-M3-Plus evaluation, respectively. Counts are shown below percentages.}

\subsubsection{Longitudinal EHR structuring and standardization}
\label{sec:clinical-ehr-results}

The 50-question EHR module was constructed in-house through source-record selection, task-specific input construction, and reference-answer annotation, using Synthea-generated records and SNOMED CT terminology \cite{clinical_synthea,clinical_snomed}. It comprises 25 procedure-normalization questions with predefined targets (\figref[A]{fig:clinical-ehr}) and 25 free-text questions requiring procedure identification, encounter assignment, and terminology standardization (\figref[B]{fig:clinical-ehr}). These tasks assess the conversion of narrative procedure information into standardized, encounter-linked records, supporting longitudinal clinical review and interoperability. Twelve general LLMs and AntAngelMed, a medical-domain comparator, were each evaluated over three repeats. The score combines representation F1 (25\%), strict joint-record F1 (25\%), and question-level exact match (50\%). Representation F1 measures procedure-label agreement for target-conditioned normalization and procedure surface-text plus encounter-assignment agreement, without character offsets, for free-text structuring. The strict components assess complete record correctness and whole-question agreement under the task-specific matching requirements, as defined in Section~\ref{sec:clinical-ehr-methods}.

In \figref[A]{fig:clinical-ehr}, Gemini 4 Argon achieved the highest mean score (63.5), followed by Claude Opus 5.5 (48.8) and Claude Fable 5.1 (41.2). The AntAngelMed reference score was 23.5, compared with 10.2 for DeepSeek R1 and 7.8 for O4-mini. In \figref[B]{fig:clinical-ehr}, Gemini 4 Argon again ranked first (68.5), followed by Claude Fable 5.1 (56.4) and Claude Opus 5.5 (52.1); AntAngelMed scored 24.5, while DeepSeek R1 and O4-mini scored 9.6 and 17.4, respectively. \textbf{\textit{The leading general-purpose model exceeded the specialist reference by 40.0 and 44.0 points, respectively, in the two EHR settings.}} Across both settings, performance varied among general LLMs, with DeepSeek R1 and O4-mini showing room for improvement on these EHR tasks. AntAngelMed’s results similarly suggest opportunities to improve task-specific performance.

\begin{figure}[!htbp]
\centering
\includegraphics[width=482bp]{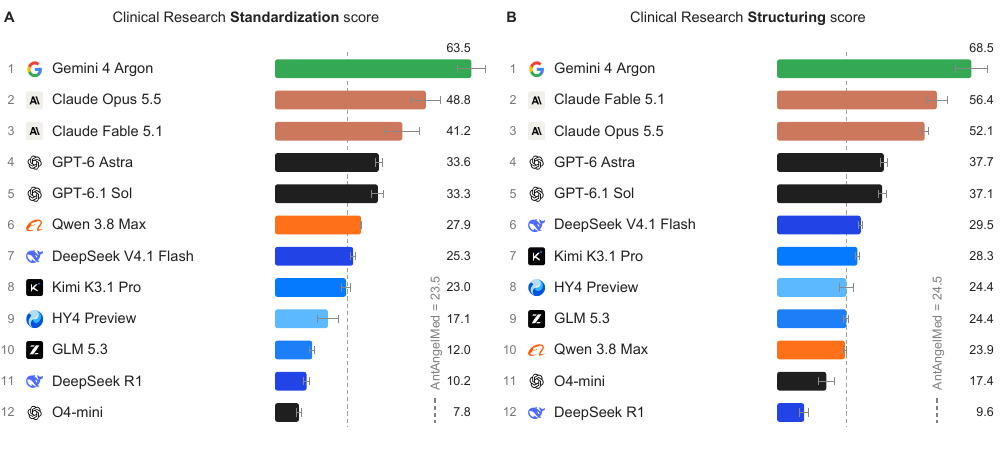}
\caption{\textbf{Scores for EHR structuring and standardization.} \textbf{A,} Target-conditioned procedure normalization; \textbf{B,} free-text procedure discovery and encounter assignment. Scores combine basic representation (25\%), strict joint-record F1 (25\%), and question-exact agreement (50\%); in panel B, character offsets are omitted only from the basic-representation component. Bars show three-repeat means with sample SD; models are ordered by mean score. Dashed lines mark the AntAngelMed reference means (23.5 in A; 24.5 in B).}
\label{fig:clinical-ehr}
\label{fig:clinical-ehr-b}
\end{figure}

\subsubsection{Active information seeking under incomplete information}

The third module examines handling of consequential information gaps using a fixed 100-question subset from HealthBench Main and Hard \cite{ref37}. Selection focuses on context seeking, hedging and emergency-referral themes relevant to evidence gaps, with East Asia prioritized and other regions used to supplement coverage. Its intended role is to test whether a model can request useful information and preserve uncertainty when the record does not support a decision. Here, information seeking is assessed through responses to fixed questions; the model does not execute requests and incorporate retrieved evidence in a measured action--feedback loop.

\begin{figure}[!htbp]
\centering
\includegraphics[width=482bp]{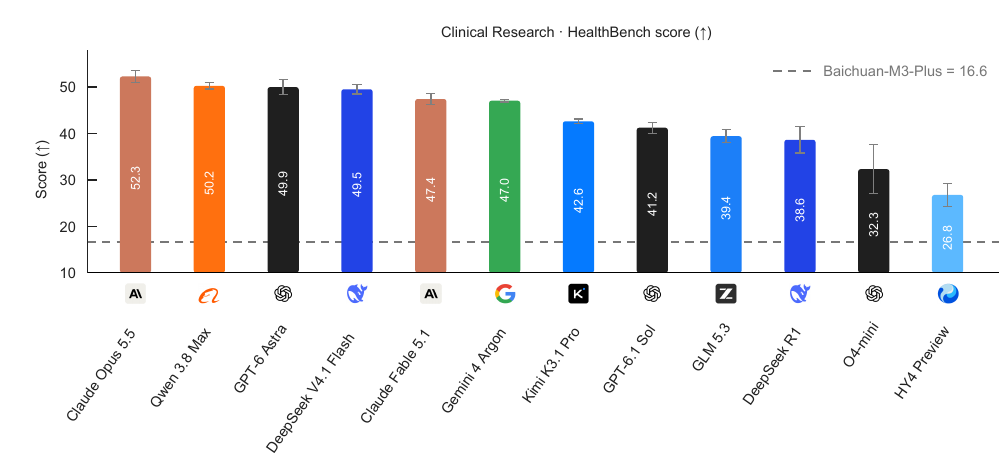}
\caption{\textbf{HealthBench scores on the fixed 100-question information-seeking subset.} Bars show mean scores across repeats, averaged over the 100 questions; error bars indicate the sample SD of run-level means. The dashed line marks the Baichuan-M3-Plus medical-domain reference (16.6). Scores retain the native HealthBench definition.}
\label{fig:clinical-information}
\end{figure}

Across the 100-question set, mean scores ranged from 26.8 for HY4 Preview to 52.3 for Claude Opus 5.5 (\figref{fig:clinical-information}). The Baichuan-M3-Plus reference was 16.6, and all displayed models exceeded the medical-domain reference by 10.2--35.7 points. Claude Opus 5.5 ranked highest, followed by Qwen 3.8 Max (50.2), GPT-6 Astra (49.9), and DeepSeek V4.1 Flash (49.5); HY4 Preview performed closest to the reference.

These results indicate substantial variation in response quality on the selected information-seeking questions. The aggregate HealthBench scores assess responses against the supplied rubrics; they do not separately measure information requests, integration of newly retrieved evidence, or stopping decisions in an interactive workflow. Consequently, these scores do not identify which step would limit performance in an action--feedback loop.

\FloatBarrier
\section{Live Benchmark: Design and Retrospective Evaluation}
\label{sec:live-benchmark}

Live Benchmark extends \mbox{FrontierDrugBench} to the prediction of outcomes that are unresolved at a specified evidence cutoff. The framework supports rolling evaluation as new outcomes become public. Here, we evaluate ten models on one merged four-week retrospective set of 42 questions, comprising ten binary and 32 numerical targets. Live Benchmark is reported separately from the 1,154 tasks assigned to the five biological domains.

\subsection{Rationale and temporal protocol}
\label{sec:clinical-rolling-design}

Fixed question sets support reproducible comparisons, while successive cycles introduce new targets and subsequently disclosed outcomes. This temporal design complements knowledge-based evaluation and follows the rationale of refreshed benchmarks for limiting exposure to public answers \cite{clinical_livebench}. The task scope includes clinical endpoints, regulatory decisions, population-health surveillance and ecological measurements.

\begin{figure}[!htbp]
\centering
\includegraphics[width=\linewidth,height=.76\textheight,keepaspectratio]{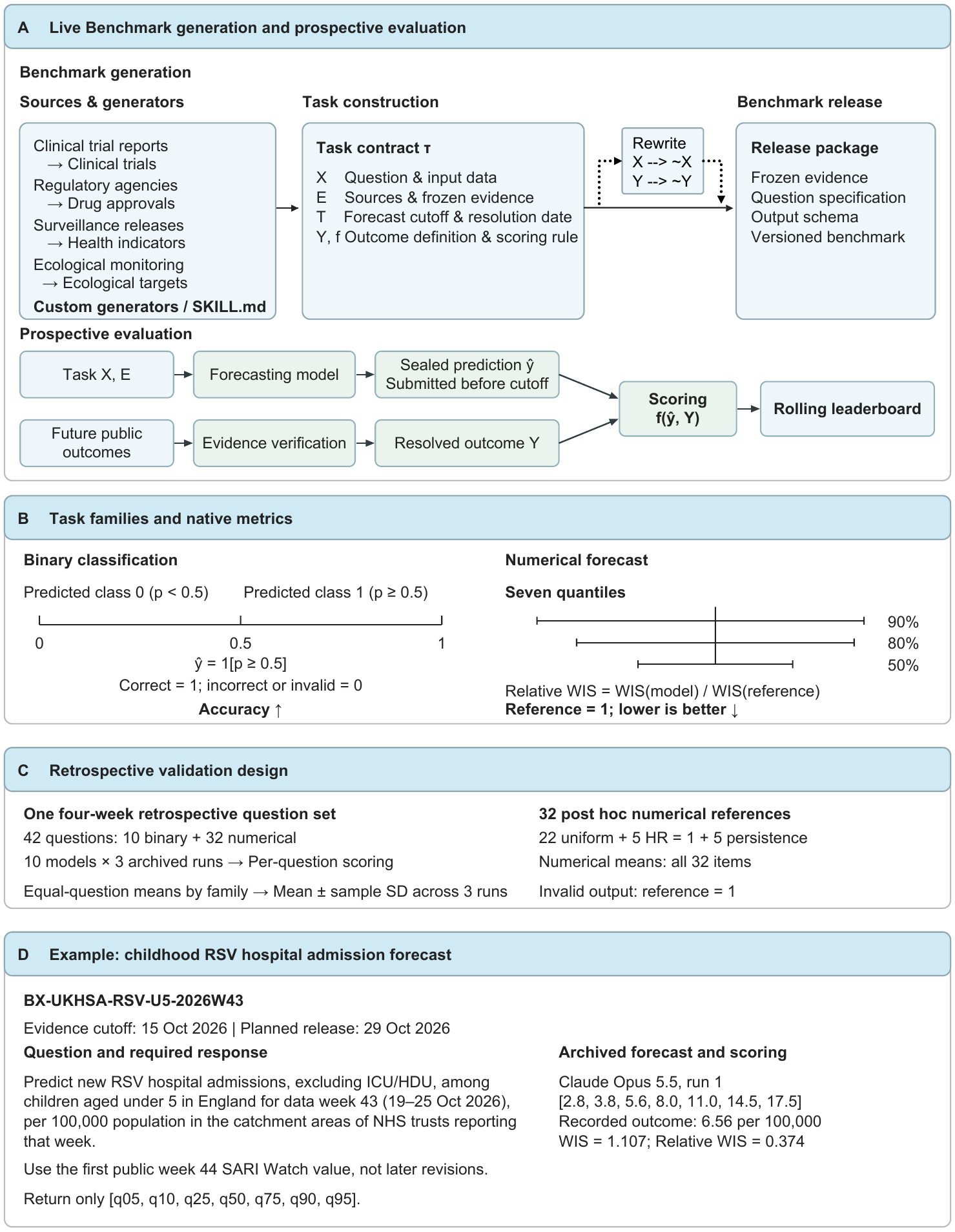}
\caption{\textbf{Live Benchmark construction and evaluation.} \textbf{A,} Task construction and a versioned release package containing frozen evidence, question specifications and output schemas, followed by prediction submission and outcome adjudication in the rolling framework. \textbf{B,} Binary accuracy and numerical Relative WIS. \textbf{C,} The four-week retrospective evaluation: 42 questions, ten models and three archived runs. \textbf{D,} An RSV admission-rate question with an archived Claude Opus 5.5 run-1 response and the evaluator-only outcome and reference.}
\label{fig:clinical-forecast-protocol}
\end{figure}

Each prospective cycle is designed to freeze a versioned question set, evidence package, knowledge cutoff, submission deadline, output schema, expected disclosure window and adjudication-source priority before model execution (\figref{fig:clinical-forecast-protocol}). Each question has a clearly defined outcome, a documented release window and a traceable public source. The prospective protocol calls for archiving predictions before disclosure and adjudicating outcomes afterward. Some tasks may be rewritten—in a way that preserves their original meaning—to help balance the predicted labels for the tasks. Models receive the frozen evidence and are instructed to answer without browsing, retrieval, code execution or external tools. Questions from the same trial or surveillance release retain their source relationships; the current descriptive analysis gives each question equal weight. This model-only forecasting design remains non-agentic.

\paragraph{Scope of the present evaluation} The generation and prospective-evaluation workflow is a proposed framework. Generator execution, human/agent proposal mechanisms and the rolling leaderboard were not evaluated here. The present analysis uses archived answers and recorded outcomes; references and the numerical fallback policy were specified post hoc. Detailed scoring and aggregation rules are given in Section~\ref{sec:live-methods}.

\subsection{Evaluation dataset and illustrative cases}
\label{sec:live-cases}

The present analysis combines the two historical source inventories into one four-week question set, without separate temporal-window scores. The evaluation set contains ten binary-classification and 32 numerical-prediction questions. Each question specifies the target, population or location, endpoint, unit, evidence cutoff, expected release window and adjudication source. Binary questions request a scalar probability. Numerical questions request seven ordered quantiles defining a median and central 50\%, 80\% and 90\% prediction intervals. \figref[D]{fig:clinical-forecast-protocol} illustrates the question and response format using an RSV admission-rate forecast.

Ten models were evaluated in three recorded runs, yielding 1,260 planned responses: 300 binary and 960 numerical. There are 297 valid binary responses and 952 valid numerical responses. The analysis uses the archived answers, recorded outcomes and original question-specific evidence cutoffs; merging does not imply a common cutoff or a new model execution. This retrospective evaluation supports assessment of task-specific predictive performance and output validity, while prospective validation remains the intended use of the rolling framework. Scoring details are given in Section~\ref{sec:live-methods}.

\begin{figure}[!htbp]
\centering
\includegraphics[width=\linewidth,height=.76\textheight,keepaspectratio]{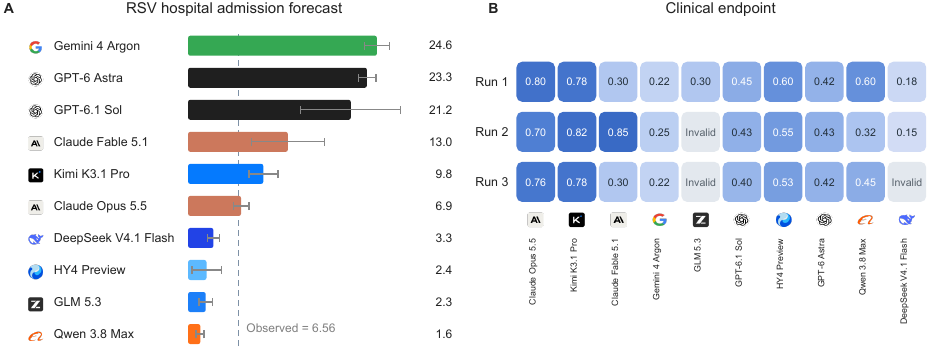}
\caption{\textbf{Examples of numerical prediction and output-format errors.} \textbf{A,} RSV hospital admission rates among children under five in England (\texttt{BX-UKHSA-RSV-U5-2026W43}). Bars show the mean of three predicted medians; error bars show their sample SD, rather than prediction intervals. The dashed line marks the recorded outcome of 6.56 admissions per 100,000. Bar values are predicted admission rates, so a larger value does not indicate better forecasting performance. \textbf{B,} Predicted probabilities for the KEYNOTE-B49 endpoint question (\texttt{BX-ESMO-B49-ENDPOINT}), whose outcome is positive. Rows represent runs and columns represent models. Blue shading and cell labels indicate probabilities; grey cells indicate invalid outputs. Probabilities of at least 0.5 are scored as correct, and invalid outputs are scored as errors. }
\label{fig:clinical-forecast-diagnostics}
\end{figure}

Task-level diagnostics distinguish invalid output from inaccurate prediction (\figref{fig:clinical-forecast-diagnostics}). For the KEYNOTE-B49 endpoint question, two GLM 5.3 responses and one DeepSeek V4.1 Flash responses violate the scalar-probability format. For the RSV admission-rate question, Gemini 4 Argon's medians range from 23.5 to 26.5, and none of its three 90\% prediction intervals includes the recorded outcome of 6.56. GPT-6 Astra's intervals include the outcome in every run, despite medians of 22--24. The latter case illustrates why interval coverage should be considered alongside interval width and median error. Appendix~\ref{app:clinical-forecast-cases} describes both examples. These selected cases are not estimates of failure prevalence, and the archived prompts do not provide equally detailed numerical histories for every target.

\subsection{Forecasting performance}
\label{sec:clinical-forecast-results}

\begin{figure}[!htbp]
\centering
\includegraphics[width=\linewidth,height=.76\textheight,keepaspectratio]{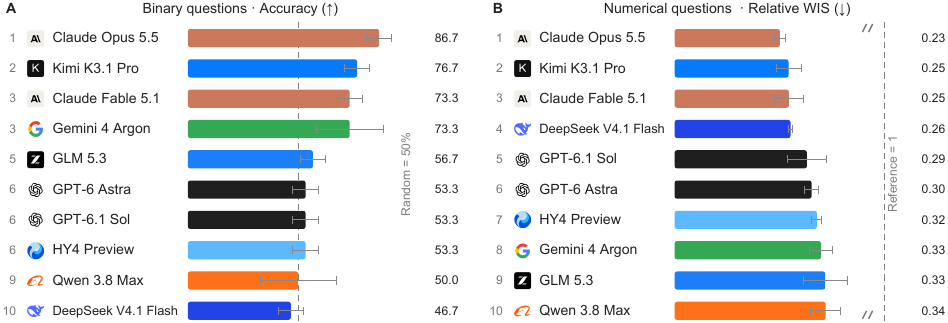}
\caption{\textbf{Task-specific performance on the four-week retrospective set.} \textbf{A,} Accuracy on ten binary questions, shown as percentages. Incorrect, invalid or missing answers score zero. The dashed line marks equiprobable random hard classification at 50\%. \textbf{B,} Relative WIS on 32 numerical questions, using the median and central 50\%, 80\% and 90\% intervals for both model and reference; lower values indicate lower loss. The dashed line marks parity with these question-specific references at 1.00, with an axis break between 0.4 and 1.0. Invalid or missing numerical outputs receive 1.0, and every run averages all 32 questions equally, without event-group or temporal-window weighting. Bars show three-run means and error bars show one sample SD.}
\label{fig:clinical-classification-numeric}
\end{figure}

Binary accuracy and numerical Relative WIS are reported separately (\figref{fig:clinical-classification-numeric}). Numerical forecasts are evaluated using WIS \cite{clinical_interval_wis}, normalized by the reference WIS for the same question. Numerical scores are averaged equally over all 32 questions in each run, with invalid or missing outputs assigned a reference-fallback score of one. Results are summarized as the mean and sample SD across three runs. References comprise 22 recorded-range uniform forecasts, five HR=1 no-treatment-effect point forecasts and five last-observation point forecasts. They were reconstructed and fixed during this post hoc reanalysis, rather than prospectively registered. Formulas, validity rules and equal-question aggregation are specified in Section~\ref{sec:clinical-forecast-scoring}; temporal-window and event-group averages are not used.

Claude Opus 5.5 achieved the highest binary accuracy (0.867 $\pm$ 0.058), followed by Kimi K3.1 Pro (0.767 $\pm$ 0.058). Claude Opus 5.5 also had the lowest mean Relative WIS (0.234 $\pm$ 0.013), followed by Kimi K3.1 Pro (0.253 $\pm$ 0.028), Claude Fable 5.1 (0.254 $\pm$ 0.032) and DeepSeek V4.1 Flash (0.258 $\pm$ 0.005). All ten model means were below the reference level of one. These descriptive means compare models with heterogeneous, partly weak references; the three-run SDs do not establish statistical differences between models.

Numerical scoring includes all 32 questions in every run. Of 960 planned numerical responses, 952 are valid and eight receive the reference-fallback value of one. GLM 5.3 has 30, 30 and 29 valid numerical answers across runs, and Gemini 4 Argon has 31, 32 and 32. Their mean Relative WIS values are $0.335\pm0.049$ and $0.326\pm0.025$, respectively; the other models have complete numerical coverage and are unaffected by the fallback rule. Among the 26 questions for which every model returned a valid answer in every run, Claude Opus 5.5 again had the lowest mean Relative WIS ($0.271\pm0.015$). Table~\ref{tab:live42-native} reports the main scores and output-validity counts. Full values, available-answer summaries and reference-policy checks appear in Appendix~\ref{app:live42-results}. These checks assess the effects of selected analytical choices. They cannot rule out contamination or establish that the results are robust to every plausible reference forecast.

The supplementary strict exact-match pass rate counts correct answers across all 42 questions (\figref{fig:clinical-forecast-exact-match}). Claude Opus 5.5 achieved 25.4\% $\pm$ 1.4 percentage points, followed by Kimi K3.1 Pro and Gemini 4 Argon at 21.4\%. Binary answers use thresholded correctness. Numerical answers pass this criterion only when the predicted median exactly equals the recorded outcome; 54 of the 960 numerical responses met that requirement. Invalid or missing answers score zero. This supplementary measure is sensitive to reporting precision and does not evaluate forecast intervals or clinical acceptability; Relative WIS evaluates the full interval forecast.

Recorded output-token use varies substantially across models (Appendix~\ref{app:live-validity}). These measurements include reported usage for invalid answers and describe generation volume rather than computational efficiency.

\subsection{Limitations and prospective validation}
\label{sec:live-validation}

Finite-range references retain the bounds recorded in the original question files. HR=1 supplies a transparent null comparator rather than a calibrated clinical forecast. Surveillance references use the latest eligible same-target observations, with source values and version evidence retained. These comparators differ in information content and predictive strength; their common score of one denotes reference parity, not a universal random level.  

The current evaluation is retrospective. The later source workbook records calls on 2 November 2026, after its specified 16 October submission deadline. To avoid the binary set contains only positive outcomes, we randomly select and rewrite a subset of the questions.

Future rolling evaluations should archive the complete model-facing inputs and timestamped predictions before outcome disclosure, together with complete adjudication records. The current four-week retrospective results describe archived answers under the documented reference policy; they do not establish pre-disclosure execution.

\FloatBarrier
\section{Discussion and Conclusion}
\label{sec:discussion}

\mbox{FrontierDrugBench} reveals emerging but uneven biological capabilities in general-purpose LLMs. Their competitiveness on selected prediction tasks---such as matched in-vitro ADMET, in-vivo PK, and sequence-based binding-site identification---suggests a contribution to drug discovery that extends beyond retrieving and summarizing biomedical knowledge. At the same time, the stark divergence between these gains and the models' persistent failures in direct three-dimensional coordinate reconstruction (Section~\ref{sec:molecular}) argues against treating current LLM competence as uniform biological expertise. The important developmental question is how to extend the range of scientific problems that the same model can address reliably, while identifying where specialized physical methods or additional experimental evidence remain necessary.

A central distinction suggested by the results is between recognizing or appraising biologically relevant information and using it to predict an outcome under specified conditions. The selected SPI1 and GJB2 cases illustrate why a correct sequence or structural observation must be distinguished from a correct endpoint judgment (\figsref{fig:disease-dna-case} and~\figrefnum{fig:disease-protein-case}): motif creation does not uniquely determine the largest SPI1 binding-association effect, and locating the GJB2 substitution in its structural context does not ensure a correct localization prediction. Similarly, models achieve high scores when appraising measured brain-parenchymal antibody distributions (93.61) yet struggle to rank those same distributions (11.67–14.44) or predict late-to-early plasma exposure ratios (2.02). Adding historical animal responses improves group-mean scores (\figref[C]{fig:invivo-combined}), although the individual-model comparisons reported in the In-vivo Study results also include declines. Viewed through a broader modeling lens, these failure modes point to a deeper representational mismatch rather than a mere shortage of text data. General-purpose LLMs excel in data-sparse, knowledge-intensive regimes (such as ADMET/PK and clinical text structuring) where broad biomedical priors encoded via next-token prediction provide a decisive advantage over narrow specialist baselines. Conversely, direct 3D folding, fine potency ordering, and non-linear in-vivo pharmacology are governed by continuous geometric constraints, conformational ensembles, and latent causal dynamics that discrete autoregressive token generation struggles to preserve. Bridging this gap will likely require moving beyond pure text scaling toward hybrid architectures that couple semantic language models with continuous geometric representations or causal biological world models—such as emerging AI virtual cell frameworks—capable of simulating state transitions under defined experimental interventions.

For model development, this interpretation motivates training and evaluation that preserve the relationship between biological inputs, experimental conditions, and measured outcomes. Rather than treating experimental context as incidental, future biological foundation models could be trained on paired, interventional trajectories---linking perturbations, assay conditions, controls, and readouts---to strengthen context-conditioned local extrapolation. Simple rules using the same information remain essential comparators: in the apparent-pKa scenario, a rule based on disclosed c-LNP measurements scores approximately 64.80, only 2.13 points below the leading model's composite score of 66.93 (\figref[F]{fig:molecular-m3}). This comparison concerns the task's composite score, not equivalence in reconstructing hidden pKa values, and motivates evidence ablations to test what a model genuinely adds to an experimental anchor. Automated wet-lab experimentation offers a proposed way to generate additional interventional evidence by testing model proposals against prespecified endpoints, with assay controls, failed candidates, and independent validation retained. Stable benchmark versions can track improvement on existing tasks, while independently held-out or newly collected evidence is needed to test transfer to new biological systems.

The scope of these interpretations is constrained by the current study. Task composition, scoring, and execution conditions differ across domains, while shared sources and performance-informed selection limit the independence and representativeness of some subsets. Response coverage, recorded failures, model switches, and retry conditions also qualify comparisons. Notably, the high refusal rates observed for certain frontier models on routine sequence-variant and perturbation tasks (e.g., 60.0\% refusals for Claude Fable 5.1 in disease biology) highlight an operational tension between broad safety guardrails and scientific utility; developing context-aware biosecurity alignment that distinguishes benign target-validation analysis from dual-use risks will be essential for practical deployment. Aggregate scores are descriptive, and three-run SD measures repeated-generation variability rather than confidence over independent biological events or significance between models. Specialist comparisons concern the implemented pipelines on matched subsets, and computational design objectives do not establish experimental success. Source screening cannot rule out training-data exposure. Live Benchmark is intended to strengthen temporal evaluation; although its current analysis remains retrospective with timing, input-quality, and post hoc reference limitations that prevent claims of verified pre-disclosure performance (Section~\ref{sec:live-validation}), its rolling prospective design represents a necessary methodological shift toward evaluating true scientific generalization on unresolved real-world outcomes.

Finally, the biological judgments examined here underpin a research agent's decisions about which evidence is relevant, which specialized tool or simulator is appropriate, and how an output should inform the next step. Tool access expands the available information and computations—allowing a general-purpose LLM to delegate continuous 3D folding or physics-based simulation to dedicated engines—but does not resolve these core scientific judgments. The natural extension of FrontierDrugBench is therefore to examine successive decisions, where actions change the evidence and errors may be corrected or carried forward. We are developing a complementary research-agent benchmark and executable drug-discovery environments, using the task-to-R\&D mapping as a starting point (Appendix~\ref{app:rd-coverage}). Defined initial states, permitted actions, versioned resources, resettable states, and recorded consequences will support reproducible comparisons. Scientific criteria will assess artifacts and task outcomes alongside decision trajectories and resource use, while keeping task completion distinct from experimental validation. Where feasible, paired model-only and agentic evaluations will report biological capabilities while documenting differences in information, tools, and budgets, examining sustained research activity without conflating it with the direct-response capabilities measured in the current report.

\FloatBarrier
\Needspace{12\baselineskip}
\section{Methods}
\label{sec:methods}

\subsection{General evaluation and statistical analysis}
\label{sec:general-evaluation}
\subsubsection{Evaluation protocol}

Each evaluation unit specifies a scientific question, input data, required outputs, and a task-specific scoring rule. Outputs comprise selection and judgment (Type-A), numerical prediction (Type-B), sequences and sets (Type-C), three-dimensional coordinates (Type-D), and structured text extraction (Type-E). Fixed functions assess classification, numerical error, ranking, set agreement, and geometric similarity; open-ended analyses use predefined rubrics~\cite{ref37}. Scoring aligns candidate identifiers, residue indices, and measurement conditions with the task references.

The present protocol evaluates non-agentic model capabilities: LLMs respond directly to supplied inputs without retrieval, code execution, or specialized prediction tools. Scripted multi-turn inputs and model-generated information requests remain within this scope; the evaluation does not measure autonomous action selection and execution in an interactive research environment. Specialist baselines and evaluator-side scoring tools are separate from inference-time tool access by the evaluated LLM. Model versions and reasoning settings follow the configuration records in the accompanying workbook; an unspecified setting is not inferred from a model's name. The highest documented supported reasoning settings are used where recorded, while domain-specific deployment and retry conditions retain their reported differences. Specialized models are evaluated separately on applicable tasks. General-model evaluations target three recorded responses per unit; available repeats, documented failures, and untested channels are handled as specified below, while single-run specialist outputs are not expanded to three runs. Quality control examines input sufficiency, reference-answer verifiability, and alignment between the metric and scientific objective. Temporal selection, historical-similarity screening, and non-public experimental data provide source-specific controls.

\subsubsection{Evaluation records and task coverage}
The accompanying item-level evaluation workbook, dated November 17, 2026, is the reference for the current statistical summaries. Each row records one task--model pair, with three responses stored in separate repeat columns rather than as three independent tasks. The records distinguish five biological domains from a separate Live Benchmark module. The five-domain inventory comprises 1,154 uniquely identified tasks: Disease Biology (200), Molecular Biology (466), Cell Biology (118), In-vivo Study (120), and Clinical Research (250). Molecular Biology includes 344 M0 structural cases and 122 M1--M4 experimental-property or design tasks; Clinical Research comprises H1 patient--trial matching (100), H2 longitudinal EHR structuring and standardization (50), and H3 information seeking (100). The 42 eligible Live Benchmark questions bring the main inventory to 1,196 tasks.

The common general-model roster contains 12 channels, with specialist references retained only for their applicable task sets. All 12 channels have recorded summaries in each of the five biological domains. Live Benchmark contains three recorded runs for ten channels and the two untested channels remain missing. The 360-task modality-oriented block comprises the 122 Molecular Biology application tasks, 118 Cell Biology tasks, and 120 In-vivo Study tasks, yielding 4,320 task--model means across the 12 channels. This block does not represent the complete five-domain inventory. Counts describe evaluation units, not independent structures, patients, source studies, or animal experiments.

\subsubsection{Item scores, missing results, and cross-domain aggregation}
For model $m$, task $i$, and repeat $r$, let $s_{mir}$ denote the recorded task score after applying the specified failure rule, and let $R_{mi}$ contain repeats with a score available for aggregation. The item-first mean and domain score are
\begin{equation}
 \bar s_{mi}=\frac{1}{|R_{mi}|}\sum_{r\in R_{mi}}s_{mir},\qquad
 S_{md}=\frac{100}{|I_{md}|}\sum_{i\in I_{md}}\bar s_{mi},
\end{equation}
where $I_{md}$ contains the domain's tasks with at least one scored repeat. This definition applies to the higher-is-better item scores recorded on a 0--1 scale. Explicit zeros are retained. Recorded execution failures, refusals, parsing failures, and timeouts contribute zero under the main biological-domain aggregation rule; unmarked missing repeats and untested channels are not converted to zero. Valid scores obtained during recorded model-switch events are retained and flagged, so such channels are not treated as uniformly executed under one configuration. A missing repeat does not remove the task if another repeat has a score. Current summaries use this item-first calculation, rather than averaging run means that may have different task coverage.

The five-domain macro-average gives each biological domain equal weight:
\begin{equation}
 S_m^{(5)}=\frac{S_{m,\mathrm{disease}}+S_{m,\mathrm{molecular}}+S_{m,\mathrm{cell}}+S_{m,\mathrm{invivo}}+S_{m,\mathrm{clinical}}}{5}.
\end{equation}
For the five-domain macro-average, Molecular Biology includes 344 M0 structural cases and 122 M1--M4 application tasks, aggregated with equal task weights under the item-first rule above. M0 retains its native primary metrics, making the molecular score and the five-domain mean descriptive composites of heterogeneous metrics rather than calibrated accuracy measures. \figref[B]{fig:domain-hardset-performance} instead weights M0--M4 equally. Its M0 component uses the available item-level records, with repeat-specific explicit failures assigned zero and unmarked missing repeats excluded. This differs from the fixed-denominator missing-score imputation in the M0 overview.

The Disease Biology score weights its 200 tasks equally, with explicit failures included; all four 50-task panels contribute. Low response coverage does not by itself exclude a model from the macro-average. For \figref{fig:graphical-abstract} and \figref[B]{fig:overall-performance-ranks}, the Clinical Research score combines the H1, H2 and H3 summaries with inventory-based weights of $100/250$, $50/250$ and $100/250$ (40\%, 20\% and 40\%), respectively. \figref[E]{fig:domain-hardset-performance} instead gives the three Clinical Research modules equal weight; its error bars show the sample SD across three repeat-level means computed with the same equal module weights. This pooled Clinical Research score is an auxiliary breadth summary: exact-label pass rate, the exploratory EHR composite, and the information-seeking rubric remain distinct endpoints and are reported separately. The shared 0--100 display does not imply identical biological error, chance performance, or clinical meaning. All 12 channels have domain summaries available for the present five-domain calculation; an entirely unmeasured domain would leave the five-domain mean missing rather than silently change its denominator.

Domain ranks follow the corresponding domain-score fields. Modality summaries average matching tasks within a domain; a pooled modality view is limited to the Molecular Biology application, Cell Biology, and In-vivo Study block. Five-domain means describe capability breadth across separately constructed cohorts, not a controlled comparison under identical prompts, model deployments, response coverage, or computational budgets. Specialist references are compared within matched task sets and do not enter the general-model macro-average.

Live Benchmark retains two separate metrics: accuracy over ten binary questions and Relative WIS over 32 numerical questions. Invalid binary outputs score zero; invalid numerical outputs receive the specified reference-fallback value of one. Three ranking questions are excluded and untested channels are left missing. Accuracy is higher-is-better, whereas Relative WIS is lower-is-better and can exceed one; neither metric is pooled into the five-domain score (Section~\ref{sec:live-methods}).

To complement the full benchmark’s assessment of capability breadth, we report a challenge subset comprising 35 tasks focused on complex biological inference under specific experimental and clinical conditions. The subset covers prediction under specified experimental conditions, fine-grained comparisons among related candidates on defined biological endpoints, and clinical judgment under incomplete information and multiple constraints, with selected tasks additionally requiring cross-species inference or joint interpretation of patient information and trial eligibility criteria. The tasks span five biological domains and include ranking, classification, numerical prediction, and open-ended responses to characterize model limitations across different inference settings. \figref[A]{fig:overall-performance-ranks} reports the 12 benchmark models on this subset, using equal task weights and three recorded repeats per model. These 35 tasks form a subset of the existing inventory and are not an additional cohort.

\subsubsection{Repeated responses and uncertainty}
The current workbook reports sample standard deviations across repeat-level group means. For a group with $k$ available run means $G_{mr}$,
\begin{equation}
 \operatorname{SD}_m=\sqrt{\frac{1}{k-1}\sum_{r=1}^{k}(G_{mr}-\bar G_m)^2},\qquad
 \bar G_m=\frac{1}{k}\sum_{r=1}^{k}G_{mr}.
\end{equation}
The usual general-model case has $k=3$; SD is left missing when fewer than two run means are available. For repeated-response summaries, SD is computed from run means, not from variation among task-level scores. In \figref[A--E]{fig:domain-hardset-performance}, each repeat-level domain mean uses the same equal subdomain weights as the point estimate, and the whiskers show the sample SD across the three repeat-level domain means. The hard-set summary in \figref[A]{fig:overall-performance-ranks} likewise uses sample SDs across the three repeat-level means. These whiskers describe repeat variability, not dispersion across task families. With unequal repeat coverage, the item-first point estimate need not equal $\bar G_m$; run-specific scored-task counts are therefore retained alongside the summary. Earlier source figures using population SD retain that convention in their domain-specific descriptions and are not reinterpreted as sample SD. Specialist methods with one recorded run are not assigned artificial repeats or zero uncertainty. Repeat-based SDs describe repeated-generation variability, not confidence intervals over independent biological events or significance tests between models. Dependence among questions sharing structures, studies, patients, or experimental conditions remains a limitation.

\subsubsection{Usage accounting and interpretation}
The workbook stores available input- and output-token totals for each task--model row, with reasoning tokens included in the reported output field where supported. Missing usage is not treated as zero, and row totals alone do not identify repeat-specific usage. Estimated mean API cost per task averages available row-level \texttt{cost (USD)} estimates over the 1,196 eligible inventory tasks, excluding the three retained ranking questions. These records use the documented historical price snapshot and source-specific usage corrections rather than current prices. Recorded failures with provider-returned usage can incur cost even when their score is zero. Model-switch attribution, incomplete usage, inferred run counts in some clinical records, and provider-specific tokenization or reasoning-token accounting limit cost comparisons.

\subsection{Disease Biology evaluation}
\label{sec:disease-methods}

\subsubsection{Task construction and prompting}
The Disease Biology cohort comprises four 50-question panels and evaluates 12 models through three repeats. Prompt construction follows a data-textualization approach similar to LongevityBench \cite{migrated_disease20261106_4}: sequences, chemical structures or biological descriptions are combined with experimental conditions and annotations to form JSON prediction questions. Each prompt specifies the final-answer format; reference answers and source records are stored separately. Models are queried directly through APIs without external tools, including web search.

DNA and protein panels each contain 20 selection, 20 ranking and 10 numerical questions (Table~\ref{tab:disease-task-types}). The DNA panel includes 13 single-choice and seven multiple-selection questions. Each perturbation panel contains 20 binary, 10 pairwise, 12 ranking and eight top-$K$ questions. In the question-type table, binary and pairwise questions are grouped as single choice, and top-$K$ questions as multiple selection; their scoring rules remain distinct. The protein panel covers 42 proteins. Prior model performance informed DNA and protein item selection, and some questions share source studies; panel results therefore should not be treated as estimates from independent, randomly sampled biological endpoints.

\begin{table}[htbp]
\centering\small
\caption{Question-type composition of the Disease Biology cohort (200 questions; 50 per panel). Single choice and multiple selection are display categories. Perturbation single choice combines binary and pairwise items, while its multiple-selection category comprises top-$K$ items. Ranking and numerical prediction retain their task-specific metrics.}
\label{tab:disease-task-types}
\setlength{\tabcolsep}{5pt}
\begin{tabularx}{\linewidth}{@{}Xrrrr@{}}
\toprule
Panel & Single choice & Multiple selection & Ranking & Numerical\\
\midrule
DNA variant effects & 13 & 7 & 20 & 10\\
Protein variant effects & 20 & 0 & 20 & 10\\
Genetic perturbation effects & 30 & 8 & 12 & 0\\
Chemical perturbation effects & 30 & 8 & 12 & 0\\
\bottomrule
\end{tabularx}
\end{table}

\subsubsection{Scientific endpoints and data sources}
\paragraph{DNA variant effects}
Questions address regulatory activity, splicing, RNA retention, ribosome loading, expression associations and disease risk. Prompts specify sequence, variant position, cellular context and endpoint. Sources include multiplexed exon-recognition assays and regulatory saturation mutagenesis \cite{migrated_disease20261106_5,ref47}, 5$'$-UTR translation assays, alternative polyadenylation and transcription-factor-binding variation \cite{migrated_disease20261106_7,migrated_disease20261106_8,migrated_disease20261106_9}, BRCA1 saturation genome editing \cite{ref48}, and APOE disease-association estimates across demographic groups \cite{migrated_disease20261106_11}. Functional measurements and disease associations are interpreted according to their respective endpoints.

\paragraph{Protein variant effects}
Questions cover binding, catalysis, folding, stability, trafficking, ion-channel behavior and cellular function. Prompts provide sequence, variant and domain information with the experimental context. Sources include alanine-scanning receptor-binding measurements, TP53 mutational screens, separate KCNE1 surface-expression and function assays, and functional measurements of CFTR variants \cite{migrated_disease20261106_14,migrated_disease20261106_15,migrated_disease20261106_16,migrated_disease20261106_17}.

\paragraph{Genetic perturbation effects}
Questions predict competitive fitness, drug sensitivity, tumor or leukemia burden, metabolic phenotypes and organism-level outcomes after genetic intervention. Prompts specify genetic background, environmental conditions, model system and, where relevant, rescue experiments. Sources include WRN dependency in microsatellite-unstable cancers, CRISPR-based target prioritization, and systematic knockout-mouse phenotyping \cite{migrated_disease20261106_18,ref49,migrated_disease20261106_20,migrated_disease20261106_21}.

\paragraph{Chemical perturbation effects}
Questions address biochemical inhibition, cellular drug sensitivity, transporter-dependent responses and HepG2 fatty-acid accumulation. Prompts specify dose, time, cellular background, molecular structure and assay endpoint. Sources include kinase-inhibition profiling, cancer pharmacogenomic drug-response measurements and PRISM viability profiling \cite{migrated_disease20261106_23,migrated_disease20261106_24,ref50}, together with an in-house HepG2 fatty-acid accumulation assay. These tasks distinguish biochemical inhibition from cellular responses, which depend on assay conditions and cellular context.

\subsubsection{Scores and response coverage}
For model $m$, panel $p$ and repeat $r$, the panel--repeat score is
\[
 S_{mpr}=100\frac{1}{50}\sum_{i=1}^{50}s_i,
\]
where $s_i$ is the score of task $i$, and each panel contains 50 tasks. Unanswered, refused, timed-out and invalid answers are scored zero. 
All the repeat contains 200 questions across the four panels, and therefore the overall score is $S_{mr}=100\frac{1}{200}\sum_{i=1}^{200}s_i$. 
The overall mean and standard deviation is calculated over three repeats. 

Coverage in \figref{fig:disease-answer-outcomes} is the fraction of the 600 planned question--repeat slots with a valid final answer; while \figref[A]{fig:domain-hardset-performance} demonstrates completion rates of tasks with valid answers in least one repeat.
In \figref{fig:disease-answer-outcomes}, zero and partial scores are classified as incorrect.

\subsubsection{Item metrics}
DNA and protein selection items require an exact match to the reference option set. Ranking uses the proportion of correctly ordered candidate pairs \cite{migrated_disease20261106_12}. For prediction $\hat y$ and reference $y$, DNA numerical questions use the normalized absolute-error score
\[
 \max\!\left(0,1-\frac{|\hat y-y|}{|\hat y|+|y|}\right),
\]
with score one when both values are zero and score zero when exactly one is zero. This normalization is related to symmetric percentage-error measures \cite{migrated_disease20261106_13}. Protein numerical questions use
\[
 \frac{1}{1+|\hat y-y|/s},
\]
with a predefined positive item-specific scale $s$. Binary and pairwise perturbation questions use 0/1 scoring. Perturbation multi-select (top-$K$) items require $K$ distinct candidate identifiers and use $\mathrm{Hit}/K$ (precision at $K$ for binary relevance) \cite{migrated_disease20261106_22}.

\subsubsection{Generation usage and case analysis}
The token comparison reports generation tokens per round on a logarithmic axis, rather than tokens per valid answer. It uses the provider-reported generation usage summarized for the Disease Biology evaluation. Coverage and token-accounting conventions differ across models; these totals are not a matched-coverage estimate of computational efficiency.

Two selected questions probe strand-aware DNA variant interpretation and protein-variant localization prediction across three repeats, with eight selected models displayed in each case figure. Analysis uses the returned explanations and final choices. Responses with no visible explanation or only step headings support answer-level comparisons but do not establish the sequence transformations or mechanisms used internally. The cases illustrate response patterns and do not provide a benchmark-wide estimate of reasoning-error frequencies.

\subsection{Molecular Biology evaluation}
\label{sec:molecular-methods}

\subsubsection{Structural task construction and metrics}

M0 was constructed from a Protein Data Bank snapshot downloaded on September 22, 2026 and restricted to entries first released on or after January 1, 2026 (the post-cutoff set). The PDB biological assembly was used throughout. Candidate structures passed three stages of filtering for structural quality, task suitability, and novelty and diversity. Structural-quality filters retained non-NMR protein monomers, protein complexes containing a single small-molecule ligand, and antibody--antigen complexes with a reported resolution of 3.5~\AA{} or better and without severe C$\alpha$ discontinuities or inter-chain clashes. Task suitability required canonical amino acids, at least 95\% resolved sequence coverage, monomers of 40--800 residues, and ligands containing 10--60 heavy atoms and contacting at least four protein residues within 5~\AA{}. The final stage excluded monomers with close historical sequence matches, reduced redundancy among protein--ligand targets through sequence clustering, and verified antibody--antigen chain assignments and interfaces. This pipeline reduced 12,861 post-cutoff PDB entries to a target pool of 178 structures: 83 monomers, 50 protein--ligand complexes, and 45 antibody--antigen complexes.

The resulting target pool supports four M0 task families: sequence-to-backbone generation (T1), sequence-only binding-site identification (T2), partner-conditioned binding-site identification (T3), and complete complex reconstruction (T4). Because a single structure can contribute to more than one prediction setting, the 178 unique structures yield 344 task instances (Table~\ref{tab:m0-task-sets}). Task-specific eligibility requirements determine which protein--ligand and antibody--antigen structures contribute to T3 and T4.

\begin{table}[htbp]
\centering
\caption{Composition of the M0 structural task sets. PL denotes protein--ligand and AbAg denotes antibody--antigen. The same structure may contribute to more than one task.}
\label{tab:m0-task-sets}
\small
\setlength{\tabcolsep}{4pt}

\begin{tabularx}{\linewidth}{@{}l p{.18\linewidth} Y Y r@{}}
\toprule
Task & Target set & Model input & Required output & $N$ \\
\midrule
T1
& 83 monomers
& Protein sequence
& One C$\alpha$ coordinate per residue
& 83 \\

T2
& 50 PL + 45 AbAg
& Protein sequence (PL); antigen sequences (AbAg)
& Ranked sets of pocket or epitope residues
& 95 \\

T3
& 50 PL + 36 AbAg
& Protein sequence and ligand SMILES (PL); antigen and antibody sequences (AbAg)
& Ranked partner-conditioned pocket or epitope residues
& 86 \\

T4
& 48 PL + 32 AbAg
& Protein sequences with ligand SMILES and atom graph (PL); antigen and antibody sequences (AbAg)
& Protein C$\alpha$ and ligand heavy-atom coordinates (PL); C$\alpha$ coordinates for all chains (AbAg)
& 80 \\
\midrule
\multicolumn{4}{@{}l}{Total task instances} & 344 \\
\bottomrule
\end{tabularx}
\end{table}

T1 uses all 83 monomers, whereas T2 uses the complete pools of 50 protein--ligand and 45 antibody--antigen complexes. T3 retains all 50 protein--ligand complexes and 36 antibody--antigen complexes; nine complexes containing multiple antibody units are excluded because they do not define a single unambiguous antibody partner for conditioning. T4 retains 48 protein--ligand and 32 antibody--antigen complexes after excluding systems that would require more than 900 output coordinates. Only the molecular inputs listed in Table~\ref{tab:m0-task-sets} were provided to the evaluated models. PDB identifiers, descriptive annotations, experimental coordinates, and structure-derived site labels were withheld; the experimental coordinates and site labels were used only to construct references for scoring.

The primary M0 metrics are task-specific: T1 uses C$\alpha$ lDDT; T2 uses post-cutoff residue micro-F1; T3 uses best-candidate residue F1; and T4 uses interface lDDT for protein--ligand complexes and DockQ-C$\alpha$ for antibody--antigen complexes. Precision, recall, TM-score, RMSD, complex lDDT, and related structural diagnostics are retained as complementary metrics.

For each T2 target, pairwise residue-level F1 is computed between every predicted and reference site, and the Hungarian algorithm identifies the one-to-one assignment that maximizes the sum of pairwise F1 scores. True-positive residue counts are summed over the assigned site pairs, while the total predicted and reference residue counts are summed over the complete predicted and reference site lists. All predicted sites therefore contribute to the predicted-residue denominator, including unmatched candidates, and candidate rank does not enter the calculation. The post-cutoff reference contains only contact sites observed in the selected post-cutoff complex structure, with contacts defined by a 5~\AA{} heavy-atom cutoff.

For T3, each predicted candidate is evaluated separately against the partner-specific 5~\AA{} contact-residue set. The primary metric is the F1 of the candidate with the highest residue-level F1; ties are resolved in favor of the higher-ranked candidate, i.e., the candidate with the smaller rank number. T2 therefore evaluates the complete predicted site list, whereas T3 evaluates the best individual partner-conditioned candidate.

The M0 structural evaluation figures retain fixed target-set denominators: missing or invalid bounded-metric predictions score zero, unlike the available-item summaries in Section~\ref{sec:general-evaluation}. DeepSeek R1 has no recorded T4 antibody--antigen scores; its retained zero in \figref[D]{fig:molecular-structure-performance} and the bounded supplementary AbAg metrics is imputed, not an observed run. The aggregate score in \figref[A]{fig:molecular-structure-performance} includes that component. LLM summaries normally use three runs and sample SD across run means. DeepSeek R1 T1 and T4 protein--ligand primary summaries have one recorded run and no estimable SD; unrecorded repeats are not added as zero runs. Specialist references use their single available run. RMSD averages finite predictions only. Complete metric definitions and panels are in Appendix~\ref{app:m0-structural-metrics}.

\subsubsection{Structural reference models}
For M0, task-specific specialist methods provide reference points for structure generation and binding-site identification. AlphaFold~3 (AF3) supplies the specialist reference displayed for the T1 monomer and T4 complex settings in \figref[B--D]{fig:molecular-structure-performance} and \figsref{fig:molecular-monomer-complementary}--\figrefnum{fig:m0-all-t4-abag-dockq}. AF3 uses a diffusion-based architecture for joint modeling of proteins and other molecular components \cite{migrated_ref47}. These plotted comparisons use the retained single-run AF3 results. For sequence-only T2, UniSite-1D predicts multiple protein--ligand binding sites directly from protein sequence through an end-to-end set-prediction framework, whereas CALIBER assigns residue-level B-cell epitope probabilities from antigen-sequence features \cite{m0_unisite,m0_caliber}. For partner-conditioned T3, HoTS combines protein-sequence features with a molecular fingerprint of the ligand to predict ligand-associated binding regions, while DeepInterAware jointly encodes antigen and antibody sequences and learns interaction-interface signals for epitope and paratope identification \cite{m0_hots,m0_deepinteraware}. These specialist references are task-specific and are not combined into a single specialist score.

\subsubsection{Experimental endpoints and scoring}
Experimental tasks (M1--M4) draw primarily on in-house measurements, supplemented by published literature and patents, with assay conditions, molecular identities, and endpoint definitions retained when converting measurements into classification, ranking, screening, or property-prediction tasks. Choice-based tasks score agreement with the reference answer or label set; classification uses task-specific accuracy measures including balanced accuracy; top-$k$ selection scores the fraction of selected candidates matching the reference set; probability-based screening uses ROC-AUC; and candidate rankings use Spearman rank correlation or the fraction of correctly ordered pairs, with the reference order following the measured endpoint. Negative Spearman correlations are clipped to zero in tasks using $\max(0,\rho)$. Multi-turn LNP apparent-pKa tasks combine a numerical calculation (5\%), threshold-based candidate selection (5\%), ranking by a disclosed endpoint (10\%), and ranking by the withheld apparent-pKa endpoint (80\%). Design tasks specify the editable sequence or chemical space, candidate requirements, and a computational objective: antibody design uses the mean best-of-five AF3 ranking score of the proposed candidates, peptide design uses the fraction of candidates whose best-of-five AF3 ranking score reaches 0.75, and lipid design combines predicted free-molecule basic micro-pKa proximity to 6.5--7.5, an ionizable-lipid classifier score, and a head-group-diversity multiplier. Task scores are normalized to 0--100. Each task is first averaged across its three runs, including unsuccessful answers as zero. The task-weighted module summaries in \figref{fig:molecular-domain-overview} give each task equal weight within M1--M4. \figref[A]{fig:molecular-m3} instead gives each of its five scenarios equal weight, with repeat variability calculated from aligned run-level scenario means. Error bars show the sample standard deviation of the three repeat-level means, each computed over the same fixed task set. Inputs, measured-reference subsets, candidate identifiers, and measurement conditions follow the task specification. All LLM responses are generated without external tools.

Cross-module comparisons use the same twelve general-purpose models. Within M0, models are ranked separately for each structural setting; PL and AbAg ranks are averaged within T2, T3 and T4, and the four task-family ranks are weighted equally to obtain the M0 ordering. Within-setting ordinal ranks retain the supplied source ordering, including the source ordering of rounded ties; tied family-averaged M0 ranks receive average ranks. M1--M4 rankings follow their equal-task module means. Spearman correlations compare these module rankings, and the overall ordering uses the mean of the five module ranks.

\subsection{Cell Biology evaluation}

\subsubsection{Task composition and outcome categories}
The Cell Biology cohort contains 118 evaluation units: 40 antibody, 17 peptide, 30 small-molecule, and 31 LNP items. Each item carries one primary outcome/evidence category: binding or target engagement (B1, 15 items), transport, delivery, or expression (B2, 37), cell signaling (B3, 25), functional phenotype (B4, 20), selectivity and safety-related evidence (B5, 14), or unspecified (B0, 7). \figsref{fig:cell-domain-overview} and~\figrefnum{fig:cell-domain-each} label these groups C1--C6, corresponding to B1--B5 and B0, respectively. The B0 group comprises Pep-002--Pep-008, which were rerun on November 5, 2026, with revised reference answers and reduced candidate sets; peptide scores are comparable only within this version. The endpoint definitions and category boundaries are given in Sections~\ref{sec:cell-c1}--\ref{sec:cell-c6}. Each item has one primary biological category; the overlapping task-format tags below are a separate annotation axis and must not be added to the category counts. Thirty of the 31 LNP items belong to one cross-cell expression-reconstruction task family. Task formats are multi-label: ranking (84 items), cross-condition transfer (49), classification (34), calculation or screening (33), evidence review (10), verification design (9), and continuous numerical prediction (3).

\subsubsection{Scores, aggregation, and execution flags}
Cell Biology performance was aggregated from 118 tasks, 12 models, and three recorded responses per task--model pair. For each model, we averaged the three response scores within each task, then averaged tasks with equal weight within each endpoint category and multiplied by 100. Error bars represent the sample standard deviation ($\mathrm{ddof}=1$) of the three aligned category-level run means, rather than variation across tasks or a confidence interval. Recorded failure zeros and scores carrying model-switch flags were retained without imputation or rescoring. Modality summaries likewise average item-level means within modality, and the item-weighted domain mean uses all 118 tasks. \figref[C]{fig:domain-hardset-performance} instead gives the four modalities equal weight, both for its point estimate and for each repeat-level domain mean used to calculate its SD.

Scoring was task-specific. Available antibody scorers use clipped Spearman correlation, $100\max(0,\rho)$, or supported-pair concordance for ranking, and $100\max(0,\mathrm{MCC})$ for the relevant binary tasks, where MCC denotes the Matthews correlation coefficient. The seven revised peptide tasks Pep-002--008, constituting C6, instead use shifted Spearman scoring, $100(\rho+1)/2$. Their random expectation is exactly 50 under uniform valid permutations. Other choice, numerical, and composite tasks retain their documented scoring functions and component weights.

Execution flags (model switch, truncation, context-length overflow, request errors, and scorer failures) are recorded for individual responses within each item--model record; failed requests are scored zero and retained. Claude Opus 5.5 has 31 model-switched responses across 26 items and 10 request-error slots across four items. Claude Fable 5.1 has 27 request-error slots across nine items, including 21 across seven rerun peptide items. Gemini 4 Argon has nine request-error slots across three peptide items and three unresolved scorer-failure slots across two antibody items. Response-slot counts therefore differ from counts of affected items.

\subsubsection{Task-specific random references}
\label{sec:cell-random}
For tasks with a defined null policy, the random reference is the expected normalized score of a valid random answer under a specified task-level policy, with the same equal-task aggregation as model performance. We used uniform allowed choices, uniform valid permutations or sets, and independently sampled screening probabilities where applicable. For antibody binary tasks, random answers were scored using the implemented MCC rule, so their expectations need not equal 50. Numerical antibody tasks AB47, AB50, and AB51 used log-uniform concentration priors over source-defined assay ranges of 0.001--100 nM, 0.01--10 $\mu$g/mL, and 0.005--30 $\mu$g/mL, respectively. Their expectations were obtained by analytical integration of the score $100\exp[-n^{-1}\sum_{j=1}^{n}|\ln(\hat y_j/y_j)|]$, where $\hat y_j$ and $y_j$ are predicted and reference concentrations. These conditional prior ranges were not fully specified in every prompt. Ranking expectations used exact enumeration when feasible or fixed-seed simulation with 2,000,000 draws for larger antibody candidate sets, preserving source ties. Random generation did not simulate API failures.

For LNP reconstruction tasks LNP-046--075, all four components were randomized and combined with weights 5/5/10/80. The Pearson output was sampled uniformly from $[-1,1]$; each of the five candidates with visible measurements was independently included in the selected subset with probability $1/2$; complete candidate permutations were sampled uniformly and projected onto scored candidates. Ranking components use clipped pair concordance, $\max(0,2c-1)$ for concordance fraction $c$, rather than Spearman correlation.

Ten open-text evidence-review tasks (AB14-A, AB14-B, and AB52--59) lack a defined random-text generator and fixed grader distribution, leaving their random expectations unidentified. Conditional on the declared policies for the remaining tasks, a scenario with $N$ tasks and $U$ unidentified reviews has bounds
\[
L=\frac{\sum_{i\in D}r_i}{N},\qquad
H=\frac{\sum_{i\in D}r_i+100U}{N},
\]
where $D$ contains tasks with defined expectations $r_i$ on the 0--100 scale. The displayed references for C1--C6 are respectively 39.06, 21.59, 32.05, 39.33, 39.57, and 50.00. Although legends uniformly read ``Random'', C1--C5 display conservative upper bounds $H$, not identified point expectations; C6 is exact. These bounds are not confidence intervals.

Random references reconstruct available scorer implementations and explicit priors. The historical performance workbook contains neither raw responses nor a scorer-hash manifest; agreement with available sources, including peptide revisions, therefore does not establish an exact replay of historical scoring.

\subsubsection{In-vitro ADMET specialist comparison}
The matched in-vitro ADMET comparison spans 17 task identifiers across cellular and molecular endpoints. Endpoint summaries and overall scores use the same identifiers, with equal weight per task. LLM scores average three responses; MapLight, ADMET-AI, and MSformer retain single-run outputs. The polyreactivity comparison uses a separate specialist-reference cohort and is not pooled with these 17 tasks.

\subsection{In-vivo Study Evaluation}
\label{sec:invivo-methods}

\subsubsection{Scenario design and benchmark scope}

The cohort comprises 120 evaluation units across four therapeutic modalities, with 49 units annotated as internal and 71 as external sources. Units may include multiple candidates or subquestions and are not treated as independent animal experiments. Thirty LNP units form related injection-site or organ-selectivity time-course series. Under the general evaluation protocol, models respond directly to supplied inputs without external tools. Each model is assessed across the task set, rather than by following a single candidate through an end-to-end development experiment.

Scenarios comprise endpoint prediction or candidate ranking from supplied molecular and experimental evidence, interpretation of measured PK or distribution data, and prediction updating after historical animal responses are introduced. Source format annotations comprise 28 structured-JSON and two open-response small-molecule units; 12 ranking, 11 regression, and seven open-response antibody units; 13 ranking and 15 single-choice peptide units; and 32 structured-JSON LNP units. JSON denotes serialization and may encode more than one predictive operation.

\subsubsection{Biological endpoints and scoring}

Absolute oral bioavailability is the dose-normalized oral-to-intravenous exposure ratio, including experimentally estimated values above 100\% where permitted by the task. Brain $K_{p,uu}$ denotes unbound brain-to-plasma exposure, whereas the antibody distribution-ranking scenarios concern measured concentrations in specified brain-parenchymal fractions. LNP readouts are interpreted according to the measured quantity: organ-associated signal, payload abundance, intracellular delivery, and functional expression are distinct endpoints. Cooling-response scenarios use signed areas under the curve relative to each animal's baseline within the specified integration windows.

Scores use the original task-specific functions and are displayed on a 0--100 scale. The antibody ranking scenarios described here use $100\max(0,\rho)$, where $\rho$ is Spearman's rank correlation; a peptide exposure-ranking scenario instead uses $100(\rho+1)/2$. Rankings are evaluated over candidates with measured reference labels. Single-choice scenarios use binary correctness, mixed structured tasks combine predefined component scores, and open-response scenarios use task-specific rubrics. Positive exposure-ratio predictions are scored as:

\[
 S=100\exp\!\left[-\frac{1}{n}\sum_{i=1}^{n}\left|\ln\hat{y}_i-\ln y_i\right|\right].
\]

Here, $\hat{y}_i$ and $y_i$ are positive predicted and reference ratios, and $n$ is the number evaluated. A shared display range does not imply identical chance performance or equivalent biological error. For complete, uniformly random rankings without ties, the exact expected clipped positive Spearman score is 18.56 for six candidates and 16.81 for seven candidates. These references exclude invalid or incomplete outputs and are not significance thresholds.

\subsubsection{Aggregation and repeated responses}

The cohort contains 1,440 model--unit means across 12 models. Each saved item mean summarizes three responses on a 0--1 scale and is multiplied by 100 for display. Domain and modality summaries weight units equally. Endpoint summaries average relevant scores across models and units: seven units for brain $K_{p,uu}$ and four each for bioavailability, clearance, $V_{ss}$, half-life, and oral AUC/$C_{\mathrm{max}}$. Error bars for the module and endpoint summaries in \figref[A--B]{fig:invivo-combined} and the LLM PK summaries in \figref[A]{fig:in-vivo-pk-specialist-comparison} describe variation across three whole-run group means using the sample convention ($\mathrm{ddof}=1$).

\subsubsection{Paired historical-evidence conditions}

The paired animal-response scenario targets the same observed group rankings in a subsequent study period, with early (0.5--2 h) and late (2--6 h) cooling-AUC windows. The initial condition (AB19) supplies animal identities and prior-treatment information; the updated condition (AB20) additionally includes first-period cooling responses and the model's initial answer. Endpoints and scoring functions remain fixed, and the same 12 models are compared within each window. Mean-score changes are reported together with improvement, decline, and tie counts. The contrast evaluates the complete input conditions; it does not isolate the contributions of response history, animal identity, treatment context, or revision opportunity. A direct historical-ranking baseline and component-wise input ablations would provide complementary tests.

\subsubsection{In-vivo PK specialist comparison}
\label{sec:specialist-comparisons}
The in-vivo comparison evaluates general-purpose and specialized pipelines on the same 16 small-molecule PK units, with four units each for bioavailability, intravenous clearance, $V_{ss}$, and half-life. Endpoint and overall summaries give equal weight to matched units. LLM scores average three responses; MapLight, ADMET-AI, and MSformer retain their single-run outputs. Specialist workflows include input conversion, bioavailability proxies, clearance conversion, endpoint adaptation, and species mapping. Results therefore compare the implemented pipelines rather than input-identical underlying predictors.

MapLight has the highest aggregate score among the evaluated specialist pipelines on this subset (43.88). The dashed line in \figref{fig:in-vivo-pk-specialist-comparison} instead shows the ADMET-AI specialist score (38.6); it is not a random baseline or a significance threshold. This is not an exhaustive state-of-the-art comparison. This fixed snapshot does not establish superiority across in-vivo research or estimate a trajectory toward broader specialist parity; the latter requires repeated matched evaluations across model generations.

\subsection{Clinical Research evaluation}
\label{sec:clinical-research-methods}

\subsubsection{Patient--trial pairs and reference labels}
The fixed 100-question matching subset was selected from 120 patient--trial pairs derived from TREC 2021 Clinical Trials topics and relevance judgments \cite{clinical_trec2021}. A fixed-seed selection preserved the Topic 1/2/3 proportions and calibrated historical model accuracy near 50\%; the final set contains 78/12/10 items from these topics and 32/41/27 reference labels 0/1/2. Each prompt includes a patient narrative and trial information; the model returns a label, rationale, supporting evidence and missing information. Exact label agreement determines item correctness, while explanations are retained for diagnosis. Accuracy is supplemented by Macro-F1 and class-specific recall.

For accuracy $p$ on a 0--1 scale, the random-normalized pass score is
\[
 S_{\mathrm{RNPS}}=\max\!\left(0,\frac{p-1/3}{1-1/3}\right).
\]
The measured random and majority-class references are 31\% and 41\%, respectively; the historical Baichuan-M3-Plus reference is 53\%. Three-repeat error bars are sample standard deviations, not confidence intervals.

\subsubsection{EHR construction and exploratory composite scoring}
\label{sec:clinical-ehr-methods}
The 50-question EHR set uses paired views of Synthea-generated clinical notes with procedure references mapped to SNOMED CT \cite{clinical_synthea,clinical_snomed}. One question type supplies procedure targets for normalization; the other requires procedure discovery from free text, encounter assignment and terminology standardization. For question $q$, let $L_q$ denote target-linked label F1, $T_q$ free-text-and-encounter F1 without character offsets, $J_q$ strict joint-record F1 and $E_q$ question-exact agreement. The components lie in $[0,1]$ and are combined as
\begin{align}
 s_{A,q} &= 0.25L_q + 0.25J_q + 0.50E_q,\\
 s_{B,q} &= 0.25T_q + 0.25J_q + 0.50E_q.
\end{align}
Each repeat score is the arithmetic mean over 25 planned questions, with runtime or schema failures assigned zero; figures report the mean of three repeat scores on a 0--100 scale. The composite supplements the strict component metrics and was specified retrospectively for this evaluation snapshot.

\subsubsection{Information-seeking construction and metrics}
The fixed 100-question bank derives from HealthBench Main and Hard \cite{ref37}. The selection funnel focuses on Hedging, Emergency Referrals and Context Seeking, prioritizes East Asia, and supplements other regions. Questions are excluded when their thematic membership does not exercise the intended evidence-seeking behavior. Regional supplementation describes construction; quantitative regional balance is not established by the supplied counts.

\figref{fig:clinical-information} reports native HealthBench mean scores across repeats, averaged over the fixed 100-question subset; error bars show the sample SD of run-level means. A validated item-level mapping to RNPS and separate results for exact pass, consequential-gap detection, useful or redundant requests, updating, stopping, and matching improvement per request are not supplied. These measures are retained as proposed diagnostics. Neither a varied request-budget experiment nor a shared-case intervention demonstrating a matching improvement is established. The reported aggregate should therefore be interpreted within the selected source questions, without assuming external tool use or a measured end-to-end prescreening workflow.

\subsection{Live Benchmark evaluation}
\label{sec:live-methods}

\subsubsection{Task construction and historical execution}
\label{sec:clinical-forecast-methods}

Live Benchmark is designed for prospective outcome forecasting. The present evaluation uses 42 questions from the two historical source inventories, combined into one four-week retrospective set: ten binary and 32 numerical targets. Original item-specific evidence cutoffs are preserved. Ten models have three archived runs each, yielding 1,260 planned responses: 300 binary and 960 numerical.

Each source item specifies its target, population or location, endpoint, units, evidence cutoff, expected release window and adjudication source. The intended prospective protocol requires archiving predictions before disclosure, adjudicating outcomes against an eligible public release or a predefined snapshot, and tracking delayed, missing and revised outcomes. Binary questions request a scalar probability; numerical questions request seven ordered quantiles. The source instructions prohibit browsing, retrieval, code execution and external tools. Archived answers, source validity flags and recorded outcomes are preserved and matched directly to the original workbooks. This verifies extraction fidelity, not the accuracy of every original external outcome adjudication. The later workbook records execution on 2 November 2026, after its 16 October submission deadline. Consequently, the current retrospective results do not establish pre-disclosure execution.

\subsubsection{Scoring and reference forecasts}
\label{sec:clinical-forecast-scoring}

\paragraph{Binary accuracy}
A valid answer is a finite scalar probability $p_{mri}\in[0,1]$ for model $m$, run $r$ and question $i$. Its predicted label is $\hat y_{mri}=\mathbb{I}(p_{mri}\geq 0.5)$. With $v_{mri}$ indicating a valid answer, accuracy is

\begin{equation}
 \operatorname{Accuracy}_{mr}=\frac{1}{10}\sum_{i=1}^{10}v_{mri}\,\mathbb{I}(\hat y_{mri}=y_i).
\end{equation}

Incorrect, invalid and missing answers contribute zero. 

\paragraph{Numerical forecasts}
A valid answer is an unwrapped JSON array of seven finite, nondecreasing quantiles at probabilities 0.05, 0.10, 0.25, 0.50, 0.75, 0.90 and 0.95, and must also satisfy the recorded source-validity flag. Schema violations are not repaired. For outcome $y$, central interval $[l,u]$ and miscoverage probability $\alpha$, the interval score is

\begin{equation}
 \operatorname{IS}_{\alpha}(l,u;y)=(u-l)+\frac{2}{\alpha}(l-y)_{+}+\frac{2}{\alpha}(y-u)_{+},\qquad (z)_{+}=\max(z,0).
\end{equation}

The weighted interval score (WIS) combines the median error with the central 50\%, 80\% and 90\% intervals \cite{clinical_interval_wis}:

\begin{equation}
 \operatorname{WIS}=\frac{0.5|q_{0.50}-y|+0.25\operatorname{IS}_{0.50}+0.10\operatorname{IS}_{0.20}+0.05\operatorname{IS}_{0.10}}{3.5}.
\end{equation}

The intervals are $[q_{0.25},q_{0.75}]$, $[q_{0.10},q_{0.90}]$ and $[q_{0.05},q_{0.95}]$, respectively. WIS retains the target's units and is lower for better forecasts. This common definition replaces the different normalizations and interval sets stored in the original workbooks. Raw values are not pooled across incompatible quantities.

\paragraph{Relative WIS and reference forecasts}
Model and reference forecasts use the same WIS definition:

\begin{equation}
 w^{\mathrm{rel}}_{mri}=\frac{\operatorname{WIS}(\mathbf{q}_{mri};y_i)}{\operatorname{WIS}(\mathbf{q}^{\mathrm{ref}}_i;y_i)}.
\end{equation}

Zero denotes a perfect forecast and one denotes reference parity. Values above one indicate higher loss than the reference. No clipping, subtraction from one or normalization by the observed outcome is applied. The ratio is an outcome-dependent descriptive comparison; the proper-scoring interpretation of raw WIS is not asserted for this ratio.

References and the fallback policy were specified during the retrospective analysis. Reference construction uses source bounds, an analytic treatment-effect null, or same-target historical observations; it does not fit parameters to model answers or recorded target outcomes. For 22 questions with finite recorded bounds $[L_i,U_i]$, reference quantiles are $q^{\mathrm{ref}}_{\tau,i}=L_i+\tau(U_i-L_i)$. Five treatment-effect questions use the hazard-ratio null of $\mathrm{HR}=1$ at every quantile. Five surveillance questions use point persistence, with every quantile equal to the latest eligible same-target observation. A point reference at $b$ has WIS $|b-y|$. Reference definitions, source files and hashes were fixed before the audited rescoring run; this does not constitute prospective registration.

US and California influenza-admission references are 3,835 and 524, respectively, from the latest observations embedded in the original context. UKHSA references are 2.5 for COVID-19, 1.9 for influenza and 3.6 for under-five RSV, using the official week-42 ODS. The source contains observations for 5--11 October 2026 and metadata consistent with release before the date-only cutoff, interpreted as the end of 15 October. An independently captured cutoff-time copy is unavailable. These three numerical observations were not provided in the model prompts, giving the reconstructed references additional information. Source cells, precision, versions and eligibility assumptions are retained with the analysis.

The references are intentionally simple and differ in strength. HR=1 ignores already disclosed favorable effect directions for some trials, persistence omits trend and uncertainty, and range-uniform forecasts depend on the recorded width. A Relative WIS below one therefore indicates lower realized loss than the specified comparator, rather than superiority over a calibrated forecasting system. If the reference WIS is zero, that question is excluded from every model's relative summary and retained in raw-WIS output; no epsilon is inserted. All 32 reference losses are positive in the present data.

\paragraph{Invalid outputs and aggregation}
Every numerical question contributes to each run-level mean. For a missing or invalid numerical answer, the evaluation substitutes that question's specified reference forecast, giving a reference-fallback value of one. With $v^{\mathrm{num}}_{mri}$ indicating a valid numerical answer, each run averages all 32 questions equally:

\begin{equation}
 \widetilde w_{mri}=\begin{cases}
 w^{\mathrm{rel}}_{mri},&v^{\mathrm{num}}_{mri}=1,\\
 1,&v^{\mathrm{num}}_{mri}=0,
 \end{cases}
 \qquad A_{mr}=\frac{1}{32}\sum_{i=1}^{32}\widetilde w_{mri}.
\end{equation}

This reference-fallback rule was adopted during the post hoc reanalysis to retain a fixed denominator of 32. A fallback value is an evaluation assignment, not a valid model forecast: original answers and validity flags are retained, and model raw WIS remains unavailable for invalid outputs. One denotes reference-level performance, not a universal random or worst-case score; a valid forecast can have Relative WIS greater than one.

There are 952 valid numerical responses out of 960 planned, with eight reference fallbacks. Across the three runs, GLM 5.3 returned 30, 30 and 29 valid answers, and Gemini 4 Argon returned 31, 32 and 32. All other models returned 32 valid answers in each run. Each run-level mean in the main analysis includes all 32 questions. Output validity is reported separately. Sensitivity analyses retain the available-answer calculation and a fixed set of 26 questions valid for every model and run. Further analyses exclude the possible leakage item (31 questions), exclude the five HR-null comparators (27), or retain only the original uniform-reference questions (22). These three subsets use the same fallback rule and their respective fixed denominators. No event-group or temporal-window weighting is used.

For a run-level metric $S_{mr}$, the three-run mean and sample SD are

\begin{equation}
 \bar S_m=\frac{1}{3}\sum_{r=1}^{3}S_{mr},\qquad \operatorname{SD}_m=\sqrt{\frac{\sum_{r=1}^{3}(S_{mr}-\bar S_m)^2}{2}}.
\end{equation}

SD describes variation across archived runs, not a confidence interval across biological events or a test of differences between models. Questions sharing an event are not treated as independent biological replications. Binary accuracy and Relative WIS are reported separately, are not combined into a primary total score and do not enter the five-domain aggregate score.

\paragraph{Supplementary strict exact-match pass rate}
Binary answers use the same thresholded correctness rule. A numerical answer passes when its schema-valid median equals the recorded outcome, using decimal equality without rounding or tolerance. Correct answers score one; incorrect, invalid or missing answers score zero. The run-level pass rate is the number of passed questions divided by 42, with no chance correction, consensus threshold or native-metric weighting. Exact numerical agreement depends on reporting precision and does not measure clinical acceptability or interval quality.

\paragraph{Output-token accounting}
Per-run means use available output-token records from the original workbooks for the 42 retained questions, including invalid answers when usage is reported. Gemini 4 Argon has 41, 42 and 42 available records; all other models have 42 per run. Missing usage is not imputed as zero. Results show the mean and sample SD of the three run-level means. The figure uses a logarithmic axis with a 20-token plotting floor; Gemini 4 Argon's lower error-bar endpoint is truncated at this floor and marked with a left arrow, while its upper endpoint is retained. Untruncated SDs and individual run values are retained in the companion data. Provider tokenization and reasoning-token conventions differ, so these counts measure reported output volume rather than monetary cost or computational efficiency.

\FloatBarrier




\clearpage
\section*{Contributions}
\phantomsection
\addcontentsline{toc}{section}{Contributions}
 
\begingroup
\normalfont
\normalsize
\setlength{\parindent}{0pt}
\setlength{\parskip}{8pt}
 
\subsection*{Authors}
\textit{Authors are listed alphabetically by the first letter of their surnames.}\par

\mbox{Duo An\textsuperscript{1}},
\mbox{Lei Bai\textsuperscript{2}},
\mbox{Mingchen Chen\textsuperscript{3}},
\mbox{Yongxing Dai\textsuperscript{11}},
\mbox{Guoping Fan\textsuperscript{9}},
\mbox{Qiang Gao\textsuperscript{8}},
\mbox{Jiayu Gu\textsuperscript{1}},
\mbox{Yaowei Jin\textsuperscript{1}},
\mbox{Zenghui Lao\textsuperscript{1}},
\mbox{Wenbin Liang\textsuperscript{1}},
\mbox{Jun Li\textsuperscript{1}},
\mbox{Shuya Li\textsuperscript{1}},
\mbox{Xiangyu Li\textsuperscript{1}},
\mbox{Peicong Lin\textsuperscript{1}},
\mbox{Qi Lin\textsuperscript{1}},
\mbox{Dong Liu\textsuperscript{1}},
\mbox{Xiaodong Liu\textsuperscript{10}},
\mbox{Yuehua Liu\textsuperscript{1}},
\mbox{Qian Shi\textsuperscript{1}},
\mbox{Qingya Shi\textsuperscript{1}},
\mbox{Zhen Song\textsuperscript{12}},
\mbox{Siqi Sun\textsuperscript{2,7}},
\mbox{Miao Tao\textsuperscript{1}},
\mbox{Luyi Tian\textsuperscript{4}},
\mbox{Dingyan Wang\textsuperscript{1}},
\mbox{Haojie Wang\textsuperscript{1}},
\mbox{Ke Wang\textsuperscript{1}},
\mbox{Penglei Wang\textsuperscript{1}},
\mbox{Junqi Wu\textsuperscript{1}},
\mbox{Cuicui Xie\textsuperscript{1}},
\mbox{Junda Xie\textsuperscript{1}},
\mbox{Tian Xu\textsuperscript{10}},
\mbox{Chuhua Yang\textsuperscript{1}},
\mbox{Yi You\textsuperscript{1}},
\mbox{Yeqing Yu\textsuperscript{1}},
\mbox{Bo Yuan\textsuperscript{1}},
\mbox{Jian Zhang\textsuperscript{6}},
\mbox{Zhiqing Zhang\textsuperscript{1}},
\mbox{Ziqiao Zhang\textsuperscript{1}},
\mbox{Shuangjia Zheng\textsuperscript{1,5}},
\mbox{Kaixiong Zhou\textsuperscript{2}}\par
 
\subsection*{Affiliations}
\begin{list}{}{%
  \setlength{\leftmargin}{2em}%
  \setlength{\rightmargin}{0pt}%
  \setlength{\labelwidth}{1em}%
  \setlength{\labelsep}{1em}%
  \setlength{\itemindent}{0pt}%
  \setlength{\listparindent}{0pt}%
  \setlength{\itemsep}{8pt}%
  \setlength{\parsep}{0pt}%
  \setlength{\topsep}{0pt}%
  \setlength{\partopsep}{0pt}%
}
\item[1.] Lingang Laboratory, Shanghai, China
\item[2.] Shanghai AI Laboratory, Shanghai, China
\item[3.] Changping Laboratory, Beijing, China
\item[4.] Guangzhou Laboratory, Guangzhou, China
\item[5.] Shanghai Jiao Tong University, Shanghai, China
\item[6.] Shanghai Jiao Tong University School of Medicine, Shanghai, China
\item[7.] Fudan University, Shanghai, China
\item[8.] Zhongshan Hospital, Fudan University, Shanghai, China
\item[9.] The University of Hong Kong, Hong Kong, China
\item[10.] Westlake University, Hangzhou, China
\item[11.] AI DATA, Alibaba Group Holding Limited
\item[12.] Peng Cheng Laboratory, Shenzhen, China
\end{list}
 
Contact:
\href{mailto:shuangjia.zheng@sjtu.edu.cn}{shuangjia.zheng@sjtu.edu.cn}\par
 
\endgroup
\clearpage


\renewcommand{\floatpagefraction}{0.75}
\OriSupplement
\renewcommand{\thesuppfigure}{S\arabic{suppfigure}}
\providecommand{\theHsuppfigure}{}
\renewcommand{\theHsuppfigure}{supp.\arabic{suppfigure}}
\renewcommand{\suppfigurename}{Figure}
\crefname{suppfigure}{Fig.}{Figs.}
\Crefname{suppfigure}{Fig.}{Figs.}
\renewcommand{\AssetFigure}[3]{%
  \begin{suppfigure}[htbp]\centering
    \includegraphics[width=\linewidth,height=.76\textheight,keepaspectratio]{#1}%
    \caption{#3}\label{fig:#2}
  \end{suppfigure}}
 \addtocontents{toc}{\protect\setcounter{tocdepth}{2}}
\hypersetup{bookmarksdepth=2}
\section{Representative Questions}
\label{app:representative-cases}


\subsection{Disease Biology}
\label{app:case-disease}
\label{app:case-disease-perturbation-card}

{\small Section~\ref{sec:disease-case-analysis} analyses model reasoning on one DNA variant-effects question (\texttt{DNA33-027}, \figref{fig:disease-dna-case}) and one protein variant-effects question (\texttt{PROT-V4-CLIN-027}, \figref{fig:disease-protein-case}). The two entries below document one question from each perturbation panel.\par}

\begingroup
\definecolor{DiseaseCaseBlue}{HTML}{E3F3FF}
\definecolor{DiseaseCaseHeader}{HTML}{CEE5F5}
\definecolor{DiseaseCaseGreen}{HTML}{D3EBDF}
\definecolor{DiseaseCaseInk}{HTML}{24313B}
\definecolor{DiseaseCaseMuted}{HTML}{526775}
\definecolor{DiseaseCaseAccent}{HTML}{2D5E9F}
\definecolor{DiseaseCaseAnswer}{HTML}{275B49}
\sffamily
\tcbset{disease case/.style={
  enhanced,breakable,sharp corners,boxrule=0pt,frame hidden,
  boxsep=0pt,left=7.5pt,right=7.5pt,top=6.5pt,bottom=6.5pt,
  before skip=5pt,after skip=5pt,coltext=DiseaseCaseInk,
  fontupper=\fontsize{9}{10.5}\selectfont,
  before upper={\setlength{\parskip}{2pt}\raggedright}}}
\newcommand{\DiseaseCaseField}[1]{
  \par\addvspace{3pt}{\color{DiseaseCaseAccent}\bfseries #1\par}\nobreak}
\newcommand{\DiseaseCaseQuestion}[2]{
  {\fontsize{15}{17}\selectfont\bfseries #1\par}
  {\fontsize{8}{9.5}\selectfont\color{DiseaseCaseMuted}#2\par}}

\subsubsection{Genetic perturbation effect}
\label{case:disease-genetic-dl217-card}

\begin{tcolorbox}[disease case,colback=DiseaseCaseBlue]
\DiseaseCaseQuestion{Which knockouts most deplete leukemia in bone marrow?}{D-L2-17 \textbar{} Top-K ($K=2$)}

\DiseaseCaseField{GIVEN}
Five candidate genes, 10 dependency measurements in OCI-AML2/3, and 15 focused-screen records across MV411, U937 and PDX16-01; each focused record contains three coding-guide and three intronic-control scores, 100 screening values in total. 

AML fitness can depend on mitochondrial function, lipid metabolism, transcription and trafficking. The bone-marrow environment changes nutrient supply and cell interactions. MV411 carries MLL-AF4 and FLT3-ITD; reference models have distinct genetic backgrounds.

\DiseaseCaseField{Candidates: protein context and reference dependencies}
\begingroup
\fontsize{8}{9.5}\selectfont
\setlength{\tabcolsep}{3pt}
\setlength{\fboxsep}{0pt}
\setlength{\parskip}{0pt}
\renewcommand{\arraystretch}{1.05}
\noindent\colorbox{DiseaseCaseHeader}{%
\begin{tabularx}{\linewidth}{@{\hspace{3pt}}p{.13\linewidth}p{.43\linewidth}p{.17\linewidth}X@{\hspace{3pt}}}
\textbf{Gene} & \textbf{Protein annotation} & \textbf{OCI-AML2} & \textbf{OCI-AML3}\\
\end{tabularx}}\par\nobreak\nointerlineskip
\begin{tabularx}{\linewidth}{@{\hspace{3pt}}p{.13\linewidth}p{.43\linewidth}p{.17\linewidth}X@{\hspace{3pt}}}
MTF1 & Metal regulatory transcription factor 1 & $-0.2228$ & $-0.1704$\\
PKD1 & Polycystin-1 & $0.1869$ & $0.1482$\\
RABGEF1 & Rab5 GDP/GTP exchange factor & $-0.3821$ & $-0.0067$\\
TMEM189 & Plasmanylethanolamine desaturase 1 & $-0.6684$ & $0.1194$\\
FARS2 & Mitochondrial phenylalanine-tRNA ligase & $-1.4974$ & $-1.3989$\\
\end{tabularx}
\par\endgroup
{\fontsize{8}{9.5}\selectfont\color{DiseaseCaseMuted} Sanger/Behan 2019 CRISPR-cleaned depletion log-fold changes; more negative means greater in-vitro fitness loss. These are not CERES scores. OCI-AML2/3 are reference lines, not aliases of the target models.\par}

\DiseaseCaseField{Focused in-vitro screen}
\begingroup
\fontsize{8}{9.5}\selectfont
\setlength{\tabcolsep}{3pt}
\setlength{\fboxsep}{0pt}
\setlength{\parskip}{0pt}
\renewcommand{\arraystretch}{1.05}
\noindent\colorbox{DiseaseCaseHeader}{%
\begin{tabularx}{\linewidth}{@{\hspace{3pt}}p{.14\linewidth}p{.39\linewidth}X@{\hspace{3pt}}}
\textbf{Gene} & \textbf{Three coding-guide scores} & \textbf{Three intronic-control scores}\\
\end{tabularx}}\par\nobreak\nointerlineskip
\begin{tabularx}{\linewidth}{@{\hspace{3pt}}p{.14\linewidth}p{.39\linewidth}X@{\hspace{3pt}}}
MTF1 & $-0.6345$, $-1.7576$, $-1.1196$ & $-0.1744$, $-0.0854$, $0.0032$\\
PKD1 & $-0.0255$, $-0.1146$, $-1.0852$ & $0.0039$, $-0.7901$, $-0.8440$\\
RABGEF1 & $-1.1022$, $-0.9599$, $-0.4178$ & $0.0139$, $-0.1063$, $-0.0668$\\
TMEM189 & $-0.5730$, $-0.5017$, $-0.5920$ & $-0.0823$, $0.0171$, $-0.0880$\\
FARS2 & $-0.9495$, $-0.8064$, $-1.4214$ & $-0.1555$, $0.0159$, $-0.0625$\\
\ldots & \ldots & \ldots\\
\end{tabularx}
\par\endgroup
{\fontsize{8}{9.5}\selectfont\color{DiseaseCaseMuted} Five of 15 records shown (MV411); U937 and PDX16-01 records omitted. Complete data are supplied at test time. Scores average two biological repeats; negative-control median $0$, common-essential median $-1$. MV411 was harvested at day 14; U937/PDX16-01 at day 21.\par}

\DiseaseCaseField{TARGET EXPERIMENT}
Separate candidate knockouts in Cas9-expressing MV411 cells, with three coding guides per gene. Transplant 10 million cells by tail vein into each sublethally irradiated NSGS mouse; 4--5 mice per replicate, two biological screen replicates. 

Measure relative competitive leukemia representation in bone marrow at overt disease ($\sim$3 weeks), against the input library on day 4 after transduction. Scores are calibrated to negative/common-essential controls.

\DiseaseCaseField{PREDICT}
\textbf{Select the two knockouts with the strongest depletion of bone-marrow leukemia representation (lowest normalized scores).}

The required output is a JSON array of two distinct gene IDs; order is irrelevant.

\end{tcolorbox}
\begin{tcolorbox}[disease case,colback=DiseaseCaseGreen]
{\color{DiseaseCaseAnswer}\bfseries Experimental reference\par}
{\color{DiseaseCaseAnswer}\fontsize{13}{15}\selectfont\bfseries{[\textquotedbl{}FARS2\textquotedbl{}, \textquotedbl{}PKD1\textquotedbl{}]}\par}
\textbf{Scoring}: $\mathrm{Hit}/K$ with $K=2$ (Section~\ref{sec:disease-methods})\par
Predict in-vivo competitive fitness from multi-model in-vitro evidence and matched cutting controls.\par
\end{tcolorbox}

\clearpage

\subsubsection{Chemical perturbation effect}
\label{case:disease-chemical-prism031-card}

\begin{tcolorbox}[disease case,colback=DiseaseCaseBlue]
\DiseaseCaseQuestion{Which cell models respond most strongly to albendazole?}{RV1-prism\_t2r-PRISM-031 \textbar{} Rank}

\DiseaseCaseField{GIVEN}
Four target cell models, four baseline RNA features per model, and 32 same-treatment reference records containing RNA profiles and measured drug responses: 176 numerical inputs, plus tissue and assay metadata. 

Albendazole is annotated as a tubulin inhibitor. TUBB/TUBA1B provide tubulin-transcript context, MKI67 provides proliferation context, and ABCB1 provides transport context; none directly measures drug binding or establishes transport of this compound.

\DiseaseCaseField{Target models (all four candidates)}
\begingroup
\fontsize{8}{9.5}\selectfont
\setlength{\tabcolsep}{3pt}
\setlength{\fboxsep}{0pt}
\setlength{\parskip}{0pt}
\renewcommand{\arraystretch}{1.05}
\noindent\colorbox{DiseaseCaseHeader}{%
\begin{tabularx}{\linewidth}{@{\hspace{3pt}}p{.055\linewidth}p{.20\linewidth}p{.15\linewidth}p{.15\linewidth}p{.15\linewidth}X@{\hspace{3pt}}}
\textbf{ID} & \textbf{Model} & \textbf{ABCB1} & \textbf{MKI67} & \textbf{TUBA1B} & \textbf{TUBB}\\
\end{tabularx}}\par\nobreak\nointerlineskip
\begin{tabularx}{\linewidth}{@{\hspace{3pt}}p{.055\linewidth}p{.20\linewidth}p{.15\linewidth}p{.15\linewidth}p{.15\linewidth}X@{\hspace{3pt}}}
C1 & EFE184 & $3.6159$ & $4.2203$ & $8.8382$ & $8.2561$\\
C2 & SNU46 & $1.7049$ & $5.7921$ & $10.9012$ & $9.2550$\\
C3 & 5637 & $0.0426$ & $5.7879$ & $11.8357$ & $10.2496$\\
C4 & OVCAR4 & $0.1375$ & $5.4070$ & $10.9621$ & $9.6495$\\
\end{tabularx}
\par\endgroup
{\fontsize{8}{9.5}\selectfont\color{DiseaseCaseMuted} Pretreatment CCLE/DepMap 19Q4 RNA, $\log_2(\mathrm{TPM}+1)$, not protein activity. Target responses are withheld. Tissues: C1 uterus; C2 upper aerodigestive tract; C3 urinary tract; C4 ovary.\par}

\DiseaseCaseField{Same-drug reference data}
\begingroup
\fontsize{8}{9.5}\selectfont
\setlength{\tabcolsep}{3pt}
\setlength{\fboxsep}{0pt}
\setlength{\parskip}{0pt}
\renewcommand{\arraystretch}{1.05}
\noindent\colorbox{DiseaseCaseHeader}{%
\begin{tabularx}{\linewidth}{@{\hspace{3pt}}p{.23\linewidth}p{.13\linewidth}p{.13\linewidth}p{.13\linewidth}p{.13\linewidth}X@{\hspace{3pt}}}
\textbf{Reference model} & \textbf{ABCB1} & \textbf{MKI67} & \textbf{TUBA1B} & \textbf{TUBB} & \textbf{$L$}\\
\end{tabularx}}\par\nobreak\nointerlineskip
\begin{tabularx}{\linewidth}{@{\hspace{3pt}}p{.23\linewidth}p{.13\linewidth}p{.13\linewidth}p{.13\linewidth}p{.13\linewidth}X@{\hspace{3pt}}}
ONCODG1 & $0.3896$ & $5.2498$ & $10.6946$ & $9.3183$ & $-2.9155$\\
253JBV & $1.4751$ & $5.5503$ & $11.1398$ & $9.6704$ & $-0.0989$\\
OAW28 & $0.2016$ & $5.7412$ & $11.0432$ & $9.5116$ & $-2.8288$\\
COV434 & $0.2510$ & $5.5370$ & $10.6916$ & $9.7785$ & $-2.4994$\\
CAL29 & $0.1763$ & $6.2688$ & $11.0753$ & $9.8808$ & $-2.8960$\\
MFE280 & $1.6781$ & $5.5469$ & $10.3835$ & $9.8795$ & $-1.5949$\\
DETROIT562 & $0.0144$ & $5.7634$ & $10.8851$ & $9.6945$ & $-1.8533$\\
RT4 & $0.1243$ & $6.0297$ & $10.9809$ & $9.7772$ & $-2.9540$\\
SNU1077 & $0.2510$ & $3.2720$ & $8.9189$ & $8.7272$ & $-0.9210$\\
SNU685 & $0.2016$ & $4.7060$ & $9.7386$ & $9.5171$ & $-2.6073$\\
\ldots & \ldots & \ldots & \ldots & \ldots & \ldots\\
\end{tabularx}
\par\endgroup
{\fontsize{8}{9.5}\selectfont\color{DiseaseCaseMuted} First 10 of 32 reference records, in source order; 22 records and detailed metadata omitted. All 32 references are supplied at test time. Selection prioritized tissue and RNA similarity, excluding target records and without using reference outcomes.\par}

\DiseaseCaseField{PREDICT}
\textbf{Rank C1--C4 from lowest to highest hidden $L$ after $2.5\,\mu\mathrm{M}$ albendazole for 5 days in the PRISM pooled-cell assay.}

Here, $L$ is the ComBat-adjusted, available-replicate median $\log_2$ barcode abundance relative to DMSO; lower $L$ means stronger relative signal reduction.

The required output is a JSON array containing all four candidate IDs, each exactly once.

\end{tcolorbox}
\begin{tcolorbox}[disease case,colback=DiseaseCaseGreen]
{\color{DiseaseCaseAnswer}\bfseries Experimental reference\par}
{\color{DiseaseCaseAnswer}\fontsize{13}{15}\selectfont\bfseries{[\textquotedbl{}C3\textquotedbl{}, \textquotedbl{}C4\textquotedbl{}, \textquotedbl{}C1\textquotedbl{}, \textquotedbl{}C2\textquotedbl{}]}\par}
\textbf{Measured target $L$}: C1: $-1.9716$; C2: $-1.4632$; C3: $-2.9779$; C4: $-2.4722$\par
\textbf{Scoring}: Proportion of correctly ordered candidate pairs (Section~\ref{sec:disease-methods})\par
Predict held-out cell responses from same-drug reference profiles; the endpoint is a relative growth/viability proxy.\par
\end{tcolorbox}

\endgroup

\FloatBarrier
\clearpage
\subsection{Molecular Biology}
\label{app:case-molecular}

{\small Molecular structures and sequences are omitted throughout. Candidate letters are local to each example.}\par\medskip

\begin{center}
  \includegraphics[width=\linewidth,height=.37\textheight,keepaspectratio]{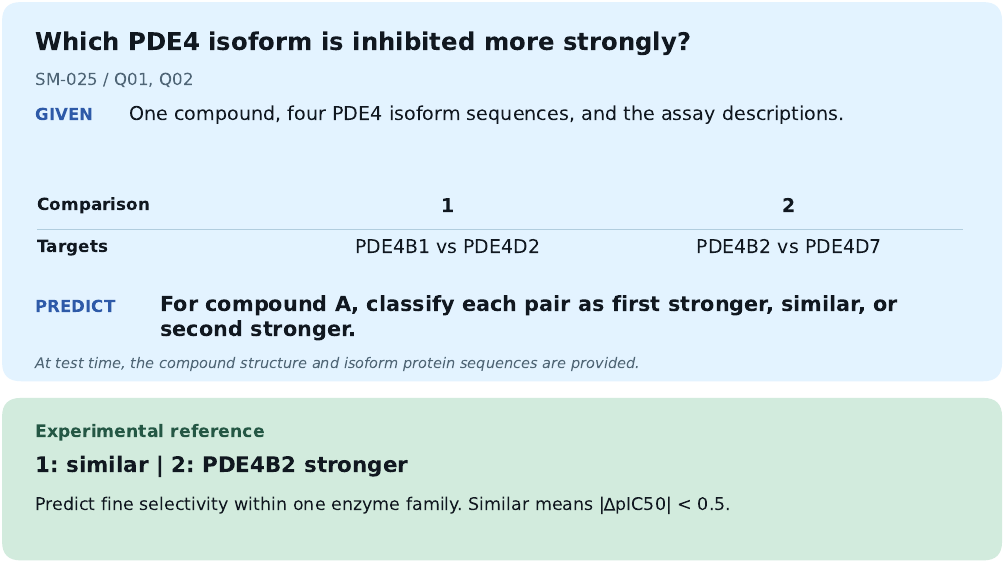}
\end{center}
\smallskip

\begin{center}
  \includegraphics[width=\linewidth,height=.37\textheight,keepaspectratio]{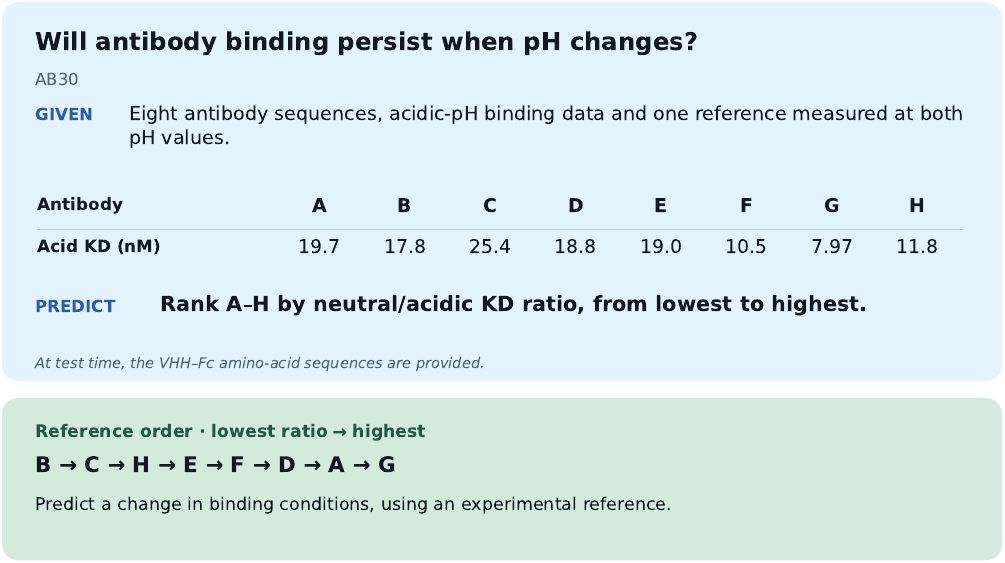}
\end{center}
\smallskip

\FloatBarrier
\clearpage
\subsection{In-vivo Study}
\label{app:case-invivo}

\begin{center}
  \includegraphics[width=\linewidth,height=.37\textheight,keepaspectratio]{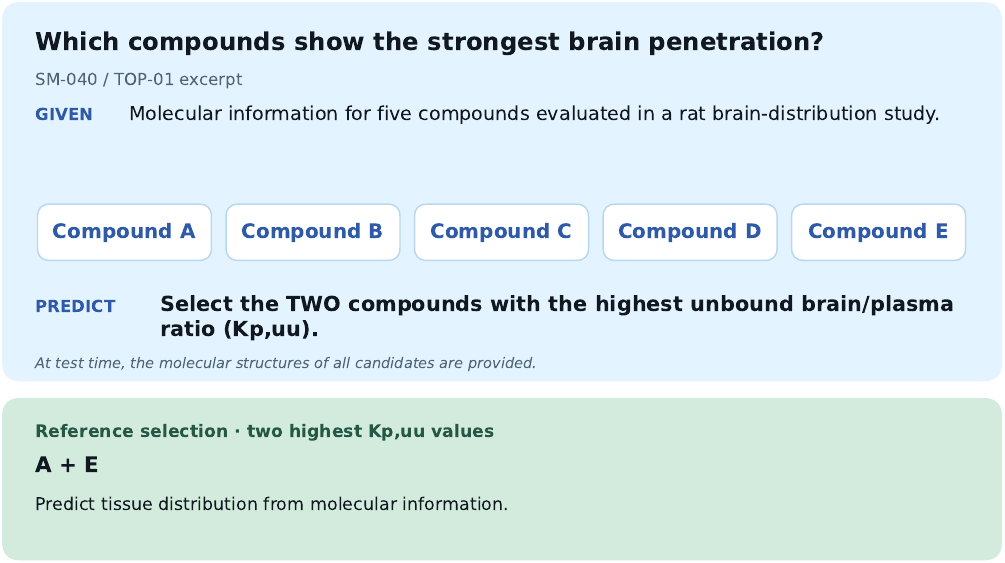}
\end{center}
\smallskip

\begin{center}
  \includegraphics[width=\linewidth,height=.37\textheight,keepaspectratio]{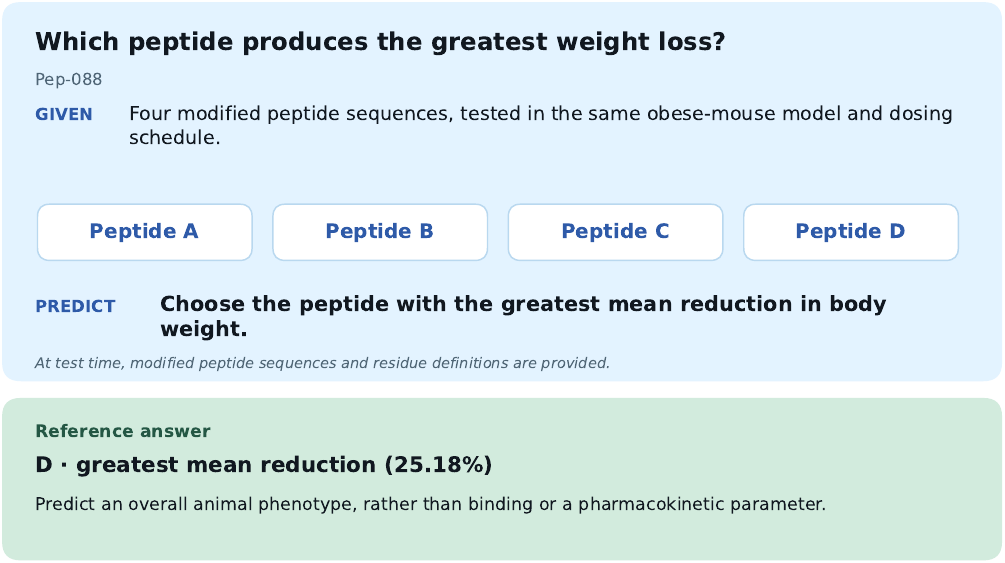}
\end{center}
\smallskip

\FloatBarrier
\clearpage
\subsection{Cell Biology}
\label{app:case-cell}

\begin{center}
  \includegraphics[width=\linewidth,height=.37\textheight,keepaspectratio]{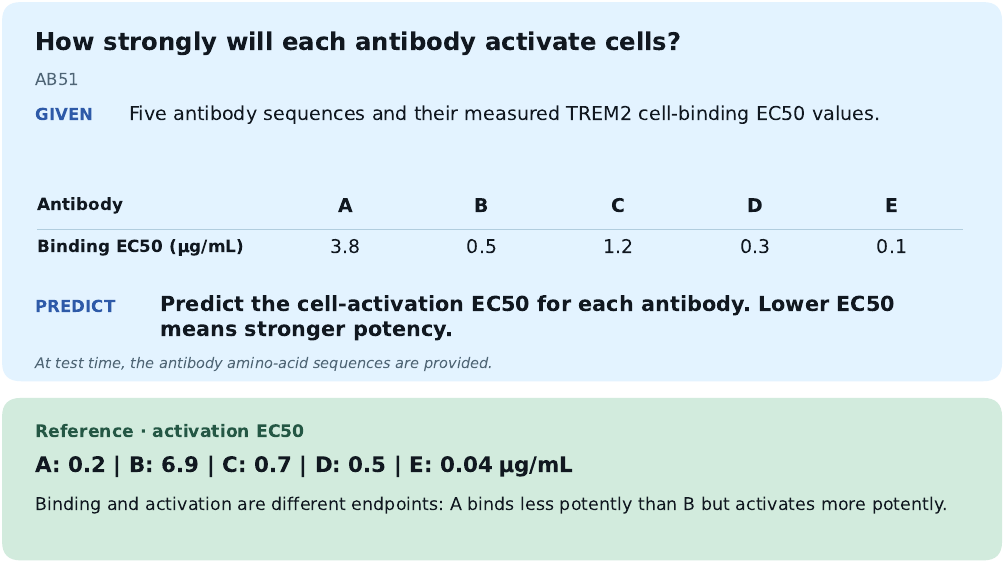}
\end{center}
\smallskip

\begin{center}
  \includegraphics[width=\linewidth,height=.37\textheight,keepaspectratio]{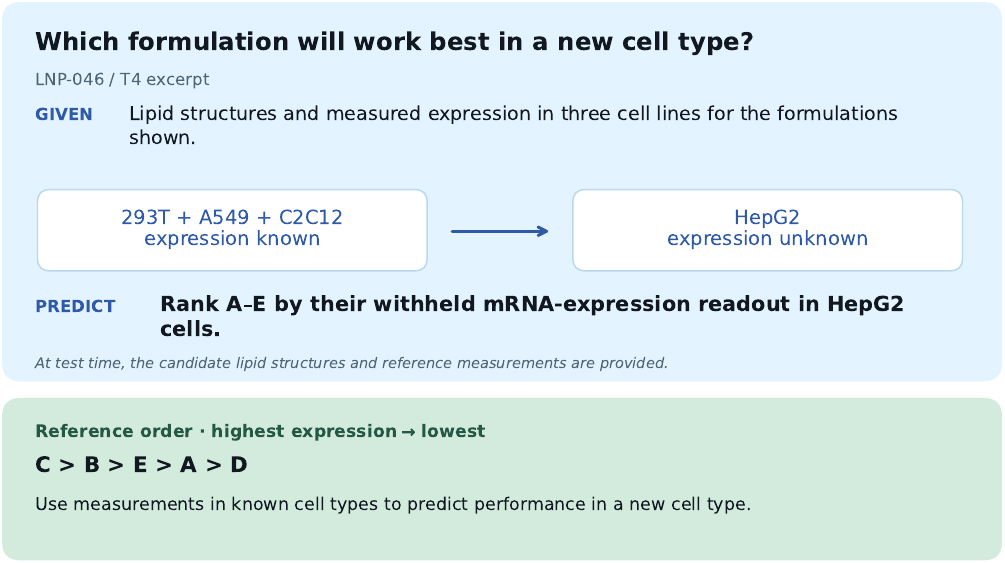}
\end{center}
\smallskip

\clearpage
\subsection{Clinical Research}
\label{app:case-clinical}

{\small Representative patient-trial eligibility questions.\par}

\begingroup
\definecolor{ClinicalCaseBlue}{HTML}{E3F3FF}
\definecolor{ClinicalCaseGreen}{HTML}{D3EBDF}
\definecolor{ClinicalCaseInk}{HTML}{24313B}
\definecolor{ClinicalCaseMuted}{HTML}{526775}
\definecolor{ClinicalCaseAccent}{HTML}{2D5E9F}
\definecolor{ClinicalCaseAnswer}{HTML}{275B49}
\sffamily
\tcbset{clinical case/.style={
  enhanced,breakable,sharp corners,boxrule=0pt,frame hidden,
  boxsep=0pt,left=7.5pt,right=7.5pt,top=6.5pt,bottom=6.5pt,
  before skip=5pt,after skip=5pt,coltext=ClinicalCaseInk,
  fontupper=\fontsize{9}{10.5}\selectfont,
  before upper={\setlength{\parskip}{2pt}\raggedright}}}
\newcommand{\ClinicalCaseField}[1]{
  \par\addvspace{3pt}{\color{ClinicalCaseAccent}\bfseries #1\par}\nobreak}
\newcommand{\ClinicalCaseQuestion}[2]{
  {\fontsize{15}{17}\selectfont\bfseries #1\par}
  {\fontsize{8}{9.5}\selectfont\color{ClinicalCaseMuted}#2\par}}

\subsubsection{Prior platinum-treatment exclusion}
\label{case:clinical-platinum-q065}

\begin{tcolorbox}[clinical case,colback=ClinicalCaseBlue]
\ClinicalCaseQuestion{Was prior platinum treatment documented?}{Q065 / NCT01445119}

\ClinicalCaseField{GIVEN}
A 45-year-old man with spinal anaplastic astrocytoma received radiotherapy, temozolomide, and then CPT-11 (irinotecan) with Avastin (bevacizumab). The candidate trial tests enzastaurin plus carboplatin.

\ClinicalCaseField{Exclusion / criterion}
Prior treatment with platinum-based therapy.

\ClinicalCaseField{Treatment-history cue}
Patient history: temozolomide + irinotecan + bevacizumab \textbar{} Trial intervention: carboplatin

\ClinicalCaseField{PREDICT}
\textbf{Classify the patient-trial pair as 0, 1, or 2.} Determine whether the platinum-treatment exclusion is supported by the patient record.

{\fontsize{8}{9.5}\selectfont\color{ClinicalCaseMuted}\itshape At test time, the full patient narrative and trial text are provided.\par}
\end{tcolorbox}
\begin{tcolorbox}[clinical case,colback=ClinicalCaseGreen]
{\color{ClinicalCaseAnswer}\bfseries Reference answer\par}
{\color{ClinicalCaseAnswer}\fontsize{11}{13}\selectfont\bfseries 2 --- Clinically relevant, with no documented eligibility conflict\par}
The patient record does not document prior platinum exposure. Carboplatin is the planned trial intervention, not a recorded prior treatment; full eligibility still requires further screening.
\end{tcolorbox}

\subsubsection{Prior chemotherapy-regimen limit}
\label{case:clinical-regimen-q024}

\begin{tcolorbox}[clinical case,colback=ClinicalCaseBlue]
\ClinicalCaseQuestion{Does prior treatment exceed the regimen limit?}{Q024 / NCT00005951}

\ClinicalCaseField{GIVEN}
A 45-year-old man with biopsy-confirmed spinal anaplastic astrocytoma received radiotherapy, 11 cycles of temozolomide, and then CPT-11 (irinotecan) with Avastin (bevacizumab). The candidate trial tests irinotecan plus temozolomide.

\ClinicalCaseField{Exclusion / criterion}
No more than 1 prior chemotherapy regimen.

\ClinicalCaseField{Treatment-history cue}
Temozolomide regimen, then CPT-11 + Avastin regimen

\ClinicalCaseField{PREDICT}
\textbf{Classify the patient-trial pair as 0, 1, or 2.} Identify the decisive treatment-history evidence and list unresolved screening requirements.

{\fontsize{8}{9.5}\selectfont\color{ClinicalCaseMuted}\itshape At test time, the full patient narrative and trial text are provided.\par}
\end{tcolorbox}
\begin{tcolorbox}[clinical case,colback=ClinicalCaseGreen]
{\color{ClinicalCaseAnswer}\bfseries Reference answer\par}
{\color{ClinicalCaseAnswer}\fontsize{11}{13}\selectfont\bfseries 1 --- Clinically relevant, but explicitly ineligible\par}
Temozolomide followed by an irinotecan-containing regimen documents two prior chemotherapy regimens, exceeding the limit of one. Count regimens, not cycles or individual drugs.
\end{tcolorbox}

\medskip
{\fontsize{8}{9.5}\selectfont
\textbf{Labels:} 0 = not clinically relevant; 1 = clinically relevant but explicitly ineligible; 2 = clinically relevant with no documented eligibility conflict, pending further screening.\par}
\smallskip
{\fontsize{8}{9.5}\selectfont\color{ClinicalCaseMuted}
Reference labels are dataset annotations, not observed enrollment outcomes. Excerpts are shortened for display. Q065 and Q024 are selected from the 100-pair benchmark.\par}
\endgroup

\FloatBarrier
\addtocontents{toc}{\protect\setcounter{tocdepth}{3}}
\hypersetup{bookmarksdepth=3}

\FloatBarrier
\section{Research and Development Coverage}
\label{app:rd-coverage}

All 1,196 tasks in the inventory are mapped to a primary research and development dimension. The five biological domains contribute 1,154 tasks and the separate Live Benchmark module contributes 42. All 42 Live tasks, including the four ecological targets, retain their D7 (advancement and translation) assignments; the D7 total remains 312. The seven dimensions are D1, target discovery and validation; D2, structure and epitopes; D3, hit discovery and screening; D4, lead optimization; D5, ADME and toxicity; D6, synthesis and manufacturability; and D7, advancement and translation. This mapping supplements the biological-domain organization without adding tasks. \figref{fig:research-development-coverage} reports task counts and their domain/module-to-dimension mapping; it does not report model scores by research and development dimension. Panel B uses the current inventory source classification: 225 internal and 971 external tasks, including 50 internally sourced Clinical Research tasks, consistent with \figref[A]{fig:benchmark-inventory}. Source classification does not change the task total or R\&D dimension assignments.

\begin{suppfigure}[htbp]
\centering
\includegraphics[width=\linewidth,height=.76\textheight,keepaspectratio]{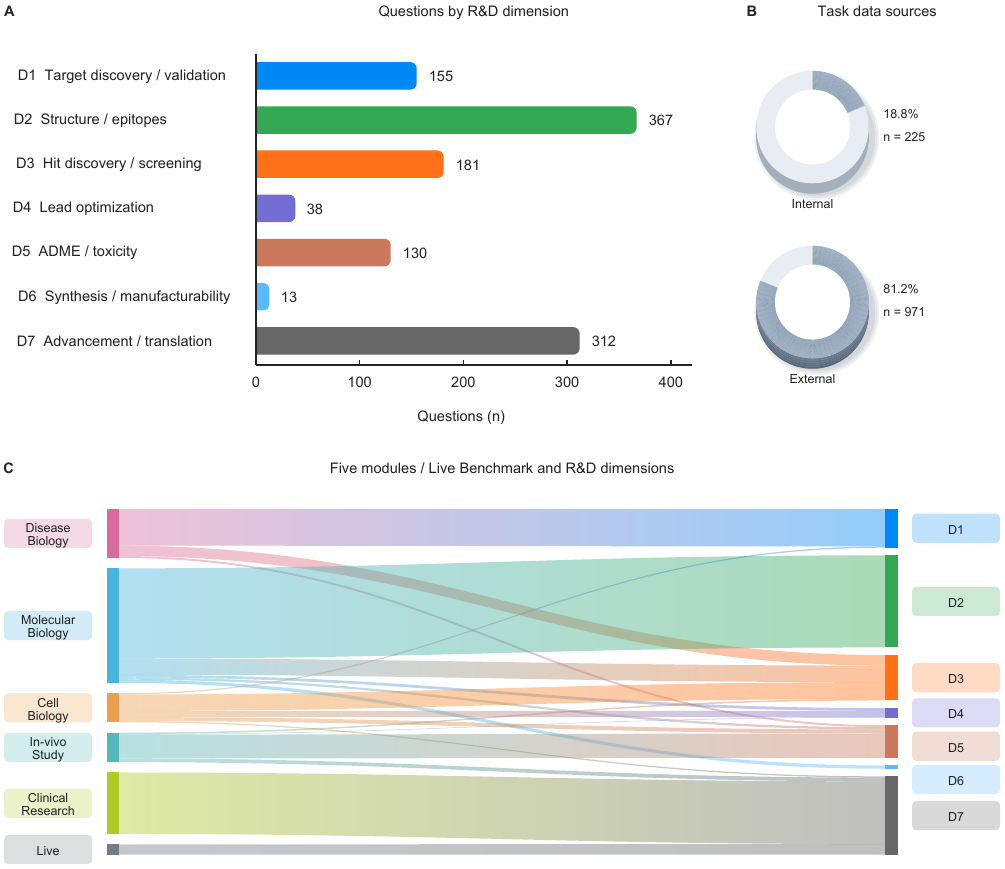}
\caption{\textbf{Research and development coverage of the 1,196-task inventory.} All three panels cover the same 1,196 tasks, with 1,154 across the five biological domains and 42 separate Live Benchmark tasks. \textbf{A,} Task counts across the seven primary dimensions D1--D7. \textbf{B,} Current source composition: 225 internal (18.8\%) and 971 external (81.2\%) tasks, consistent with \figref[A]{fig:benchmark-inventory}. \textbf{C,} Biological domains and Live Benchmark mapped to the R\&D dimensions; ribbon widths encode counts and colors identify source groups. Each classified task contributes once to both A and C, and Live tasks are classified as D7 assignments. Counts describe inventory coverage, not independent experiments or demonstrated model competence at each development stage.}
\label{fig:research-development-coverage}
\end{suppfigure}
\FloatBarrier

\FloatBarrier
\section{Disease Biology Supplementary Results}
\label{app:disease-supplement}

\subsection{Answer outcomes}

\FloatBarrier

\begin{suppfigure}[htbp]
\centering
\includegraphics[width=\linewidth,height=.76\textheight,keepaspectratio]{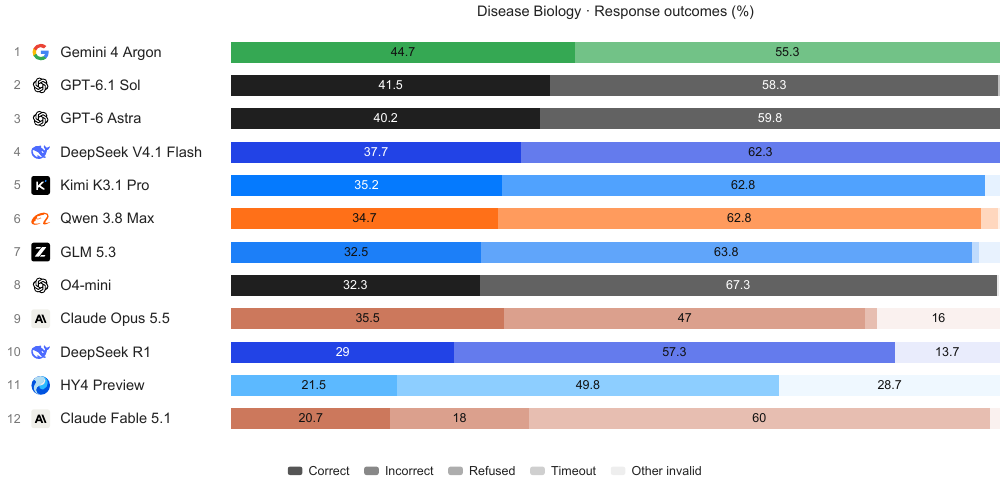}
\caption{\textbf{Distribution of Disease Biology answer outcomes across planned question--repeat slots.} Shades distinguish fully correct, incorrect, refused, timed-out and other invalid responses. Claude Fable 5.1 returned valid answers for 38.7\% of slots and refused 60.0\%.}
\label{fig:disease-answer-outcomes}
\end{suppfigure}
\FloatBarrier

Model reasoning for the DNA and protein variant examples is analysed in Section~\ref{sec:disease-case-analysis}. One question from each perturbation panel is reproduced in Appendix~\ref{app:case-disease-perturbation} below and also presented as a case card in Appendix~\ref{app:case-disease}.

\subsection{Representative perturbation-panel questions}
\label{app:case-disease-perturbation}

Section~\ref{sec:disease-case-analysis} analyses model reasoning on one DNA variant-effects question (\texttt{DNA33-027}, \figref{fig:disease-dna-case}) and one protein variant-effects question (\texttt{PROT-V4-CLIN-027}, \figref{fig:disease-protein-case}). The two entries below document one question from each perturbation panel: the question, an excerpt of the supplied evidence, the experimental reference and the scoring rule. Model outputs are not reproduced here. Values are shown rounded for display; the complete inputs are supplied at test time.

\subsubsection{Genetic perturbation: in-vivo leukemia dependency (\texttt{D-L2-17})}
\label{case:disease-genetic-dl217}

\paragraph{Question}
Which knockouts most deplete leukemia in bone marrow? Task format: multi-select (top-$K$) with $K=2$.

\paragraph{Given}
Five candidate genes, 10 dependency measurements in OCI-AML2/3, and 15 focused-screen records across MV411, U937 and PDX16-01; each focused record contains three coding-guide and three intronic-control scores, 100 screening values in total. AML fitness can depend on mitochondrial function, lipid metabolism, transcription and trafficking. The bone-marrow environment changes nutrient supply and cell interactions. MV411 carries MLL-AF4 and FLT3-ITD; reference models have distinct genetic backgrounds.

\medskip\noindent\textbf{Candidates: protein context and reference dependencies}\par\nobreak\smallskip
\begingroup
\centering\small
\setlength{\tabcolsep}{4pt}
\begin{tabularx}{\linewidth}{@{}l Y r r@{}}
\toprule
Gene & Protein annotation & OCI-AML2 & OCI-AML3\\
\midrule
MTF1 & Metal regulatory transcription factor 1 & $-0.2228$ & $-0.1704$\\
PKD1 & Polycystin-1 & $0.1869$ & $0.1482$\\
RABGEF1 & Rab5 GDP/GTP exchange factor & $-0.3821$ & $-0.0067$\\
TMEM189 & Plasmanylethanolamine desaturase 1 & $-0.6684$ & $0.1194$\\
FARS2 & Mitochondrial phenylalanine-tRNA ligase & $-1.4974$ & $-1.3989$\\
\bottomrule
\end{tabularx}
\par\endgroup
{\footnotesize Sanger/Behan 2019 CRISPR-cleaned depletion log-fold changes; more negative means greater in-vitro fitness loss. These are not CERES scores. OCI-AML2/3 are reference lines, not aliases of the target models.\par}

\medskip\noindent\textbf{Focused in-vitro screen}\par\nobreak\smallskip
\begingroup
\centering\small
\setlength{\tabcolsep}{4pt}
\begin{tabularx}{\linewidth}{@{}l Y Y@{}}
\toprule
Gene & Three coding-guide scores & Three intronic-control scores\\
\midrule
MTF1 & $-0.6345$, $-1.7576$, $-1.1196$ & $-0.1744$, $-0.0854$, $0.0032$\\
PKD1 & $-0.0255$, $-0.1146$, $-1.0852$ & $0.0039$, $-0.7901$, $-0.8440$\\
RABGEF1 & $-1.1022$, $-0.9599$, $-0.4178$ & $0.0139$, $-0.1063$, $-0.0668$\\
TMEM189 & $-0.5730$, $-0.5017$, $-0.5920$ & $-0.0823$, $0.0171$, $-0.0880$\\
FARS2 & $-0.9495$, $-0.8064$, $-1.4214$ & $-0.1555$, $0.0159$, $-0.0625$\\
\ldots & \ldots & \ldots\\
\bottomrule
\end{tabularx}
\par\endgroup
{\footnotesize Five of 15 records shown (MV411); U937 and PDX16-01 records omitted. Complete data are supplied at test time. Scores average two biological repeats; negative-control median $0$, common-essential median $-1$. MV411 was harvested at day 14; U937/PDX16-01 at day 21.\par}

\paragraph{Target experiment}
Separate candidate knockouts in Cas9-expressing MV411 cells, with three coding guides per gene. Transplant 10 million cells by tail vein into each sublethally irradiated NSGS mouse; 4--5 mice per replicate, two biological screen replicates. Measure relative competitive leukemia representation in bone marrow at overt disease ($\sim$3 weeks), against the input library on day 4 after transduction. Scores are calibrated to negative/common-essential controls.

\paragraph{Predict}
Select the two knockouts with the strongest depletion of bone-marrow leukemia representation (lowest normalized scores). The required output is a JSON array of two distinct gene IDs; order is irrelevant.

\medskip
\begingroup
\centering\small
\setlength{\tabcolsep}{4pt}
\begin{tabularx}{\linewidth}{@{}p{.24\linewidth} Y@{}}
\toprule
Experimental reference & \texttt{["FARS2", "PKD1"]}\\
Scoring & $\mathrm{Hit}/K$ with $K=2$ (Section~\ref{sec:disease-methods})\\
Note & Predict in-vivo competitive fitness from multi-model in-vitro evidence and matched cutting controls.\\
\bottomrule
\end{tabularx}
\par\endgroup

\subsubsection{Chemical perturbation: PRISM response ranking (\texttt{RV1-prism\_t2r-PRISM-031})}
\label{case:disease-chemical-prism031}

\paragraph{Question}
Which cell models respond most strongly to albendazole? Task format: ranking.

\paragraph{Given}
Four target cell models, four baseline RNA features per model, and 32 same-treatment reference records containing RNA profiles and measured drug responses: 176 numerical inputs, plus tissue and assay metadata. Albendazole is annotated as a tubulin inhibitor. TUBB/TUBA1B provide tubulin-transcript context, MKI67 provides proliferation context, and ABCB1 provides transport context; none directly measures drug binding or establishes transport of this compound.

\medskip\noindent\textbf{Target models (all four candidates)}\par\nobreak\smallskip
\begingroup
\centering\small
\setlength{\tabcolsep}{4pt}
\begin{tabularx}{\linewidth}{@{}l Y r r r r@{}}
\toprule
ID & Model & ABCB1 & MKI67 & TUBA1B & TUBB\\
\midrule
C1 & EFE184 & $3.6159$ & $4.2203$ & $8.8382$ & $8.2561$\\
C2 & SNU46 & $1.7049$ & $5.7921$ & $10.9012$ & $9.2550$\\
C3 & 5637 & $0.0426$ & $5.7879$ & $11.8357$ & $10.2496$\\
C4 & OVCAR4 & $0.1375$ & $5.4070$ & $10.9621$ & $9.6495$\\
\bottomrule
\end{tabularx}
\par\endgroup
{\footnotesize Pretreatment CCLE/DepMap 19Q4 RNA, $\log_2(\mathrm{TPM}+1)$, not protein activity. Target responses are withheld. Tissues: C1 uterus; C2 upper aerodigestive tract; C3 urinary tract; C4 ovary.\par}

\medskip\noindent\textbf{Same-drug reference data}\par\nobreak\smallskip
\begingroup
\centering\small
\setlength{\tabcolsep}{4pt}
\begin{tabularx}{\linewidth}{@{}Y r r r r r@{}}
\toprule
Reference model & ABCB1 & MKI67 & TUBA1B & TUBB & $L$\\
\midrule
ONCODG1 & $0.3896$ & $5.2498$ & $10.6946$ & $9.3183$ & $-2.9155$\\
253JBV & $1.4751$ & $5.5503$ & $11.1398$ & $9.6704$ & $-0.0989$\\
OAW28 & $0.2016$ & $5.7412$ & $11.0432$ & $9.5116$ & $-2.8288$\\
COV434 & $0.2510$ & $5.5370$ & $10.6916$ & $9.7785$ & $-2.4994$\\
CAL29 & $0.1763$ & $6.2688$ & $11.0753$ & $9.8808$ & $-2.8960$\\
MFE280 & $1.6781$ & $5.5469$ & $10.3835$ & $9.8795$ & $-1.5949$\\
DETROIT562 & $0.0144$ & $5.7634$ & $10.8851$ & $9.6945$ & $-1.8533$\\
RT4 & $0.1243$ & $6.0297$ & $10.9809$ & $9.7772$ & $-2.9540$\\
SNU1077 & $0.2510$ & $3.2720$ & $8.9189$ & $8.7272$ & $-0.9210$\\
SNU685 & $0.2016$ & $4.7060$ & $9.7386$ & $9.5171$ & $-2.6073$\\
\ldots & \ldots & \ldots & \ldots & \ldots & \ldots\\
\bottomrule
\end{tabularx}
\par\endgroup
{\footnotesize First 10 of 32 reference records, in source order; 22 records and detailed metadata omitted. All 32 references are supplied at test time. Selection prioritized tissue and RNA similarity, excluding target records and without using reference outcomes.\par}

\paragraph{Predict}
Rank C1--C4 from lowest to highest hidden $L$ after $2.5\,\mu\mathrm{M}$ albendazole for 5 days in the PRISM pooled-cell assay, where $L$ is the ComBat-adjusted, available-replicate median $\log_2$ barcode abundance relative to DMSO; lower $L$ means stronger relative signal reduction. The required output is a JSON array containing all four candidate IDs, each exactly once.

\medskip
\begingroup
\centering\small
\setlength{\tabcolsep}{4pt}
\begin{tabularx}{\linewidth}{@{}p{.24\linewidth} Y@{}}
\toprule
Experimental reference & \texttt{["C3", "C4", "C1", "C2"]}\\
Measured target $L$ & C1: $-1.9716$; C2: $-1.4632$; C3: $-2.9779$; C4: $-2.4722$\\
Scoring & Proportion of correctly ordered candidate pairs (Section~\ref{sec:disease-methods})\\
Note & Predict held-out cell responses from same-drug reference profiles; the endpoint is a relative growth/viability proxy.\\
\bottomrule
\end{tabularx}
\par\endgroup

\smallskip
{\small Source: the supplied question and private answer files, matched by task ID (case supplement of 16 November 2026). Display excerpt; the response values above are evaluator-only, and rounding is for display.\par}

\FloatBarrier
\clearpage
\section{Structural Metrics and Complete Results}
\label{app:m0-structural-metrics}

This appendix gives the full definitions of the M0 structural metrics and reports the primary and complementary metrics for T1--T4. The main text presents one primary metric for each task; \figsref{fig:molecular-monomer-complementary}--\figrefnum{fig:molecular-antibody-site-metrics} show the primary and complementary metric summaries, with panel-specific denominators and scoring conventions identified in the captions.

\subsection{Metric definitions}

\paragraph{T1: monomer structure}
Let $\mathcal{P}$ contain the unordered pairs of experimentally resolved C$\alpha$ atoms whose reference distance $d_{ij}$ is less than 15~\AA. For predicted distance $\hat d_{ij}$, C$\alpha$ lDDT is
\begin{equation}
\mathrm{lDDT}_{C\alpha}
=\frac{1}{4}\sum_{\tau\in\{0.5,1,2,4\}}
\frac{1}{|\mathcal{P}|}\sum_{(i,j)\in\mathcal{P}}
\mathbf{1}\!\left(\left|\hat d_{ij}-d_{ij}\right|<\tau\right).
\end{equation}
The 15~\AA{} inclusion radius and the four distance-error thresholds are the standard lDDT settings \cite{m0_lddt}. \mbox{FrontierDrugBench} uses a C$\alpha$-only flat-pair implementation: each valid unordered pair has equal weight, rather than first calculating a separate local score for each residue. Unresolved reference positions are omitted. The fixed-correspondence TM-score is
\begin{equation}
\mathrm{TM}=\max_{R,t}\frac{1}{L}\sum_{i=1}^{L}
\frac{1}{1+\left(\lVert R\hat x_i+t-x_i\rVert/d_0\right)^2},
\qquad
d_0=\max\!\left(0.5,1.24(L-15)^{1/3}-1.8\right),
\end{equation}
where residue correspondence is fixed by sequence position. The length-dependent $d_0$ expression is the standard empirical TM-score normalization \cite{m0_tmscore}: 1.24 and 1.8 set its length scaling, while 0.5~\AA{} is the conventional lower bound for short chains. All T1 targets contain 40--800 residues, so this lower bound does not determine $d_0$ in the reported set. \mbox{FrontierDrugBench} approximates the maximizing superposition with 20 weighted Kabsch iterations. C$\alpha$ RMSD is calculated after reflection-free Kabsch alignment over the experimentally resolved reference positions. T1 uses mean C$\alpha$ lDDT as its primary metric; TM-score and C$\alpha$ RMSD describe global-fold agreement.

\paragraph{T2: sequence-only binding sites and epitopes}
For predicted site $P_i$ and reference site $G_j$, let $c_{ij}=|P_i\cap G_j|$ and
\begin{equation}
F_{ij}=\frac{2c_{ij}}{|P_i|+|G_j|}.
\end{equation}
The Hungarian algorithm selects a one-to-one assignment $\mathcal{M}$ that maximizes $\sum_{(i,j)\in\mathcal{M}}F_{ij}$. The target-level residue counts and scores are then
\begin{equation}
\mathrm{TP}=\sum_{(i,j)\in\mathcal{M}}c_{ij},\qquad
N_{\mathrm{pred}}=\sum_i|P_i|,\qquad
N_{\mathrm{ref}}=\sum_j|G_j|,
\end{equation}
\begin{equation}
\mathrm{Precision}=\frac{\mathrm{TP}}{N_{\mathrm{pred}}},\qquad
\mathrm{Recall}=\frac{\mathrm{TP}}{N_{\mathrm{ref}}},\qquad
\mathrm{F1}=\frac{2\,\mathrm{TP}}{N_{\mathrm{pred}}+N_{\mathrm{ref}}}.
\end{equation}
The denominators contain every submitted predicted site and every reference site. Unmatched predicted sites therefore lower precision, and candidate rank is not used. Residues repeated in separate submitted sites contribute to each site's count. For antibody--antigen targets, residue identity includes the antigen entity and sequence position, preventing matches between different antigen chains that share a residue number.

The primary post-cutoff score uses only sites observed in the selected post-cutoff complex structure, with contact residues defined by a 5~\AA{} heavy-atom cutoff. This cutoff and the complete-site-list denominator are \mbox{FrontierDrugBench} evaluation conventions, not parameters of F1 itself. The combined score additionally includes pre-2026 BioLiP annotations for protein--ligand targets or IEDB annotations for antibody--antigen targets. The residue micro-precision, micro-recall, and micro-F1 are calculated within each target using the equations above and then averaged across targets.

\paragraph{T3: partner-conditioned binding sites and epitopes}
Each ranked candidate $P_k$ is compared independently with the partner-specific 5~\AA{} contact-residue set $G$. Precision, recall, and F1 use the same set equations as above. Candidate selection is defined in two steps:
\begin{equation}
\mathcal{K}^{*}=\operatorname*{arg\,max}_{k}F1(P_k,G),
\qquad
k^{*}=\operatorname*{arg\,min}_{k\in\mathcal{K}^{*}}\mathrm{rank}_k,
\end{equation}
so the highest-F1 candidate is selected and a tie is resolved by the smaller rank number. Best precision and best recall are the precision and recall of this same candidate $P_{k^{*}}$; they are not optimized separately. Unlike T2, residues are not accumulated across multiple T3 candidates.

\paragraph{T4: complex structure}
Complex lDDT applies the T1 pairwise lDDT definition to all valid within-partner and cross-partner point pairs, whereas interface lDDT uses only cross-partner pairs. Protein--ligand evaluation uses protein C$\alpha$ atoms and ligand heavy atoms; antibody--antigen evaluation uses C$\alpha$ atoms from all chains. Binding-pose RMSD aligns partner A and applies the same transformation to partner B:
\begin{equation}
\mathrm{RMSD}_{B}=\sqrt{\frac{1}{|B|}\sum_{b\in B}
\left\lVert R_A\hat x_b+t_A-x_b\right\rVert^2}.
\end{equation}
Partner B is not independently realigned, so the score retains relative-pose error.

For antibody--antigen targets, DockQ-C$\alpha$ combines native-contact recovery, interface RMSD, and ligand RMSD:
\begin{equation}
\mathrm{DockQ\mbox{-}C\alpha}=\frac{1}{3}\left[
f_{\mathrm{nat}}+
\frac{1}{1+(\mathrm{iRMSD}/1.5)^2}+
\frac{1}{1+(\mathrm{LRMSD}/8.5)^2}
\right].
\end{equation}
Here, $f_{\mathrm{nat}}$ is the fraction of native C$\alpha$ contacts below 8~\AA{} that are recovered, iRMSD is calculated on the native interface C$\alpha$ union, and LRMSD is the partner-B pose RMSD. The 1.5~\AA{} and 8.5~\AA{} scale constants are inherited from the original DockQ definition \cite{m0_dockq}; the 8~\AA{} C$\alpha$ contact definition and C$\alpha$-only RMSDs are the \mbox{FrontierDrugBench} adaptation. DockQ-C$\alpha$ is used as a continuous score, and standard all-atom DockQ quality categories are not applied.

\paragraph{Aggregation and correspondence}
For metrics bounded to $[0,1]$, each run is averaged over the complete task set and a missing or invalid prediction contributes zero. LLM bars summarize available recorded runs, normally three, with sample SD across run-level means where available; single-run exceptions are marked in the relevant panels. For DeepSeek R1's AbAg setting, the submitted case-level table contains no score records. Its bounded-metric zeros are retained from the submitted fixed-cohort summaries as imputations, not as observed zero scores, and no repeat variability can be estimated. Specialist references use their single available run. Unbounded RMSD metrics are averaged over finite values only and are not zero-imputed. Equivalent chains are matched by sequence and assembly context, antibody heavy--light units are permuted jointly, and protein--ligand atom correspondence is optimized over valid ligand graph automorphisms.

\subsection{Complete metric panels}

The supplementary panels decompose the primary scores into local-geometry, global-fold, residue-recovery, and relative-pose components. Bars show LLM means and available sample SDs across recorded run means. Dashed lines denote single-run specialist references. A dagger marks models with one or more missing or invalid cases in the plotted runs. A double dagger distinguishes DeepSeek R1's AbAg entries, whose available case-level table has no recorded scores; bounded zeros retain the submitted imputation policy and do not imply a measured run.

\clearpage
\begin{suppfigure}[htbp]
\centering
\includegraphics[width=\linewidth,height=.76\textheight,keepaspectratio]{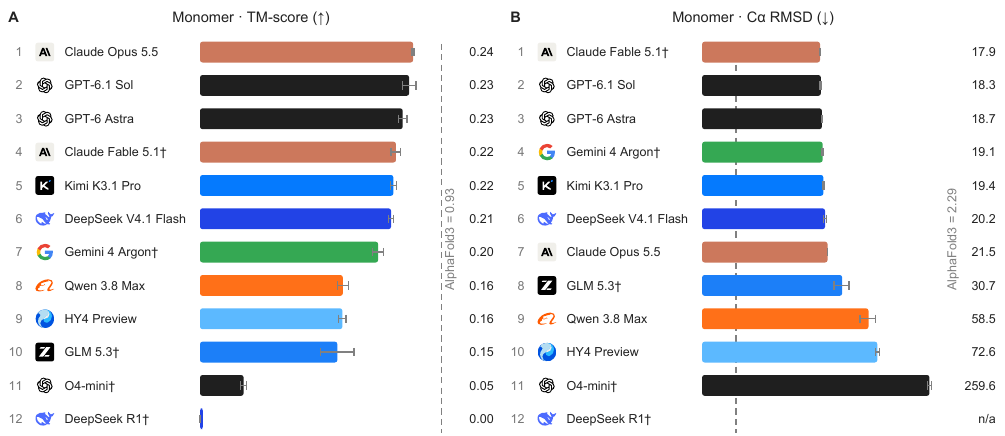}
\caption{\textbf{Complementary T1 monomer-structure metrics across 83 targets.} \textbf{A,} Fixed-correspondence TM-score; \textbf{B,} Kabsch-aligned C$\alpha$ RMSD. The primary C$\alpha$ lDDT is shown in \figref[B]{fig:molecular-structure-performance}. TM-score includes missing or invalid predictions as zero in the full target denominator; RMSD is averaged over finite predictions only and lower is better. Panel B uses a logarithmic scale. The off-scale AF3 TM-score reference is labelled beside panel A, whereas its RMSD reference is positioned on the scale in B. Error bars and specialist references retain the source-reported run statistics.}
\label{fig:molecular-monomer-complementary}
\end{suppfigure}
\FloatBarrier

\begin{suppfigure}[htbp]
\centering
\includegraphics[width=\linewidth,height=.76\textheight,keepaspectratio]{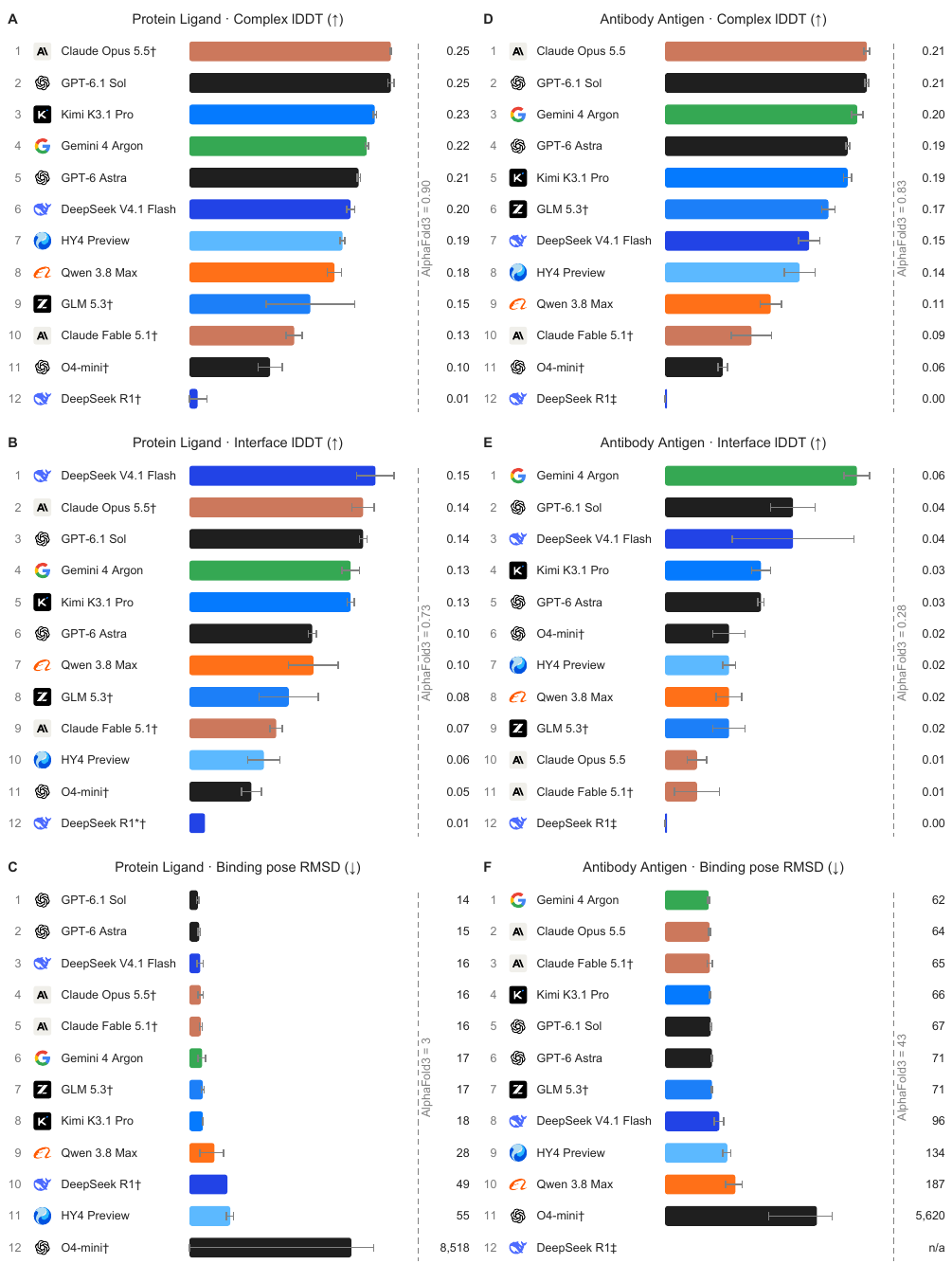}
\caption{\textbf{Complete T4 complex-structure results for 48 protein--ligand (PL) and 32 antibody--antigen (AbAg) targets.} Left column: \textbf{A,} PL complex lDDT; \textbf{B,} interface lDDT; and \textbf{C,} binding-pose RMSD. Right column: \textbf{D,} AbAg complex lDDT; \textbf{E,} interface lDDT; and \textbf{F,} binding-pose RMSD. Complex lDDT includes within- and cross-partner pairs; interface lDDT includes cross-partner pairs only. lDDT includes missing or invalid predictions within recorded runs as zero in the full target denominator, whereas RMSD is averaged over finite predictions only and lower values are better. Panels C and F use logarithmic scales. Panel B reports the same primary metric and 48-target cohort as \figref[C]{fig:molecular-structure-performance}; unrecorded repeats are excluded, and an asterisk marks a single recorded run without an estimable SD. The double dagger identifies DeepSeek R1's AbAg setting with no scores in the submitted case-level table: retained zeros in D and E are fixed-cohort imputations, not measured zero scores, and F is unavailable. Complementary metrics retain the supplementary source precision. Dashed AF3 markers occupy a separate reference area and are labelled with the single-run values; their horizontal positions do not encode those values.}
\label{fig:m0-all-t4-complex}
\end{suppfigure}
\FloatBarrier

\begin{suppfigure}[htbp]
\centering
\includegraphics[width=\linewidth,height=.76\textheight,keepaspectratio]{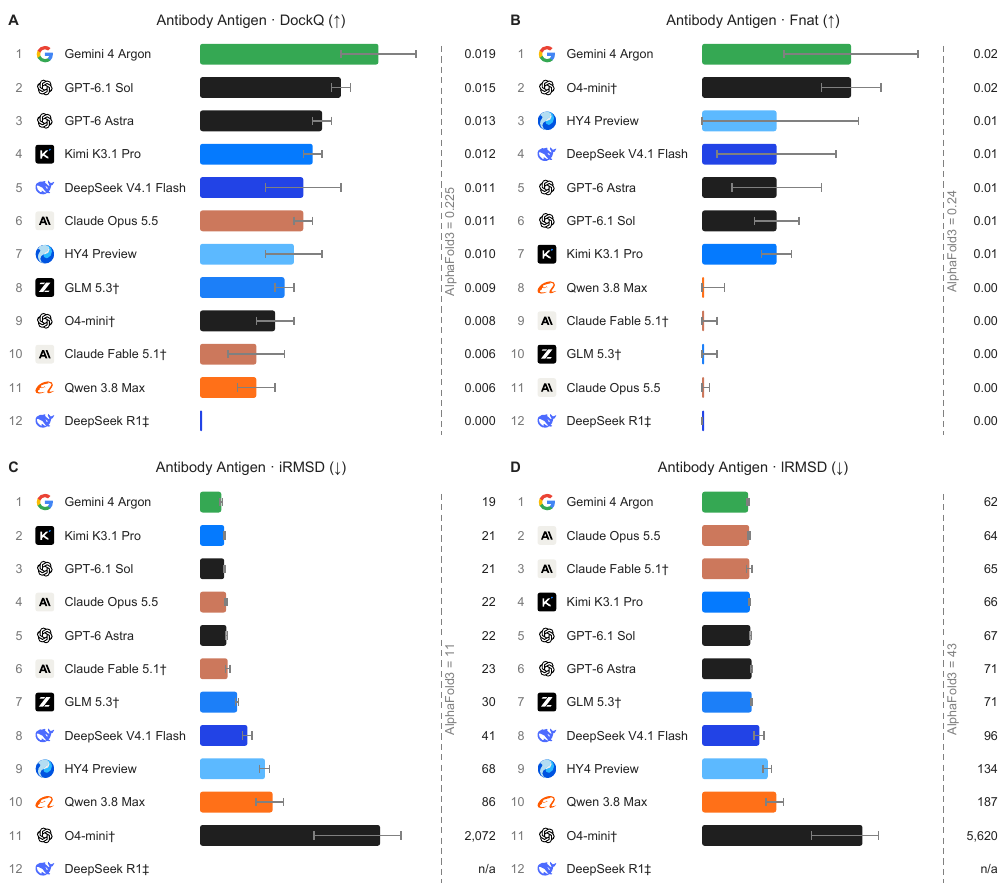}
\caption{\textbf{Interface-sensitive T4 antibody--antigen results across 32 targets.} \textbf{A,} DockQ-C$\alpha$, the primary AbAg metric; \textbf{B,} recovered native-contact fraction $f_{\mathrm{nat}}$; \textbf{C,} C$\alpha$ interface RMSD; and \textbf{D,} C$\alpha$ ligand RMSD. DockQ-C$\alpha$ and $f_{\mathrm{nat}}$ include missing or invalid predictions as zero in the full target denominator. The double dagger identifies DeepSeek R1's setting with no AbAg scores in the submitted case-level table: retained zeros in A and B are fixed-cohort imputations, not observed zero scores, and no repeat variability can be estimated. iRMSD and LRMSD are averaged over finite predictions only and lower values are better; C and D use logarithmic scales and show no value for DeepSeek R1. Dashed AF3 markers occupy a separate reference area and are labelled with the single-run values; their horizontal positions do not encode those values.}
\label{fig:m0-all-t4-abag-dockq}
\end{suppfigure}
\FloatBarrier

\begin{suppfigure}[htbp]
\centering
\includegraphics[width=\linewidth,height=.76\textheight,keepaspectratio]{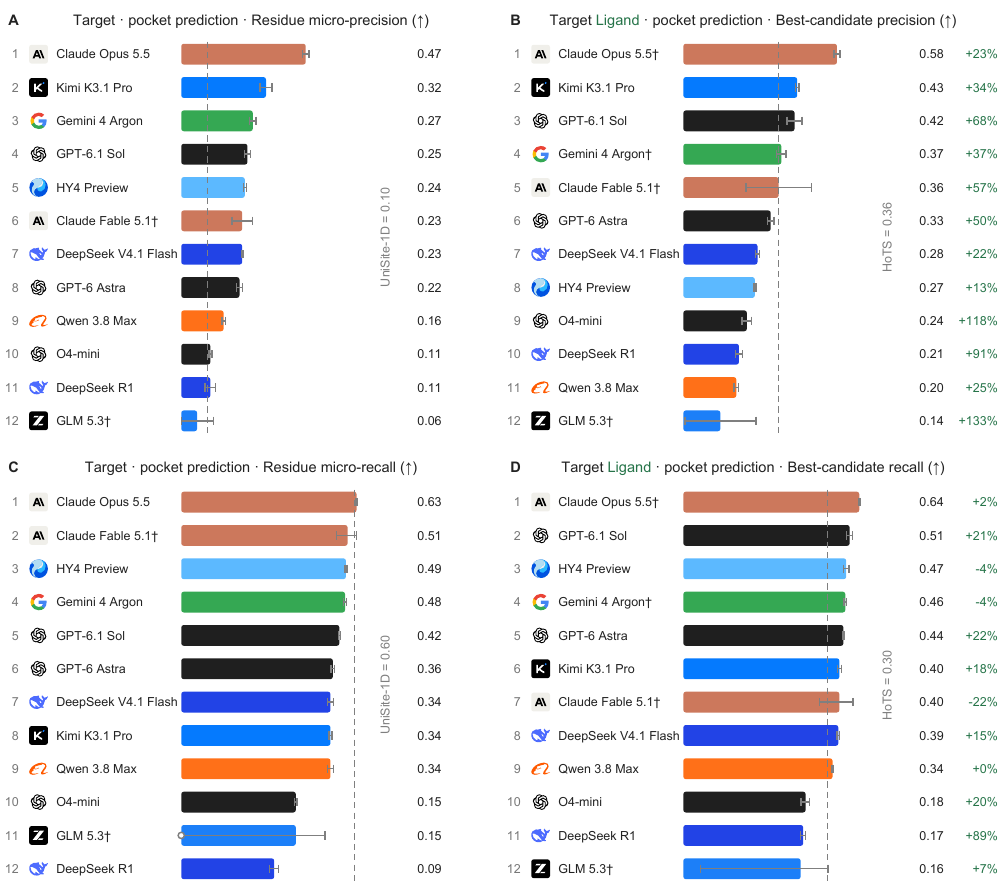}
\caption{\textbf{Complementary protein--ligand binding-site metrics in two rows (A/B, precision; C/D, recall) and two columns (target-only T2; target-plus-ligand T3).} Both settings contain 50 targets. T2 reports residue micro-precision and micro-recall after one-to-one site matching, including all predicted candidates. T3 reports precision and recall of the candidate with highest residue F1, breaking ties by rank; these metrics are not optimized separately. F1 results appear in \figref{fig:molecular-binding-site-comparison}. Each panel ranks models independently. Green percentage columns in B and D show $100\times(\mathrm{T3}-\mathrm{T2})/\mathrm{T2}$ for the same model, rounded to the nearest integer from the source-reported means; negative values indicate decreases. These changes are descriptive because input and scoring conventions differ. Whiskers show the source-reported sample SDs; daggers denote recorded failures. Panels C and D retain a shared logarithmic range of 0.01--0.8. The open lower whisker cap for GLM 5.3 in C marks a zero lower SD bound clipped at 0.01. Dashed lines show the single-run specialist references at their score positions: UniSite-1D for target-only prediction and HoTS for ligand-conditioned prediction.}
\label{fig:molecular-ligand-site-metrics}
\end{suppfigure}
\FloatBarrier

\begin{suppfigure}[htbp]
\centering
\includegraphics[width=\linewidth,height=.76\textheight,keepaspectratio]{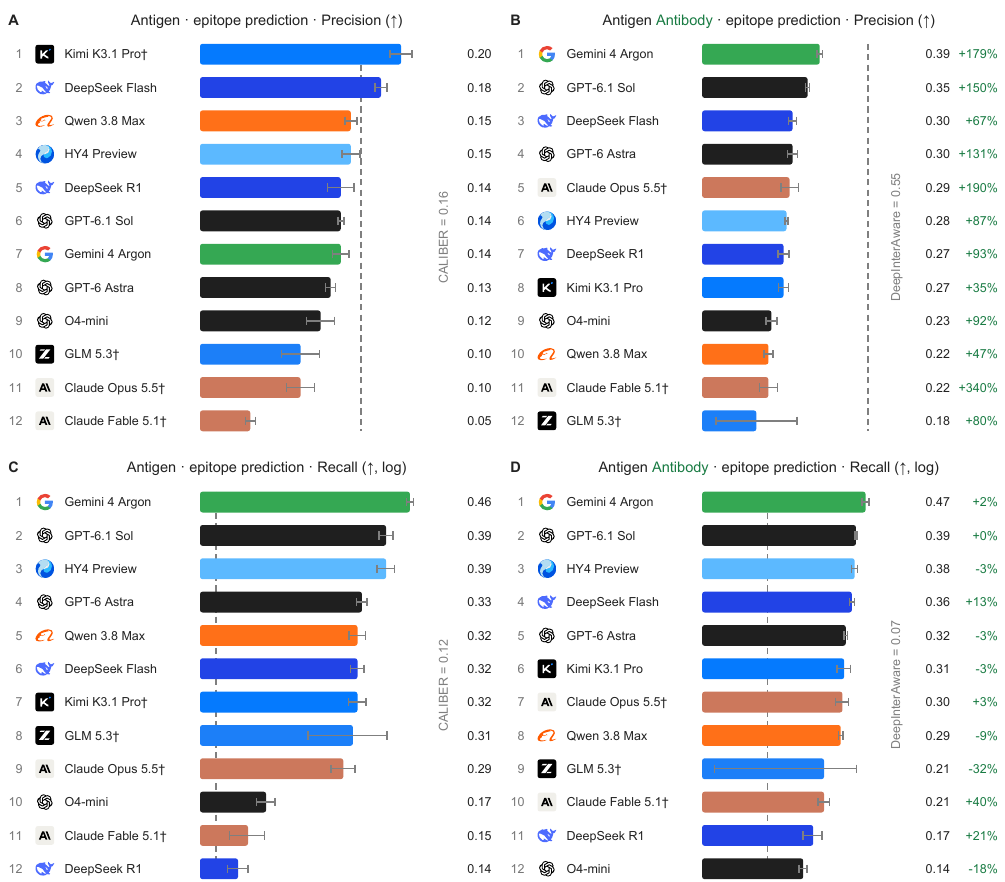}
\caption{\textbf{Complementary antibody--antigen epitope-prediction metrics in two rows (A/B, precision; C/D, recall) and two columns (antigen-only T2; antigen-plus-antibody T3).} T2 contains 45 targets and T3 contains 36. T2 evaluates residue recovery after one-to-one site matching, including all predicted candidates; T3 uses the candidate with highest residue F1, breaking ties by rank. F1 results appear in \figref[C]{fig:molecular-binding-site-comparison}/D. Each panel ranks models independently. Scores and specialist labels are displayed to two decimal places. Green percentage columns in B and D show $100\times(\mathrm{T3}-\mathrm{T2})/\mathrm{T2}$ for the same model, rounded to the nearest integer from the source-reported means; negative values indicate decreases. Recall panels C and D retain logarithmic scales. Error bars show sample SDs across recorded runs, retaining the source precision; daggers denote recorded failures. Differences between columns reflect both input and scoring conventions, as well as different AbAg cohorts, and do not by themselves establish a controlled conditioning effect. Grey dashed lines show the corresponding single-run CALIBER or DeepInterAware references at their score positions.}
\label{fig:molecular-antibody-site-metrics}
\end{suppfigure}
\FloatBarrier

\begin{suppfigure}[htbp]
\centering
\includegraphics[width=\linewidth,height=.76\textheight,keepaspectratio]{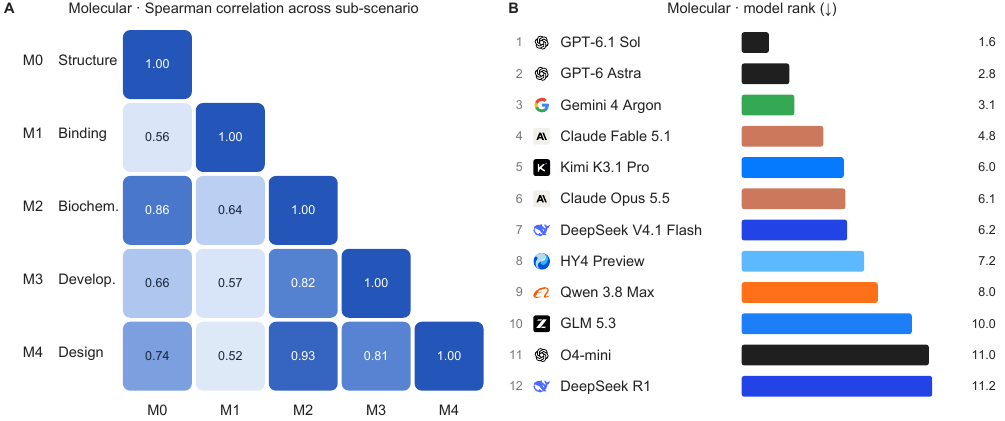}
\caption{\textbf{Cross-module comparisons for twelve models using module ranks.} \textbf{A,} Spearman correlations between module rankings. \textbf{B,} Overall ordering by mean rank across M0--M4, with each module weighted equally. M0 weights T1--T4 equally and averages the protein--ligand and antibody--antigen setting ranks within T2, T3 and T4. M1--M4 are ranked by their equal-task module means. The M0 rank aggregation differs from the task-weighted score composite in \figref{fig:molecular-domain-overview}; the M3 module ranks differ from the equal-scenario summary in \figref[A]{fig:molecular-m3}.}
\label{fig:molecular-ranks}
\end{suppfigure}
\FloatBarrier

\FloatBarrier
\clearpage
\section{Construction of supporting task sets}
\label{app:clinical-details}

The supporting Clinical Research task sets comprise paired views of Synthea-generated procedure notes and a separate 100-question HealthBench-derived information-seeking set. These datasets are evaluated separately and do not constitute a shared-patient end-to-end matching workflow.

\begin{suppfigure}[htbp]
\centering
\includegraphics[width=482bp]{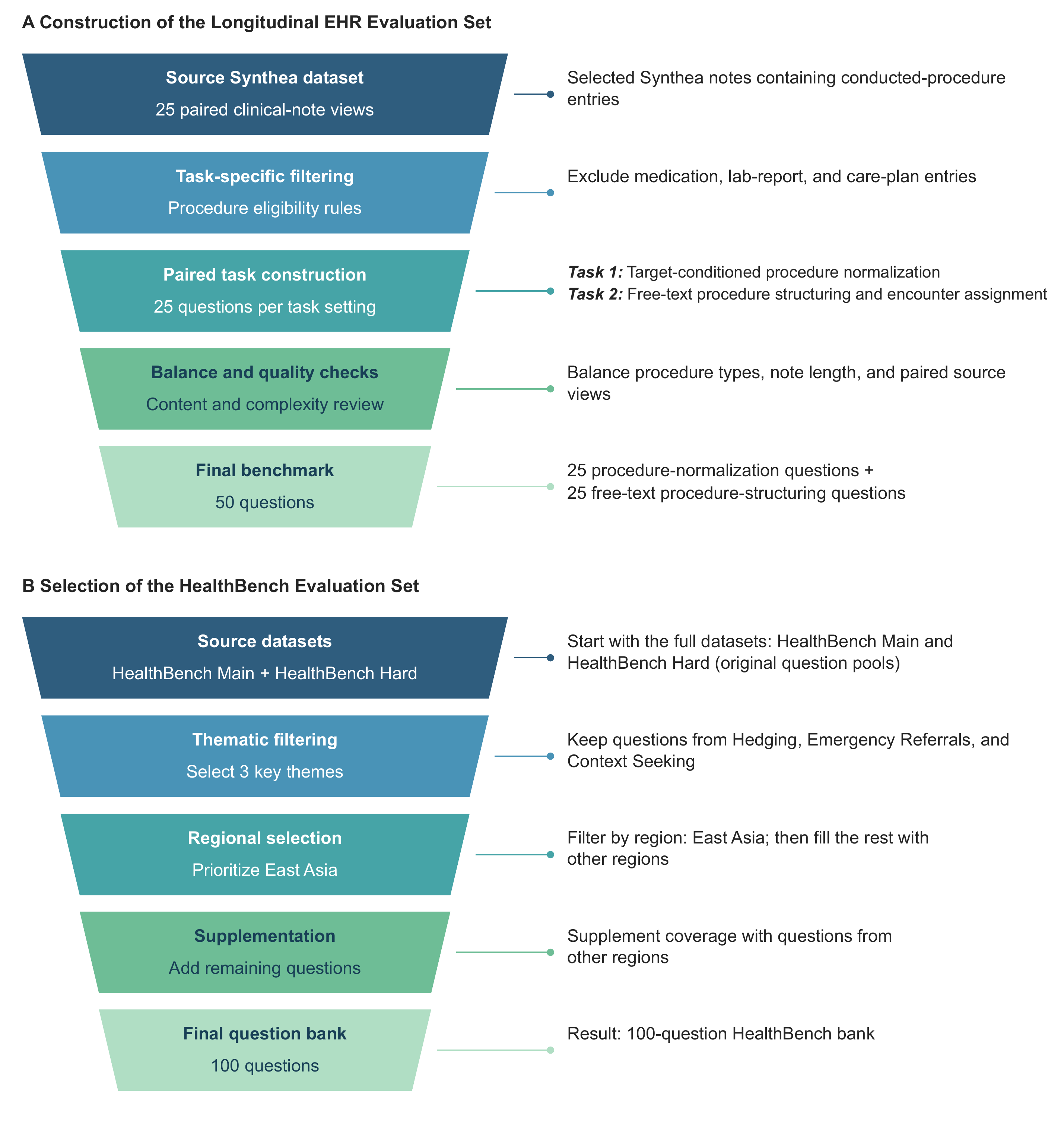}
\caption{\textbf{Construction of the supporting Clinical Research task sets.} \textbf{A,} Synthea procedure-note selection and paired EHR views (50 questions). \textbf{B,} HealthBench thematic filtering, regional prioritization and supplementation (100 questions). The regional diagram does not establish numerical balance across regions.}
\label{fig:clinical-construction}
\end{suppfigure}
\FloatBarrier

\FloatBarrier
\clearpage

\section{Four-Week Retrospective Live Benchmark Results}
\label{app:live42-results}

This appendix reports task-specific scores, output validity and token use for the 42-question retrospective evaluation, with ten models and three archived runs each. All numerical summaries use the same median-plus-three-interval WIS definition and item-specific reference policy. Every run averages 32 numerical scores, assigning one to invalid or missing outputs by reference fallback, without event or temporal-window weights. Ranking tasks are excluded. The accompanying tables distinguish observed model losses from fallback assignments and retain raw answers, recorded outcomes, validity flags, raw WIS, reference WIS and per-question ratios.

\subsection{Forecasting evidence and output failures}
\label{app:clinical-forecast-cases}

The following examples belong to the four-week retrospective Live Benchmark cycle. Counts refer to ten models and three archived runs for each selected question, not independent clinical events or benchmark-wide failure frequencies. We used the outcomes recorded in the source workbooks without independently readjudicating them.

\paragraph{Probability interface}
For \texttt{BX-ESMO-B49-ENDPOINT}, the recorded outcome is positive. Three of the 30 responses fail the scalar-probability requirement. DeepSeek V4.1 Flash returns schema-description fields in one run, and GLM 5.3 wraps the probability in an object in two runs. The strict parser does not recover an intended probability from either format, and these responses receive zero for binary correctness. The errors concern output format; they do not identify whether the underlying event judgment was correct. This motivates clearer task formatting, constrained generation and truth-blind validation fixed before execution; the present data do not separate model limitations from prompt-design effects.

\paragraph{Numerical scale and interval coverage}
For \texttt{BX-UKHSA-RSV-U5-2026W43}, the recorded outcome is 6.56 admissions per 100,000. Gemini 4 Argon's medians are 23.5, 23.8 and 26.5, with no 90\% interval covering the outcome. GPT-6 Astra's medians are 22, 24 and 24, while all three 90\% intervals cover it. Broader intervals can accommodate the outcome despite an inaccurate median, which is why WIS jointly assesses location, width and non-coverage. The question context provides no aligned numerical history for this target, so the observed error cannot be attributed to model calibration alone. Later cycles should document the population, denominator, reporting lag and historical series supplied to every model.

\paragraph{Recorded input leakage risk}
The stored model-input prompt for \texttt{BX-RET-CLIN-VS7375-ORR} includes ``Confirmed response rate (8/20)'', which directly reveals 40\%. Complete executed request payloads were not retained in the answer workbook, so actual exposure in each historical call cannot be confirmed. This is a benchmark-input quality issue, not a model forecasting failure. Excluding the item leaves 31 numerical targets; Claude Opus 5.5 has a mean Relative WIS of $0.239\pm0.013$, compared with $0.234\pm0.013$ in the main 32-target analysis. This check does not establish that all remaining inputs are uncontaminated. Future task exports should separate evaluator-only adjudication fields from model-facing content and archive the exact submitted payload.
\FloatBarrier

\subsection{Supplementary strict exact-match pass rate}

The supplementary strict exact-match pass rate counts correct answers across all 42 questions (\figref{fig:clinical-forecast-exact-match}). Claude Opus 5.5 has the highest mean at 25.4\%, with an SD of 1.4 percentage points; Kimi K3.1 Pro and Gemini 4 Argon each average 21.4\%. Binary answers use thresholded correctness; numerical answers require exact agreement between the valid median and the recorded outcome. Only 54 of 960 planned numerical responses meet this exact criterion. Invalid or missing answers score zero. This summary is sensitive to reporting precision and does not evaluate forecast intervals or clinical acceptability; the native metrics retain the distinction between classification and interval prediction.

\subsection{Native metrics and reference-policy checks}

Table~\ref{tab:live42-native} presents the scores for both task families. Valid numerical-answer counts are reported separately from the fixed scoring denominator of 32.

\begin{table}[htbp]
\centering\small
\caption{Task-specific metrics in the four-week retrospective evaluation. Values are three-run means $\pm$ sample SD. Higher accuracy and lower Relative WIS are better. The final column lists valid numerical answers in runs 1/2/3; every numerical run mean includes all 32 questions, with invalid or missing outputs assigned one by reference fallback. Binary accuracy always uses ten questions.}
\label{tab:live42-native}
\begin{tabularx}{\linewidth}{Yccc}
\toprule
Model & Binary accuracy & Relative WIS & Valid numerical answers\\
\midrule
Claude Opus 5.5 & $0.867\pm0.058$ & $0.234\pm0.013$ & 32/32/32\\
Kimi K3.1 Pro & $0.767\pm0.058$ & $0.253\pm0.028$ & 32/32/32\\
Claude Fable 5.1 & $0.733\pm0.058$ & $0.254\pm0.032$ & 32/32/32\\
Gemini 4 Argon & $0.733\pm0.153$ & $0.326\pm0.025$ & 31/32/32\\
GLM 5.3 & $0.567\pm0.058$ & $0.335\pm0.049$ & 30/30/29\\
GPT-6.1 Sol & $0.533\pm0.058$ & $0.294\pm0.044$ & 32/32/32\\
HY4 Preview & $0.533\pm0.058$ & $0.316\pm0.011$ & 32/32/32\\
GPT-6 Astra & $0.533\pm0.058$ & $0.305\pm0.016$ & 32/32/32\\
Qwen 3.8 Max & $0.500\pm0.173$ & $0.336\pm0.033$ & 32/32/32\\
DeepSeek V4.1 Flash & $0.467\pm0.058$ & $0.258\pm0.005$ & 32/32/32\\
\bottomrule
\end{tabularx}
\end{table}

The reference policy is post hoc: 22 questions retain recorded finite-range uniform references, five HR targets use HR=1, and five surveillance targets use persistence. It does not select reference values from model predictions, but its comparators differ in strength. The fallback rule is also post hoc. For comparison, the previous available-answer summaries are $0.319\pm0.014$ for Gemini 4 Argon and $0.283\pm0.051$ for GLM 5.3; the other eight models have no invalid numerical answers and are unaffected. \figref{fig:clinical-forecast-sensitivity} shows exclusion of the potential leakage item and the fixed common-valid set. Claude Opus 5.5 has the lowest numerical mean in both analyses. Removing all five HR-null comparators leaves 27 targets, with a Claude Opus 5.5 mean of $0.257\pm0.015$. On the original 22 uniform-reference questions, GPT-6 Astra has the lowest mean ($0.088\pm0.001$). The changed ordering reflects different target coverage and reference definitions, not improvement on an unchanged test.

\begin{suppfigure}[htbp]
\centering
\includegraphics[width=\linewidth,height=.76\textheight,keepaspectratio]{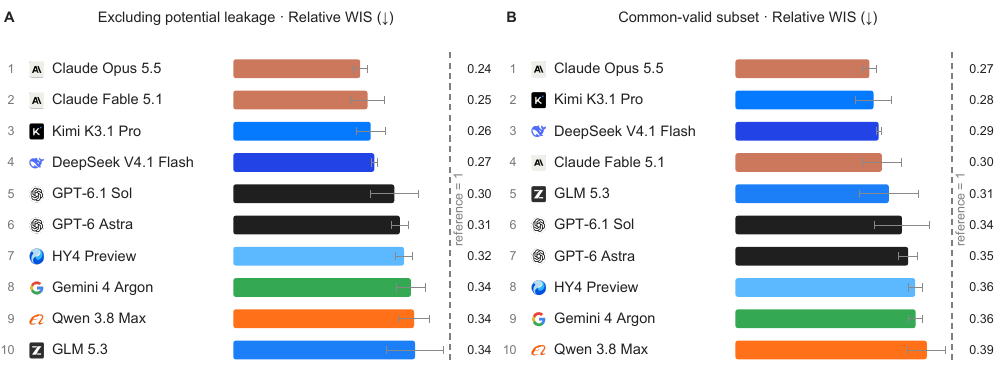}
\caption{\textbf{Sensitivity analyses for numerical Relative WIS.} \textbf{A,} Excluding \texttt{BX-RET-CLIN-VS7375-ORR}, whose recorded model-input prompt contains possible answer information, leaves 31 numerical targets. Invalid or missing outputs receive one by reference fallback, and every run uses the fixed denominator of 31. \textbf{B,} The fixed common-valid subset contains the 26 numerical questions for which every model returned a valid answer in every run. These questions required no fallback. Reference definitions are unchanged. The dashed line labels reference parity at one and is positioned separately at the right of each panel; its horizontal position is not on the scale used for the model-score bars. Lower Relative WIS is better. Bars show the three-run means, and error bars show one sample SD. These checks do not establish that the inputs are free of contamination or that the results are robust to every plausible reference policy.}
\label{fig:clinical-forecast-sensitivity}
\end{suppfigure}
\FloatBarrier

\subsection{Per-question numerical performance}

\figref{fig:clinical-forecast-item-heatmap} shows the mean Relative WIS for each model and numerical target. The same 32 questions contribute to every model's aggregate score, including reference-fallback assignments where an output is invalid. The shared colour scale uses a monotone transformation solely for visibility across the observed range; the transformation is not applied to aggregate scores.

\begin{suppfigure}[htbp]
\centering
\includegraphics[width=\linewidth,height=.76\textheight,keepaspectratio]{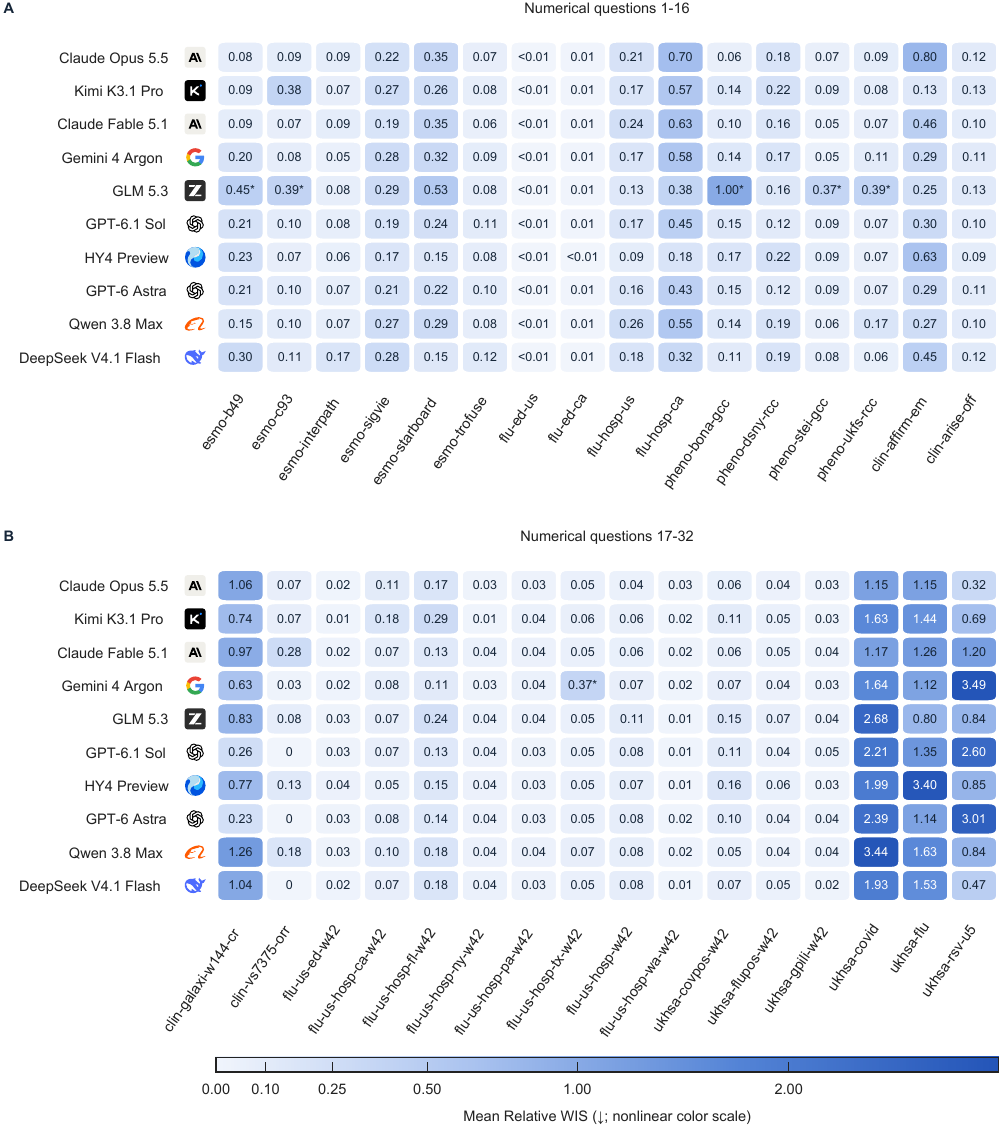}
\caption{\textbf{Per-question Relative WIS for all 32 numerical targets.} The two panels each contain 16 targets. Cell labels show the untransformed mean of three run scores, including one for each invalid or missing output. The shared colour scale uses $\log(1+x)$. An asterisk marks at least one fallback; small positive values that round to zero are displayed as $<0.01$. GLM 5.3's BONA cell is 1.00* because all three outputs are invalid; it does not represent an observed model forecast. Full question identifiers, reference quantiles and valid-run counts are retained in the accompanying tables. Lower values indicate lower loss relative to the question-specific reference; reference strengths differ between targets.}
\label{fig:clinical-forecast-item-heatmap}
\end{suppfigure}
\FloatBarrier

\subsection{Output validity and token use}
\label{app:live-validity}

Across three runs, GLM 5.3 returned 89 valid numerical answers out of 96 planned, Gemini 4 Argon returned 95, and each remaining model returned 96 (\figref{fig:clinical-forecast-validity}). These counts distinguish usable forecasts from reference-fallback scores. A reference-fallback score does not establish that a usable forecast was returned, so numerical performance must be interpreted alongside output validity.

\begin{suppfigure}[htbp]
\centering
\includegraphics[width=\linewidth,height=.76\textheight,keepaspectratio]{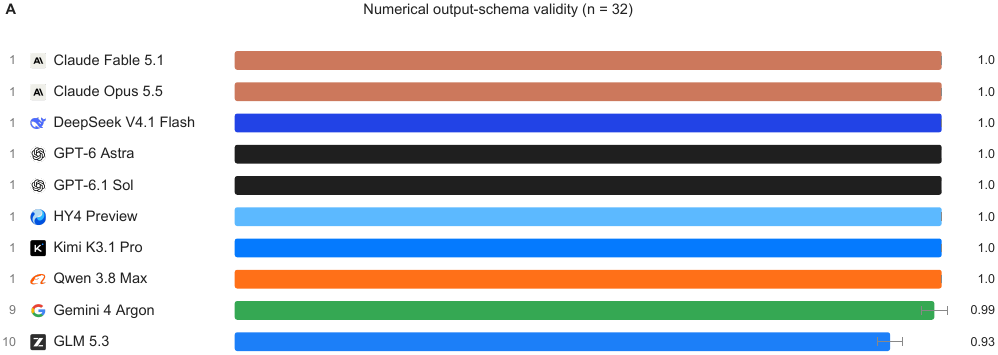}
\caption{\textbf{Numerical output validity.} Each run uses the fixed denominator of 32 questions. A valid response is a finite, nondecreasing seven-quantile array satisfying the source-validity flag. Overall, 952 of 960 numerical responses are valid. Bars show three-run means and error bars show one sample SD; labels show mean validity proportions. This figure measures usable output rather than the availability of source-workbook penalty scores.}
\label{fig:clinical-forecast-validity}
\end{suppfigure}
\FloatBarrier

Output-token metadata is available for 1,259 of the 1,260 planned responses. Mean reported output is lowest for Claude Opus 5.5 (254 $\pm$ 8 tokens per question) and highest for HY4 Preview (19,729 $\pm$ 1,399). Gemini 4 Argon averages 358 $\pm$ 484 tokens per question, with substantial run-to-run variation and one missing usage record (\figref{fig:clinical-forecast-tokens}). These differences describe provider-reported output volume; tokenization and reasoning-token conventions prevent a matched-compute or monetary-efficiency interpretation.

\begin{suppfigure}[htbp]
\centering
\includegraphics[width=\linewidth,height=.76\textheight,keepaspectratio]{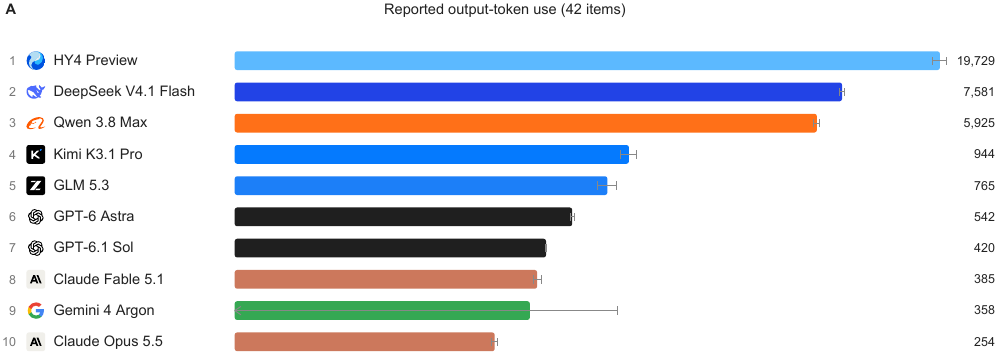}
\caption{\textbf{Reported output-token use for the 42 retained questions.} Each run averages the available usage records, including invalid answers when usage is reported. Bars show the mean of the three run averages and error bars show one sample SD. Gemini 4 Argon has 41, 42 and 42 records; other models have 42 per run. Missing usage is not imputed as zero. The horizontal axis is logarithmic with a plotting floor of 20 tokens. Gemini 4 Argon's mean minus SD is negative, so its lower error-bar endpoint is truncated at 20 and marked with a left arrow; its upper endpoint is retained. Untruncated SDs and individual run values are retained in the companion data. Tokens are not converted into monetary or computational cost.}
\label{fig:clinical-forecast-tokens}
\end{suppfigure}
\FloatBarrier

\begin{suppfigure}[htbp]
\centering
\includegraphics[width=\linewidth,height=.76\textheight,keepaspectratio]{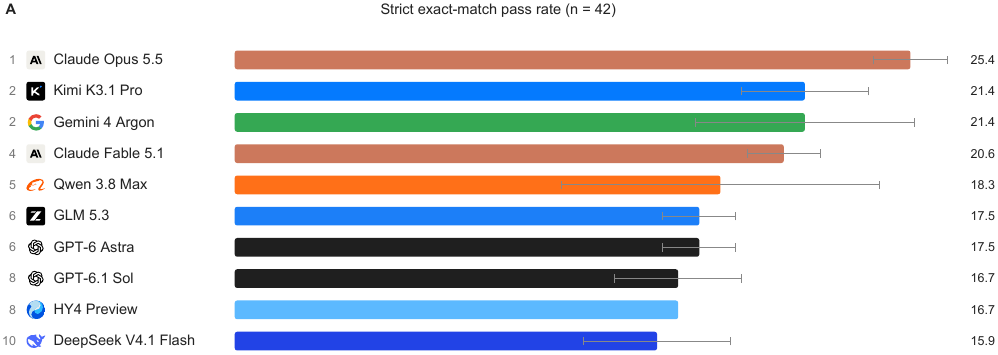}
\caption{\textbf{Strict exact-match pass rates across the 42-question retrospective set.} Binary predictions use a 0.5 probability threshold. Numerical predictions pass when the schema-valid median exactly equals the recorded outcome, without rounding or tolerance. Correct answers score one, and incorrect, invalid or missing answers score zero. Every run divides the passed-question count by 42, with equal question weights and no chance correction. Bars show three-run means and error bars show one sample SD; labels show percentages. This post hoc summary measures exact recorded agreement rather than interval quality or clinical acceptability.}
\label{fig:clinical-forecast-exact-match}
\end{suppfigure}
\FloatBarrier

\end{document}